\documentclass[11pt]{article}

\usepackage{arxiv_preprint}
\usepackage{array,booktabs,multirow,graphicx,adjustbox,longtable}
\usepackage{placeins}

\newcommand{\bind}{\ensuremath{\Phi_{\text{bind}}}}
\newcommand{\sem}{\ensuremath{\Phi_{\text{sem}}}}
\newcommand{\ikey}{\ensuremath{\Phi_{\text{iKey}}}}
\newcommand{\ours}{\bind\ (Ours)}
\newcommand{\plato}{Entity (\sem)}
\newcommand{\ik}{iKey (\ikey)}
\newcommand{\ubind}{\ensuremath{U_{\text{bind}}}}
\newcommand{\usem}{\ensuremath{U_{\text{sem}}}}
\newcommand{\dld}{\ensuremath{\Delta\mathrm{LD}}}

\newcommand{\grouprule}{\specialrule{0.32pt}{2.5pt}{2.5pt}}
\newcommand{\refrule}[1]{\cmidrule[0.22pt](lr){#1}}

\title{A Shared Causal Interface for Variable Binding\\Across Language Model Architectures}
\shorttitle{A Shared Causal Interface for Variable Binding Across Language Model Architectures}
\preprintlabel{Preprint}

\author{%
  \begin{tabular}[t]{c@{\hspace{4em}}c}
    \textbf{Xinlong Xu} & \textbf{Yoshua Y. Li} \\
    \small Nanjing University of Information Science \& Technology & \small Meituan
  \end{tabular}%
}

\hypersetup{
  pdftitle={A Shared Causal Interface for Variable Binding Across Language Model Architectures},
  pdfauthor={Xinlong Xu, Yoshua Y. Li}
}

\begin{document}
\maketitle

\begin{abstract}
Independently trained language models share compatible geometry for static factual knowledge, yet dynamic working memory (binding entities to mutable contextual roles) relies on low-rank representations whose underlying circuits vary across architectures. We ask whether independent models still converge on a shared causal interface for updating contextual state. Using role-contrast Procrustes alignment ($\Phi_{\mathrm{bind}}$), a closed-form scaled-orthogonal map fitted to residual differences for the same entity across roles, we test whether a mapped donor edit substitutes for a recipient's native counterfactual intervention. Across five 7B--12B families and 1.7B--30.5B scales spanning 2.5$\times$ residual width, $\Phi_{\mathrm{bind}}$ matches recipient-native edits across four core binding tasks (53--75\% flip rates), tracks logical roles over surface order, and generalizes zero-shot to updating a seen role with an unseen fourth role. This binding subspace saturates by rank 32, survives erasing the top-128 semantic directions, and exhibits a functional double dissociation from entity-key alignment on factual versus contextual two-hop tasks. Transfer holds without self-attention (Mamba, RWKV-7), across sparse MoE (Qwen3-30B-A3B), across weight-tied looped depth (Ouro-2.6B) and their combination (Inkling-2-Mini), and without rotation across autoregressive post-training lineages. Finally, comparing from-scratch (LLaDA-1.5) and autoregressive-initialized (Dream-7B) masked-diffusion models shows that iterative denoising retains a compatible interface once edits persist across steps instead of being overwritten after a single pass. Representational convergence extends from static knowledge to a shared causal interface for dynamic working memory across modern sequence-modeling paradigms. Code and data are available at \url{https://github.com/XrazyMee/shared-causal-binding-interface}.
\end{abstract}

\section{Introduction}
\label{sec:intro}

Put a copper key in Mira's box and a compass in Theo's, then exchange them. A language model that answers what is now in Mira's box has updated an assignment created in the prompt \citep{kim2023entity}. Neither the objects nor the boxes have changed their static meanings; only their contextual binding has moved. If one model constructs a residual update that moves an entity from one contextual role to another, can an independently trained model use that update to revise the same assignment?

The Platonic Representation Hypothesis proposes that independently trained neural networks converge toward a shared statistical geometry \citep{huh2024platonic}. In language models, this convergence enables cross-model translation of static concepts, entity representations, and factual keys through linear or orthogonal maps \citep{moschella2023relative,maiorca2023latent,cheng2026plato,huang2025concepts,zheng2026ikey}. Yet factual transfer remains sensitive to architecture and pre-training corpora \citep{cardenas2026activation,fung2026stress}, leaving open whether models also align on the dynamic working memory that tracks mutable entity--role bindings during inference.

Within individual models, in-context working memory relies on entity-tracking representations, binding IDs, ordering subspaces, and lookback pointers \citep{kim2023entity,feng2024binding,dai2024ordering,dai2026cell,prakash2025lookbacks}, while residual steering vectors can drive in-context operations \citep{hendel2023taskvectors,todd2024function}. However, the internal circuits that retrieve and rebind contextual roles vary across architectures and training runs \citep{gurarieh2026mixing,oh2026rebinding,kim2026bridge}. Modern language models now span far beyond dense causal attention, including hybrid linear/full attention, state-space models (Mamba), linear RNNs (RWKV-7), sparse Mixture-of-Experts (MoE), weight-tied looped Transformers, and bidirectional masked diffusion (LLaDA, Dream). Because all of these paradigms communicate across blocks through a residual stream \citep{elhage2021framework}, we test whether distinct internal circuits still converge on a shared linear \emph{causal interface} for updating contextual state.

To isolate role-sensitive directions without supervision from downstream tasks, we construct matched residual differences for the same entity placed in different contextual roles and fit a closed-form scaled-orthogonal map, \emph{role-contrast Procrustes alignment} (\(\bind = s P_B R P_A^\top\)). Using a validation-frozen interchange intervention protocol spanning 1.7B--30.5B parameters and 2.5\(\times\) residual widths, we test whether a mapped donor edit substitutes for a recipient's native counterfactual edit, comparing against static entity alignment (\sem) and unpaired global alignment (\ikey). Three main findings emerge:
\begin{itemize}
  \item \textbf{Causal binding transfer and zero-shot role generalization.} Across 20 directed pairs among five 7B--12B model families, \bind\ reaches 53.2--75.1\% flip rates across four core binding tasks (65.1--90.1\% across the 16 non-Gemma-4 recipients), matching recipient-native interventions (53.1--75.1\%) while \sem\ and norm-matched random baselines remain below 1\% (Section~\ref{sec:transfer}). Transferred edits track logical roles over surface mention order, compose transitively across three-model chains, and generalize zero-shot from three-role fitting to swapping a seen role with an unseen fourth role (51.6\% vs.\ 53.6\% native).
  \item \textbf{Geometric and functional separation from static semantics.} Across all five core models, the binding and static semantic subspaces are nearly orthogonal (mean rank-32 principal angle \(80.1^\circ\)), transfer survives erasing the recipient's top-128 static semantic directions, and two-hop interventions reveal a functional double dissociation between entity-key replacement on parametric bridges and role-contrast edits on contextual chains (Section~\ref{sec:factorization}).
  \item \textbf{Invariance across architectures, iterative write timing, and adaptation.} Binding transfer saturates by rank 32 across a 2.5\(\times\) residual-width span (1.7B--14B), holds without self-attention (Mamba, RWKV-7), and holds across sparse top-\(k\) MoE layers (Qwen3-30B-A3B; Section~\ref{sec:invariance}). In iterative architectures (weight-tied looped depth in Ouro-2.6B, combined MoE+Looped in Inkling-2-Mini, and masked diffusion in LLaDA-1.5 and Dream-7B), early transient writes are overwritten by subsequent passes; writing at the final converged pass or persisting edits across denoising steps restores native-level transfer, while contrasting autoregressive post-training against diffusion adaptation separates coordinate-preserving fine-tuning from objective-driven basis rotation (Section~\ref{sec:iterative}).
\end{itemize}

\section{Related Work}
\label{sec:related}

\paragraph{In-context binding, entity tracking, and factual recall.}
Interpretability studies of entity tracking show that models maintain structured contextual state before instruction fine-tuning \citep{kim2023entity,prakash2024finetuning}. Within dense Transformers, binding IDs, ordering subspaces, and cell-based representations jointly encode entity and role identity \citep{feng2024binding,dai2024ordering,dai2026cell}, while lookback pointers and compositional attention mechanisms support multi-step contextual programs \citep{prakash2025lookbacks,yang2025symbolic,lippl2026algotrace}. Induction heads copy tokens from context \citep{olsson2022induction}; factual recall and contextual reasoning recruit separate circuits \citep{meng2022locating,biran2024hopping,wang2024grokked}. Circuit analyses also show that different model families implement entity mixing, retrieval, and rebinding with diverse internal pathways \citep{gurarieh2026mixing,oh2026rebinding,kim2026bridge}. Our study tests whether those diverse circuits expose an interchangeable residual update interface, and contrasts parametric bridge-entity replacement against contextual role updates.

\paragraph{Representational alignment, model stitching, and latent communication.}
Observational metrics such as SVCCA and linear CKA quantify geometric similarity across networks \citep{raghu2017svcca,kornblith2019cka}, though representational similarity can decouple from causal behavior \citep{klabunde2025robustness}. Relative representations and closed-form linear maps translate static concepts and factual keys across models \citep{moschella2023relative,maiorca2023latent,norelli2023asif,lahner2024direct,cheng2026plato,huang2025concepts,zheng2026ikey}, even though factual key transfer can degrade across architectures and corpora \citep{cardenas2026activation,fung2026stress}. Model stitching tests whether downstream layers consume transformed representations \citep{lenc2015understanding,bansal2021stitching,mai2026stitching,thomas2026stitching}, where restricting the map to a rigid scaled-orthogonal transformation prevents a high-capacity adapter from learning the task itself. Unlike gradient-optimized single-model distributed alignment search \citep{geiger2024das,wu2023boundlessdas} or learned latent-prefix transport systems \citep{peng2026statebridge,yang2026xbridge,zhang2026crossreplay}, our closed-form Procrustes map aligns cross-model role contrasts directly and tests whether the mapped edit reproduces a pre-specified counterfactual swap at the recipient's frozen operating point.

\section{Alignment and Protocol}
\label{sec:method}

\begin{figure}[t]
\centering
\includegraphics[width=0.96\linewidth]{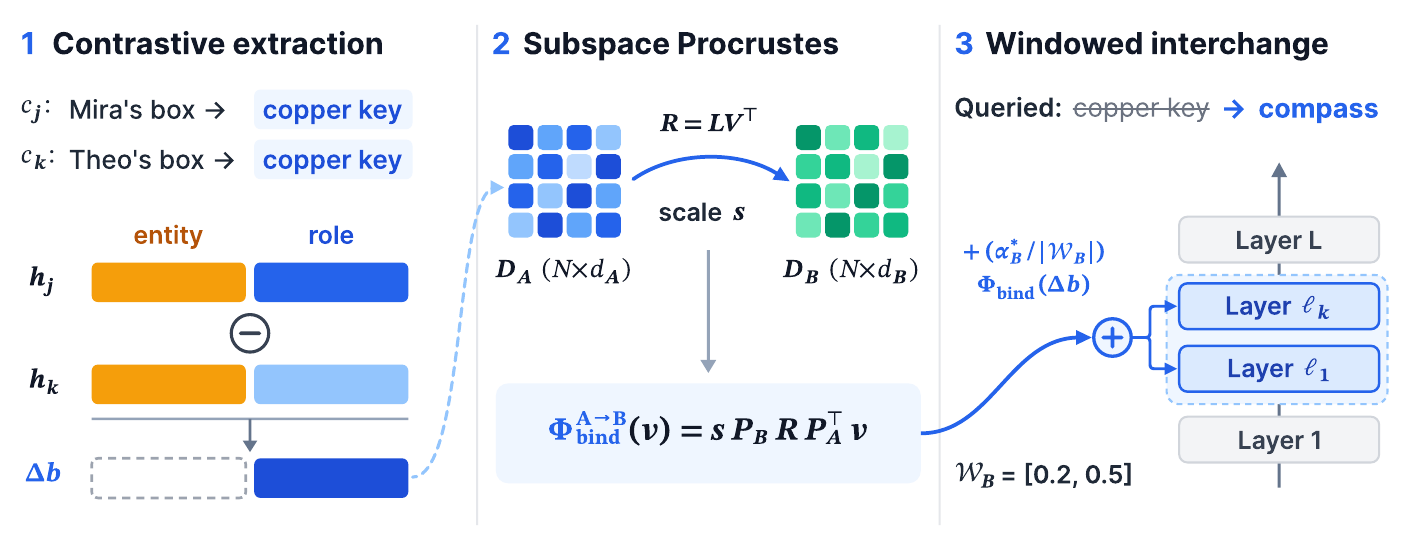}
\caption{\textbf{Closed-form role-contrast Procrustes alignment (\bind) and windowed counterfactual interchange.} \textbf{(1)~Contrastive extraction:} rotating an entity across roles (\(c_k\to c_j\)) suppresses shared entity components and isolates the role contrast \(\Delta b\). \textbf{(2)~Subspace Procrustes:} solving \(R=LV^\top\) on matched contrast matrices \(D_A,D_B\) with Frobenius norm-matching scale \(s\) yields \(\Phi_{\mathrm{bind}}^{A\to B}(v)=sP_BRP_A^\top v\). \textbf{(3)~Windowed interchange:} adding the mapped mean contrast across recipient window \(\mathcal{W}_B\) with frozen gain \(\alpha_B^*/|\mathcal{W}_B|\) flips the queried role while preserving unedited roles.}
\label{fig:method}
\end{figure}

\subsection{Role-Contrast Procrustes Alignment}
\label{sec:procrustes}

Let \(h_{m,\ell}(e,k;c)\in\mathbb{R}^{d_m}\) denote model \(m\)'s post-block residual state at the contextual attribute token for entity \(e\) occupying role \(k\) at layer \(\ell\) \citep{elhage2021framework}. Following the counterfactual-difference formulation of linear representations \citep{park2024linear}, rotating the same entity across roles within a matched anchor group \(i\) yields the role contrast
\begin{equation}
  \Delta b^{(i)}_{m,\ell}(e,k\to j) = h_{m,\ell}(e,j;c^{(i)}_j) - h_{m,\ell}(e,k;c^{(i)}_k).
  \label{eq:contrast}
\end{equation}
Differencing activations of the same entity across contexts cancels static entity components and isolates directions sensitive to contextual role assignment. Stacking matched three-role contrasts across anchor groups produces paired matrices \(D_A\in\mathbb{R}^{N\times d_A}\) and \(D_B\in\mathbb{R}^{N\times d_B}\), whose leading uncentered right singular vectors span the rank-\(r\) binding subspace \ubind. The static semantic subspace \usem\ is estimated from centered post-block residuals at the final entity token of disjoint static entity prompts.

Given layer-specific orthonormal bases \(P_A\in\mathbb{R}^{d_A\times r}\) and \(P_B\in\mathbb{R}^{d_B\times r}\), define projected contrast matrices \(X=D_A P_A\) and \(Y=D_B P_B\), with singular value decomposition \(Y^\top X = L\Sigma V^\top\). The orthogonal Procrustes solution \(R=LV^\top\) minimizes \(\lVert Y - sXR^\top\rVert_F^2\) \citep{schonemann1966procrustes}. We set the scalar factor by Frobenius norm-matching, \(s = \lVert Y\rVert_F / \lVert X\rVert_F\), instead of least-squares shrinkage \(\rho s\), so that mapped donor edits preserve the recipient's native perturbation scale under its frozen intervention gain \(\alpha_B^*\):
\begin{equation}
  \Phi_{\mathrm{bind}}^{A\to B}(v) = s P_B R P_A^\top v.
  \label{eq:map}
\end{equation}
For equal-width unrestricted fits we set \(P_A=I\) and \(P_B=I\); for cross-width or rank-truncated fits we project onto the leading \(r\) binding singular vectors of each model. For static entity alignment \sem, we fit a centered affine Procrustes map on paired static entity anchors \citep{cheng2026plato} and apply only its linear part to residual differences (Figure~\ref{fig:method}).

\subsection{Counterfactual Interchange Protocol}
\label{sec:protocol}

In a counterfactual interchange intervention \citep{geiger2024das}, a role permutation \(\pi\) reassigns each queried role \(q\) to carry the item previously assigned to \(\pi(q)\), which moves the attribute currently at role \(k\) to target role \(\pi^{-1}(k)\). Averaging donor contrasts for the transition \(k\to \pi^{-1}(k)\) yields a single entity-independent steering vector \(\overline{\Delta b}_{A,\ell_A}(k\to \pi^{-1}(k))\) \citep{turner2023steering,marks2024geometry}, which we map through \bind\ and inject additively across the recipient's active depth window \(\mathcal{W}_B\):
\begin{equation}
  h'_{B,\ell_B,k} = h_{B,\ell_B,k} + \frac{\alpha_B^*}{|\mathcal{W}_B|}\Phi_{\mathrm{bind}}^{A\to B}\!\big(\overline{\Delta b}_{A,\ell_A}(k\to \pi^{-1}(k))\big),
  \label{eq:interchange}
\end{equation}
pairing each recipient layer \(\ell_B\in\mathcal{W}_B\) with the donor layer \(\ell_A\) at the nearest matched relative depth within \(\mathcal{W}_A\). In local-swap prompts, \(\pi\) permutes only two roles while leaving the remaining role(s) unedited, so querying an unedited role directly measures intervention selectivity.

\paragraph{Models and zero-leakage datasets.}
Our core five-family suite evaluates all 20 off-diagonal directed pairs among OLMo-3-7B \citep{olmo2025olmo3}, Ministral-3-8B \citep{liu2026ministral3}, Qwen3-8B \citep{yang2025qwen3}, Qwen3.5-9B \citep{qwen2026qwen35}, and Gemma-4-12B (residual width 3,840D vs.\ 4,096D; \citealt{gemma2026gemma4}). Subsequent sections apply this protocol to cross-scale models from 1.7B to 14B, attention-free state-space and linear RNN models (Falcon3-Mamba-7B, RWKV-7 7.2B), sparse MoE (Qwen3-30B-A3B), weight-tied looped depth (Ouro-2.6B), combined MoE+Looped (Inkling-2-Mini), masked diffusion (LLaDA-1.5, Dream-7B), and autoregressive post-training lineages.

Anchor, validation, and test vocabularies are disjoint, with zero entity or attribute overlap (Appendix~\ref{app:setup}). We fit \bind\ only on 600 three-role anchor groups (\(600\times 3\) rotations) from a single relation domain (Person--Profession), and partition 2,000 unique static entity prompts into 1,500 paired anchors for fitting \sem\ and 500 disjoint unseen entities for static retrieval. Four core benchmarks evaluate transfer across disjoint vocabularies and predominantly unseen relation domains:
\begin{itemize}
  \item \emph{Basic} (400 prompts: 200 three-slot and 200 four-slot items balanced across four relation domains: Person--City, Person--Profession, Object--Box, and Entity--Color, with zero vocabulary overlap with anchors);
  \item \emph{Shuffled-order} (400 prompts across the same four relation domains with randomized clause order and intervening filler sentences, editing spans indexed by surface text order);
  \item \emph{Multi-token} (300 prompts spanning multi-token entity names, ternary relations, and cross-lingual items);
  \item \emph{Natural-context} (300 multi-sentence container-tracking narratives adapted from \citealt{kim2023entity}).
\end{itemize}

\paragraph{Frozen calibration, baselines, and statistical tests.}
For each recipient model, we calibrate \(\alpha_B^*\) (and the active depth window \(\mathcal{W}_B\) whenever single-layer validation scans shift away from the default \([0.2,0.5]\) interval) exclusively on held-out within-model edits, screening candidates by untouched-role accuracy and answer validity before maximizing counterfactual flip rate. Every calibrated operating point is then frozen and shared unchanged across all incoming donors and baselines (Appendix Tables~\ref{tab:operating}, \ref{tab:paradigms_operating}, \ref{tab:scaling_operating}, and~\ref{tab:ext_operating}).

Each directed pair compares \bind\ against recipient-native \emph{Within-model} edits (upper reference), \emph{Shuffled roles} (Procrustes fitted on role-pair means with permuted role-pair correspondence), norm-matched \emph{Random orthogonal} matrices, static \emph{Entity} (\sem), and unpaired \emph{iKey} (\ikey, aligned on independent 100k-entity pools with a 0.25 trust gate; \citealt{zheng2026ikey}); same-lineage checkpoint pairs also include unrotated \emph{Identity}. We report counterfactual \emph{Flip} rate (first-token accuracy on Basic and Shuffled-order; normalized greedy completion on Multi-token and Natural-context), relative \emph{Recovery} (Rec., flip rate normalized by Within-model), counterfactual logit shift \dld, \emph{Untouched} role accuracy, and candidate \emph{Valid} rate. Significance is assessed via paired McNemar tests (discrete flips) and Wilcoxon signed-rank tests (\dld) against Random orthogonal with Holm--Bonferroni correction (\(\alpha_{\mathrm{stat}}=0.01\)), alongside 95\% percentile bootstrap confidence intervals (2,000 resamples; Appendix~\ref{app:stats}).

\section{Cross-Model Binding Transfer}
\label{sec:transfer}

\subsection{Core Transfer Across Five Families}
\label{sec:core-transfer}

\begin{table*}[t]
  \centering
  \footnotesize
  \renewcommand{\arraystretch}{1.08}
  \setlength{\tabcolsep}{4.5pt}
  \caption{\textbf{Binding transfer recovers native efficacy across four tasks.} Macro-averages cover 20 directed pairs (left) and 16 with non-Gemma-4 recipients (right). Flip rates use first tokens for Basic and Shuffled-order and normalized greedy completions for Multi-token and Natural-context. \emph{Within-model} gives the recipient-native upper bound. Sig.\ counts directions beating Random orthogonal (Holm-adjusted McNemar \(p<0.01\)), and bold marks the best fitted alignment per task. On Natural-context, the 20-pair Rec. of Shuffled roles (0.824 vs.\ 0.124 without Gemma-4) is inflated by Gemma-4's near-zero default-window denominator (0.026; Section~\ref{sec:core-transfer}).}
  \label{tab:stage2_main}
  \begin{adjustbox}{max width=\linewidth}
    \begin{tabular}{llcccccccc}
      \toprule
      \multirow{2}{*}{Task} & \multirow{2}{*}{Method} & \multicolumn{6}{c}{All 20 directed pairs} & \multicolumn{2}{c}{16 non-Gemma-4 recipients} \\
      \cmidrule(lr){3-8}\cmidrule(lr){9-10}
      & & Flip & Rec. & \dld & Untouched & Valid & Sig. & Flip & Rec. \\
      \midrule
      \multirow{5}{*}{Basic} & Within-model & 0.751 & 1.000 & 9.19 & 1.000 & 0.997 & -- & 0.891 & 1.000 \\
      \refrule{2-10}
      & Shuffled roles & 0.077 & 0.078 & 0.81 & 0.998 & 1.000 & 4 & 0.096 & 0.098 \\
      & Random orth. & 0.004 & 0.021 & 0.76 & 0.994 & 0.819 & -- & 0.000 & 0.000 \\
      & \plato & 0.008 & 0.031 & 1.22 & 0.985 & 0.830 & 0 & 0.003 & 0.004 \\
      & \ours & \textbf{0.751} & \textbf{0.968} & \textbf{9.25} & 0.999 & 0.996 & \textbf{20} & \textbf{0.901} & \textbf{1.013} \\
      \grouprule
      \multirow{5}{*}{Shuffled-order} & Within-model & 0.676 & 1.000 & 8.38 & 0.990 & 0.979 & -- & 0.787 & 1.000 \\
      \refrule{2-10}
      & Shuffled roles & 0.068 & 0.082 & 0.62 & 0.996 & 0.994 & 4 & 0.084 & 0.101 \\
      & Random orth. & 0.001 & 0.002 & 0.80 & 0.995 & 0.806 & -- & 0.000 & 0.001 \\
      & \plato & 0.005 & 0.007 & 1.43 & 0.998 & 0.807 & 0 & 0.006 & 0.008 \\
      & \ours & \textbf{0.657} & \textbf{0.955} & \textbf{8.39} & 0.991 & 0.978 & \textbf{20} & \textbf{0.772} & \textbf{0.981} \\
      \grouprule
      \multirow{5}{*}{Multi-token} & Within-model & 0.531 & 1.000 & 5.83 & 0.986 & 0.945 & -- & 0.648 & 1.000 \\
      \refrule{2-10}
      & Shuffled roles & 0.034 & 0.177 & 0.09 & 0.988 & 0.995 & 5 & 0.032 & 0.052 \\
      & Random orth. & 0.002 & 0.010 & 0.29 & 0.992 & 0.806 & -- & 0.002 & 0.003 \\
      & \plato & 0.002 & 0.010 & 0.49 & 0.990 & 0.806 & 0 & 0.002 & 0.003 \\
      & \ours & \textbf{0.532} & \textbf{0.989} & \textbf{5.84} & 0.987 & 0.946 & \textbf{16} & \textbf{0.651} & \textbf{1.004} \\
      \grouprule
      \multirow{5}{*}{Natural-context} & Within-model & 0.591 & 1.000 & 6.62 & 0.975 & 0.993 & -- & 0.733 & 1.000 \\
      \refrule{2-10}
      & Shuffled roles & 0.101 & 0.824 & 0.93 & 0.990 & 1.000 & 10 & 0.103 & 0.124 \\
      & Random orth. & 0.004 & 0.006 & 0.58 & 0.996 & 0.800 & -- & 0.005 & 0.008 \\
      & \plato & 0.006 & 0.009 & 0.93 & 0.994 & 0.798 & 0 & 0.007 & 0.011 \\
      & \ours & \textbf{0.599} & \textbf{1.002} & \textbf{6.65} & 0.970 & 0.992 & \textbf{16} & \textbf{0.743} & \textbf{1.012} \\
      \bottomrule
    \end{tabular}
  \end{adjustbox}
\end{table*}

Can a closed-form role contrast mapped from an independent donor replace a recipient's native counterfactual intervention without retuning the recipient's operating point? Table~\ref{tab:stage2_main} reports macro-averages across all 20 off-diagonal directed pairs among the five core families and four benchmarks. Across all pairs, \bind\ reaches 53.2--75.1\% flip rates (65.1--90.1\% across the 16 pairs with non-Gemma-4 recipients), matching recipient-native Within-model edits and logit shifts while preserving untouched-role accuracy (\(\ge 0.970\)) and candidate validity (\(\ge 0.946\)). Because every recipient uses a single gain \(\alpha_B^*\) frozen on held-out within-model edits, matching native efficacy across unseen relation domains shows that mapped donor contrasts enter the recipient's residual stream at the same causal operating scale as native updates.

The control baselines isolate what drives this effect. Norm-matched Random orthogonal and static Entity (\sem) stay below 0.008 flip rate on every task (0/80 Holm-significant McNemar tests for \sem), confirming that neither perturbation magnitude nor static entity alignment can revise a contextual assignment. Shuffled roles injects perturbations of matched norm from the same binding subspace with permuted role correspondences, yet reaches only 0.034--0.101. Transfer therefore depends on aligned directions for specific role transitions, beyond activating the binding subspace in general.

Disaggregating the 20 directions shows uniform transfer across all equal-width pairs and all outgoing Gemma-4 donors, isolating lower default-window flip rates specifically to Gemma-4 as a recipient (0.151 Basic flip vs.\ 0.191 native; Appendix Figure~\ref{fig:transfer} and Table~\ref{tab:all_pair_details}). Even on incoming Gemma-4 directions, mapped edits retain 87--107\% of the native logit margin, pointing to a layer-depth mismatch: Gemma-4's binding subspace separates deeper in the network (peak layer 24). Shifting its recipient window from \([0.2,0.5]\) to \([0.3,0.5]\) at the same frozen gain \(\alpha^*=8.0\) lifts incoming \bind\ Basic flips from 0.151 to 0.503 (\(3.3\times\)) and raises Multi-token and Natural-context flips by \(7.7\times\) and \(13.3\times\) in lockstep with native edits (Appendix Table~\ref{tab:gemma4_recal}).

To test whether pairwise role-contrast maps form a composable family across intermediate models, we evaluate transitive two-hop causal chaining (\(\Phi_{\mathrm{bind}}^{B\to C}\circ\Phi_{\mathrm{bind}}^{A\to B}\) vs.\ direct \(\Phi_{\mathrm{bind}}^{A\to C}\)) across eight three-model chains spanning all five families (Appendix Table~\ref{tab:causal_chaining}). Composed two-hop maps retain 99.5--100.9\% of direct Basic transfer (mean 100.1\%) and 98.7--101.7\% on Natural-context (mean 100.2\%), showing that independently fitted pairwise maps compose without accumulating distortion.

\subsection{Logical-Role Controls, Context Length, and Unseen Roles}
\label{sec:controls}

\begin{figure}[t]
\centering
\includegraphics[width=0.92\linewidth]{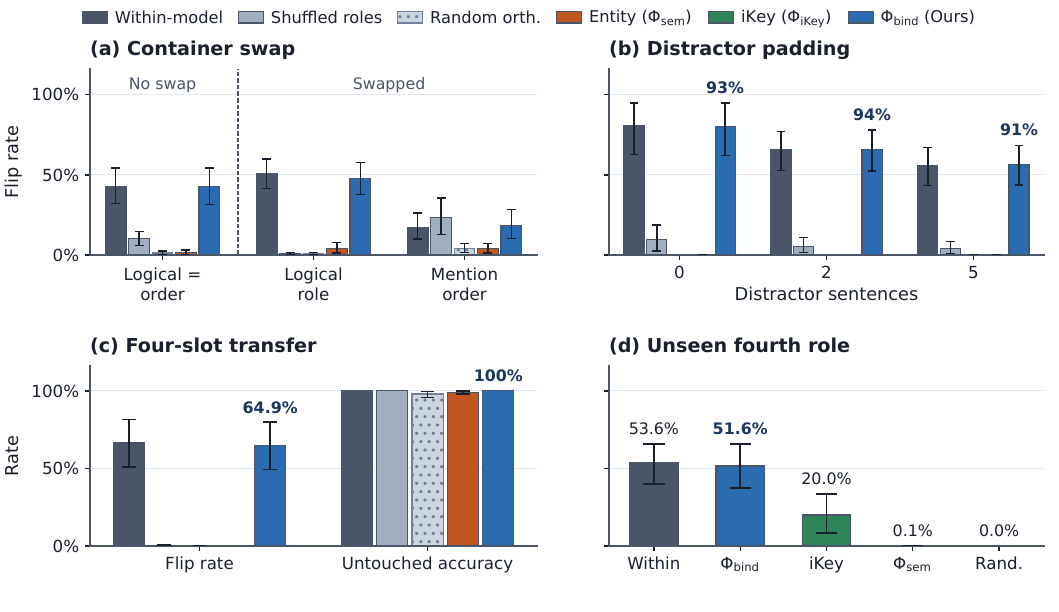}
\caption{\textbf{Transferred updates track logical roles over surface layout and generalize zero-shot to an unseen fourth role (20 pairs).} \textbf{(a)}~When container swaps separate logical role from first-mention order (right), \bind\ tracks the logical target (0.475 vs.\ 0.185), mirroring Within-model (0.507 vs.\ 0.174). \textbf{(b)}~Adding 0--5 distractor sentences lowers absolute flips in lockstep with native edits while maintaining 91--94\% recovery. \textbf{(c)}~Maps fitted only on three-slot contrasts generalize zero-shot to four-slot prompts (0.649 flip; 1.000 untouched). \textbf{(d)}~Swapping role 1 with an unseen fourth role reaches 0.516 vs.\ 0.536 native (96.2\% retention) while leaving both unedited roles intact (1.000). Error bars show 95\% bootstrap CIs.}
\label{fig:controls}
\end{figure}

Because structured binding prompts share regular templates, strong transfer on Table~\ref{tab:stage2_main} could still reflect two shortcuts: exploiting surface mention order or fixed token offsets, or memorizing a lookup table restricted to the three fitting slots (\(\{1,2,3\}\)). We test both alternatives across all 20 directed pairs (Figure~\ref{fig:controls} and Appendix Tables~\ref{tab:boxswap_controls}--\ref{tab:unseen_slot4}).

\paragraph{Logical roles over surface layout.}
In swapped-container narratives where two containers exchange contents before the query, logical role identity diverges from first-mention order. Mapped edits follow the logical target over the mention-order foil (0.475 vs.\ 0.185), mirroring native edits (0.507 vs.\ 0.174; Figure~\ref{fig:controls}a) while all baselines stay near zero. Likewise, inserting up to five irrelevant distractor sentences shifts token offsets between binding sites and the query; absolute flips decline with distance in lockstep with native edits while relative recovery stays at 91--94\% (Figure~\ref{fig:controls}b). The mapped vector therefore writes to a contextual role variable independent of surface clause order or fixed token distance.

\paragraph{Reusable role subspace beyond fitting slots.}
Although \bind\ is fitted exclusively on three-role contrasts (\(\{1,2,3\}\)), it transfers zero-shot to four-slot prompts with 1.000 untouched-role accuracy (Figure~\ref{fig:controls}c) and extrapolates to swapping role 1 with an unseen fourth role (0.516 vs.\ 0.536 native, compared with 0.200 for unpaired \ikey\ and \(\le 0.004\) for \sem\ and Random; Figure~\ref{fig:controls}d). Geometrically, the three-role fitting subspace already captures 96.4--98.9\% of fourth-role contrast energy across models, showing that Procrustes alignment recovers a shared role subspace instead of three isolated template directions. Direct queries to the final fourth role remain a shared boundary for both native (0.026) and mapped (0.015) discrete flips despite large positive logit shifts (\(+8.9\) to \(+10.8\) nats), reflecting final-clause recency bias in the recipient.

\section{Binding and Static Semantics}
\label{sec:factorization}

\begin{figure}[t]
\centering
\includegraphics[width=0.96\linewidth]{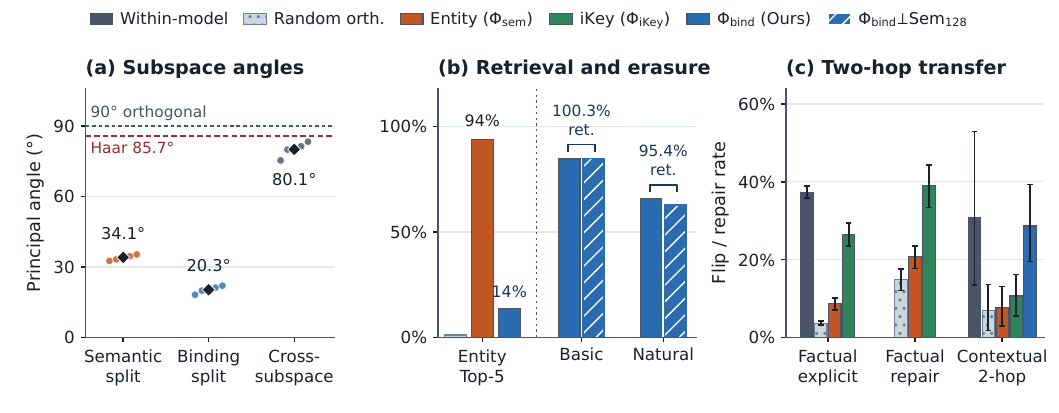}
\caption{\textbf{Binding and static semantics are geometrically separated, transfer survives top-128 semantic erasure, and the two interfaces dissociate on two-hop tasks.} \textbf{(a)}~Rank-32 principal angles across five core models: cross-subspace mean \(80.1^\circ\) vs.\ entity-disjoint semantic split-half (\(34.1^\circ\)), binding split-half (\(20.3^\circ\)), and 4,096D Haar null (\(85.7^\circ\)). \textbf{(b)}~Unseen 500-entity Top-5 retrieval (\sem\ 93.6\% vs.\ \bind\ 13.6\%) contrasted with \bind\ transfer before and after erasing the recipient's top-128 static semantic directions (retaining 100.3\% Basic and 95.4\% Natural-context). \textbf{(c)}~Two-hop flip and repair rates (20 pairs, 95\% CIs): \ikey\ leads parametric factual bridging; \bind\ leads contextual two-hop binding.}
\label{fig:factorization}
\end{figure}

Why does static entity alignment (\sem) achieve near-zero binding transfer despite strong entity retrieval? We test whether contextual role updates and static entity identity occupy geometrically separated subspaces with distinct causal functions.

\paragraph{Geometric separation and asymmetric static retrieval.}
Across all five core models, rank-32 principal angles between the binding subspace \ubind\ and static semantic subspace \usem\ average \(80.1^\circ\) (\(81.9^\circ\) at mid-window), far above entity-disjoint semantic split-half (\(34.1^\circ\)) and binding split-half (\(20.3^\circ\)) controls and approaching the \(85.7^\circ\) random Haar baseline in 4,096 dimensions (Figure~\ref{fig:factorization}a). This separation translates into an operational asymmetry on 500 unseen entities disjoint from fitting: \sem\ achieves 93.6\% Top-5 static retrieval (84.6\% Top-1) yet drives almost no binding flips (\(\le 0.008\)), while \bind\ reaches only 13.6\% Top-5 static retrieval alongside near-native binding transfer (Figure~\ref{fig:factorization}b and Appendix Table~\ref{tab:h2_readout_erasure}).

Comparing against unpaired \ikey\ at matched single peak layers sharpens this distinction (Appendix Table~\ref{tab:single_layer_ikey}). On equal-width 4,096D pairs, \ikey\ passes its 0.25 trust gate on all 12 directions and transfers partial binding (0.618 Basic flip vs.\ 0.910 for \bind), because a full-dimensional global orthogonal map fitted over 100k entities incidentally rotates co-occurring contextual directions. Across a residual-width mismatch (involving 3,840D Gemma-4), low-rank projection prioritizes high-variance static axes: \ikey\ passes its trust gate on only 2/8 pairs and drops to 0.199 Basic flip (0.131 Natural-context), while role-contrast \bind\ isolates binding directions directly and retains 0.827 single-layer Basic flip (0.700 Natural-context).

\begin{table}[!htbp]
  \centering
  \footnotesize
  \renewcommand{\arraystretch}{1.08}
  \setlength{\tabcolsep}{7.5pt}
  \caption{\textbf{Functional double dissociation between factual two-hop bridging and contextual two-hop binding (20 directions).} Factual two-hop replaces an intermediate entity state at the bridge layer, where \ikey\ recovers up to 70.7\% of native bridging and repairs 39.2\% of errors. Contextual two-hop updates an in-context attribute role under a shared \([0.2, 0.5]\) window, where \bind\ reaches 0.287 (93.3\% pooled recovery) vs.\ 0.107 for layer-matched \ikey\ (\(2.7\times\) lower) and 0.077 for \sem\ (\(3.7\times\) lower); single peak-layer edits fall to the noise floor (0.022--0.059).}
  \label{tab:h2_multihop}
  \begin{adjustbox}{max width=\linewidth}
  \begin{tabular}{@{}lcccc@{}}
    \toprule
    \shortstack[l]{Multi-hop\\condition} & \shortstack{Within-model\\ref.} & \shortstack{Entity\\(\sem)} & \shortstack{iKey\\(\ikey)} & \shortstack{\bind\\(Ours)} \\
    \midrule
    \shortstack[l]{Factual two-hop,\\[2pt]explicit (hard)}
    & \shortstack{0.374\\[2pt]1.000}
    & \shortstack{0.086\\[2pt]0.234}
    & \shortstack{\textbf{0.265}\\[2pt]\textbf{0.707}}
    & \shortstack{n/a\textsuperscript{\(\dagger\)}\\[2pt]--} \\[3pt]
    \shortstack[l]{Factual two-hop,\\[2pt]implicit (hard)}
    & \shortstack{0.182\\[2pt]1.000}
    & \shortstack{0.050\\[2pt]0.276}
    & \shortstack{\textbf{0.130}\\[2pt]\textbf{0.706}}
    & \shortstack{n/a\textsuperscript{\(\dagger\)}\\[2pt]--} \\[3pt]
    \shortstack[l]{Factual two-hop,\\[2pt]error repair}
    & \shortstack{--\\[2pt]--}
    & \shortstack{0.208\\[2pt]--}
    & \shortstack{\textbf{0.392}\\[2pt]--}
    & \shortstack{n/a\textsuperscript{\(\dagger\)}\\[2pt]--} \\
    \grouprule
    \shortstack[l]{Contextual two-hop\\[2pt](layer-matched)}
    & \shortstack{0.307\\[2pt]1.000}
    & \shortstack{0.077\\[2pt]0.252}
    & \shortstack{0.107\\[2pt]0.347}
    & \shortstack{\textbf{0.287}\\[2pt]\textbf{0.933}} \\
    \bottomrule
  \end{tabular}
  \end{adjustbox}
  \par\smallskip
  \begin{minipage}{\linewidth}
    \footnotesize
    Each cell shows the score above the recovery (pooled recovery for contextual two-hop to avoid near-zero single-recipient denominators). All methods in contextual two-hop share the same \([0.2, 0.5]\) multi-layer window; matched single peak-layer injection collapses all methods to the noise floor (Within-model 0.046, \bind\ 0.059, \ikey\ 0.029, \sem\ 0.027). \(\dagger\)~Factual two-hop replaces an absolute parametric entity state, whereas \bind\ is defined on contextual role contrasts; directly applying \bind\ to a single absolute first-hop key yields flip rate \(0.082\) (Appendix~\ref{app:factual}).
  \end{minipage}
\end{table}

\paragraph{Semantic erasure and two-hop double dissociation.}
An apparent tension arises from linear probing: even though \ubind\ and \usem\ sit \(80.1^\circ\) apart, linear probes can still decode partial entity identity from \(\Delta b\) (57--76\% accuracy, consistent with cell-based entity--role interaction in \citealt{dai2026cell}). To test whether cross-model transfer relies on that residual entity signal, we project out the recipient's top-128 static semantic directions via \((I - P_s P_s^\top)\) before injection \citep{ravfogel2020null,belrose2023leace}. Transfer survives intact (100.3\% Basic and 95.4\% Natural-context retention; Figure~\ref{fig:factorization}b and Appendix Table~\ref{tab:h2_readout_erasure}), showing that decodable entity identity in \(\Delta b\) is causally non-essential for revising contextual roles.

Two-hop reasoning establishes a functional double dissociation between the two interfaces (Table~\ref{tab:h2_multihop}, Figure~\ref{fig:factorization}c, and Appendix Tables~\ref{tab:multihop_d5}--\ref{tab:multihop_d6}):
\begin{itemize}
  \item \textbf{Parametric factual two-hop bridging.} When a query depends on retrieving an intermediate parametric entity \citep{meng2022locating,biran2024hopping}, replacing that bridge state via unpaired \ikey\ recovers 70.7\% of native explicit bridging (0.265 vs.\ 0.374), 70.6\% of implicit bridging (0.130 vs.\ 0.182), and repairs 39.2\% of failed queries. Gain/Drop decomposition (Appendix Table~\ref{tab:multihop_d5}) shows that only \ikey\ yields positive target-logit gains (\(+1.05\) to \(+1.53\)); \sem\ and Random orthogonal gains stem mainly from suppressing the original answer. Applying \bind\ directly to an absolute first-hop entity state reaches only 0.082 (Appendix~\ref{app:factual}).
  \item \textbf{Contextual two-hop binding.} When both hops are supplied in context (person \(\to\) item \(\to\) box), updating the contextual role pointer via \bind\ across the shared \([0.2,0.5]\) window reaches 0.287 flip rate (93.3\% pooled recovery of the 0.307 native reference), outperforming layer-matched \ikey\ (0.107) by \(2.7\times\) and \sem\ (0.077) by \(3.7\times\). Single peak-layer injection collapses every method to the noise floor (0.022--0.059), as does replacing the intermediate bridge state (0.001--0.004).
\end{itemize}
Parametric value replacement and contextual role revision rely on geometrically and functionally distinct residual interfaces \citep{wang2024grokked}.

\section{Architectural Invariance}
\label{sec:invariance}

Does the causal binding interface depend on self-attention, parameter count, residual width, or dense feed-forward computation? We test each architectural axis independently under the same validation-calibrated protocol.

\subsection{Sequence Mixers: Hybrid, SSM, and Linear RNN}
\label{sec:mixers}

\begin{figure}[t]
\centering
\includegraphics[width=0.96\linewidth]{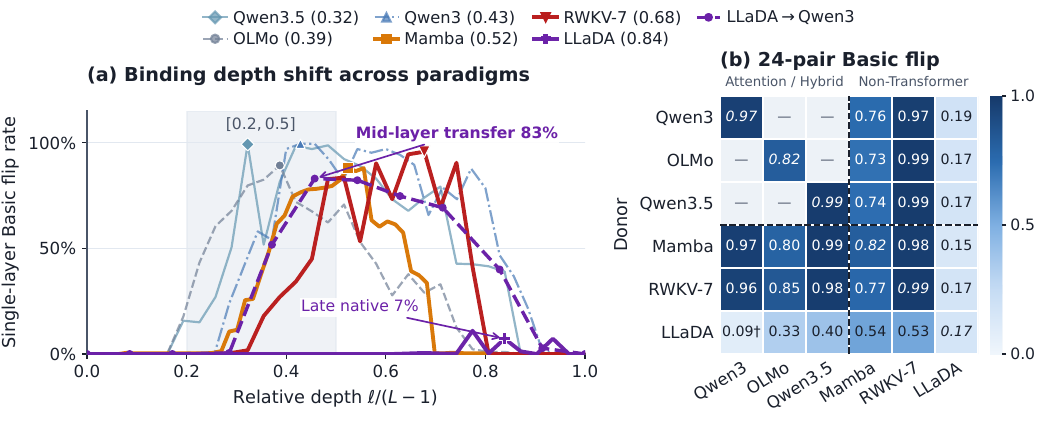}
\caption{\textbf{Peak binding depth shifts later in attention-free models, where matched windows restore transfer, while LLaDA-1.5 decouples mid-layer geometry from late writes.} \textbf{(a)}~Single-layer Within-model curves across six 4,096D paradigms (validation peaks shift from 0.323 Hybrid to 0.524 Mamba, 0.677 RWKV-7, and 0.839 LLaDA-1.5), overlaid with single-layer \(\text{LLaDA-1.5}\to\text{Qwen3-8B}\) transfer peaking at 0.457 (0.830 flip). \textbf{(b)}~Basic flip matrix across all 24 cross-paradigm pairs at calibrated windows (\(\dagger\): late-window transfer under Qwen3-8B's large native margin).}
\label{fig:cross_paradigm}
\end{figure}

We first examine hybrid Qwen3.5-9B, which interleaves Gated DeltaNet recurrent blocks with Gated Attention blocks \citep{yang2025gateddeltanet,qiu2025gatedattention}. Across all four dense-attention donors transferring into Qwen3.5-9B, \bind\ tracks recipient-native efficacy equally closely after both block types (96.6\% recovery after Gated DeltaNet vs.\ 95.3\% after Gated Attention; Appendix Figure~\ref{fig:hybrid}a). Across 184 matched pair--layer observations in the core suite, debiased linear CKA of role contrasts strongly predicts layerwise counterfactual flips even after controlling for relative depth (\(r_{\mathrm{GC}}=0.714\), depth-adjusted \(r_{\mathrm{adj}}=0.708\), pair-clustered 95\% CI \([0.620, 0.784]\); Appendix Figure~\ref{fig:hybrid}b).

Removing self-attention altogether across 4,096D Falcon3-Mamba-7B (selective state-space model; \citealt{zuo2024falconmamba}) and RWKV-7 7.2B (linear RNN; \citealt{peng2025rwkv7}) reveals a systematic shift in \emph{binding depth} (Figure~\ref{fig:cross_paradigm}a). Dense and hybrid attention models peak early in the residual stream (relative depth 0.323--0.429), while Mamba peaks at 0.524 and RWKV-7 at 0.677, consistent with recurrent mixers accumulating contextual associations across layers in fixed-size state without direct pairwise attention.

Once donor and recipient layers are paired by normalized position within each model's validation-calibrated window, cross-paradigm transfer recovers near-native efficacy across every attention-free pair (Figure~\ref{fig:cross_paradigm}b and Appendix Tables~\ref{tab:cross_paradigm}--\ref{tab:paradigms_holm}). Dense\(\leftrightarrow\)RWKV-7 reaches 0.943 Basic and 0.829 Natural-context flip; Dense\(\leftrightarrow\)Mamba reaches 0.814 Basic and 0.728 Natural-context flip; and attention-free bidirectional Mamba\(\leftrightarrow\)RWKV-7 transfer holds alongside top-128 semantic erasure (while static \sem\ stays at 0.000--0.004). Self-attention is unnecessary to expose a compatible causal binding interface.

\subsection{Scale, Residual Width, and Low-Rank Saturation}
\label{sec:scale}

\begin{table}[!htbp]
  \centering
  \footnotesize
  \renewcommand{\arraystretch}{1.08}
  \setlength{\tabcolsep}{4.5pt}
  \caption{\textbf{Cross-scale (1.7B--14B) and cross-width (2,048D--5,120D) binding transfer across 24 directed pairs.} Within-family pairs cover all 12 off-diagonal directions among Qwen3-1.7B/4B/8B/14B (2.5\(\times\) width, 8.2\(\times\) parameter span); cross-family pairs connect three 4,096D non-Qwen3 families (OLMo-3-7B, Ministral-3-8B, Qwen3.5-9B) bidirectionally with Qwen3-1.7B (2,048D) and Qwen3-14B (5,120D) on the four core tasks. Sig.\ counts Holm-adjusted McNemar passes against Random orthogonal (\(p<0.01\)); Wilcoxon \dld\ tests also pass 96/96.}
  \label{tab:cross_scale}
  \begin{adjustbox}{max width=\linewidth}
    \begin{tabular}{llccccccc}
      \toprule
      Regime (pairs) & Task & Within & \bind\ Flip & \bind\ Rec. & \dld & \sem\ Flip & Rand.\ Flip & Sig. \\
      \midrule
      \multirow{4}{*}{Within-family (12)} & Basic & 0.921 & \textbf{0.934} & \textbf{1.014} & 14.78 & 0.000 & 0.000 & 12/12 \\
      & Shuffled-order & 0.850 & \textbf{0.848} & \textbf{0.998} & 13.03 & 0.000 & 0.000 & 12/12 \\
      & Multi-token & 0.605 & \textbf{0.605} & \textbf{1.001} & 9.17 & 0.000 & 0.000 & 12/12 \\
      & Natural-context & 0.756 & \textbf{0.763} & \textbf{1.010} & 10.66 & 0.002 & 0.001 & 12/12 \\
      \grouprule
      \multirow{4}{*}{Cross-family (12)} & Basic & 0.884 & \textbf{0.908} & \textbf{1.027} & 12.15 & 0.002 & 0.000 & 12/12 \\
      & Shuffled-order & 0.808 & \textbf{0.801} & \textbf{0.990} & 11.20 & 0.004 & 0.001 & 12/12 \\
      & Multi-token & 0.642 & \textbf{0.641} & \textbf{0.999} & 8.13 & 0.002 & 0.001 & 12/12 \\
      & Natural-context & 0.759 & \textbf{0.759} & \textbf{0.997} & 9.86 & 0.011 & 0.000 & 12/12 \\
      \bottomrule
    \end{tabular}
  \end{adjustbox}
\end{table}

\begin{figure}[t]
\centering
\includegraphics[width=0.96\linewidth]{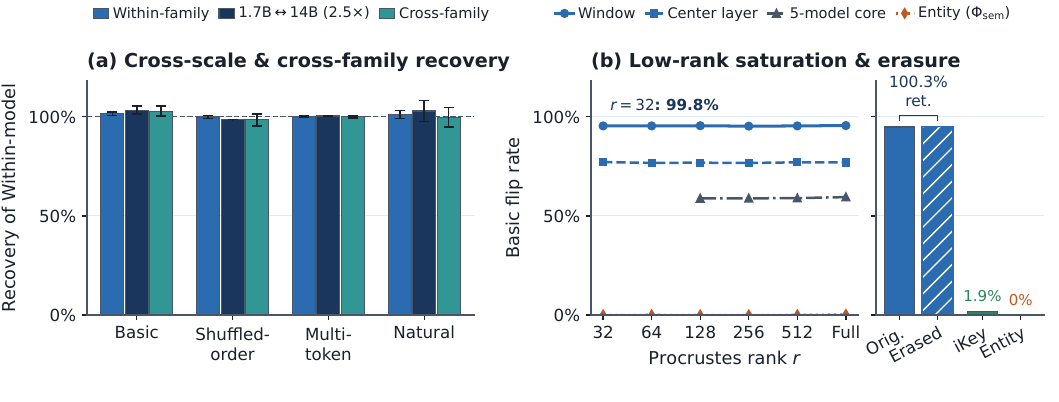}
\caption{\textbf{Binding transfer is invariant across an 8.2\(\times\) parameter and 2.5\(\times\) width span (1.7B--14B, 2,048D--5,120D) and saturates by rank 32.} \textbf{(a)}~Recovery of within-model efficacy across all four tasks for within-family pairs (Qwen3 1.7B--14B, 12 pairs), the 1.7B\(\leftrightarrow\)14B endpoints (2.5\(\times\) width gap), and cross-family pairs (12 pairs; 95\% bootstrap CIs). \textbf{(b)}~Left: rank sweep comparing cross-width windowed and central-layer \bind\ (8 pairs; rank 32 retains 99.8\% of full-rank transfer), the five-model core sweep, and \sem. Right: Basic flips before (94.8\%) and after top-128 semantic erasure (95.1\%, 100.3\% retention) vs.\ peak-layer unpaired \ik\ (1.9\%, 4/12 trust-gate passes) and \sem\ (0.0\%).}
\label{fig:cross_scale}
\end{figure}

To test whether the binding interface scales across model sizes and residual widths, we evaluate 24 directed pairs spanning 1.7B--14B parameters and a 2.5\(\times\) residual-width gap (2,048D--5,120D): all 12 off-diagonal within-family pairs among Qwen3-1.7B/4B/8B/14B, plus 12 cross-family pairs connecting OLMo-3-7B, Ministral-3-8B, and Qwen3.5-9B (4,096D) bidirectionally with Qwen3-1.7B (2,048D) and Qwen3-14B (5,120D) (Table~\ref{tab:cross_scale}, Figure~\ref{fig:cross_scale}, and Appendix Tables~\ref{tab:scaling_operating}--\ref{tab:scaling_stage4}).

Across all 96 pair--task evaluations, \bind\ passes Holm-adjusted McNemar and Wilcoxon tests (96/96) and matches recipient-native edits across both within-family and cross-family width gaps (Table~\ref{tab:cross_scale} and Figure~\ref{fig:cross_scale}a), while \sem\ and Random stay \(\le 0.011\). Two structural findings tie this scaling behavior directly back to Section~\ref{sec:factorization}. First, truncating the cross-width map to rank \(r=32\) retains 99.8\% of full-rank Basic transfer and survives top-128 semantic erasure (100.3\% retention; Figure~\ref{fig:cross_scale}b). Second, peak-layer unpaired \ikey\ passes its trust gate on only 4/12 within-family cross-width directions and drops to 0.019 Basic flip. Together, these results explain why wider models stay causally compatible with smaller ones: expanding residual width primarily increases capacity along high-variance static axes (which drown out unsupervised global matching across widths), while dynamic contextual binding stays anchored in a compact, width-invariant subspace of roughly rank 32.

\subsection{Sparse Mixture-of-Experts}
\label{sec:ext-moe}

Sparse top-\(k\) expert routing introduces discrete, input-dependent gating after every attention layer that could in principle deflect or cancel linear residual edits. We test Qwen3-30B-A3B (\(L=48, d=2{,}048\), 128-choose-8 MoE; \citealt{yang2025qwen3}) across 6 directed pairs with Qwen3-1.7B (an equal-width 2,048D dense Qwen3 control), Qwen3-8B, and OLMo-3-7B (Table~\ref{tab:ext_architectures} in Section~\ref{sec:iterative} and Appendix Tables~\ref{tab:ext_operating}, \ref{tab:ext_moe_pairs}).

Across all 24 pair--task evaluations, \bind\ matches recipient-native edits (0.605--0.887 mean flips; 24/24 Holm-significant vs.\ Random orthogonal \(\le 0.011\)). On the equal-width 2,048D control (\(\text{Qwen3-1.7B}\leftrightarrow\text{Qwen3-30B-A3B}\)), unrotated Identity fails (0.005 / 0.000 Basic flip), confirming that independent MoE and dense pre-training produce distinct coordinate frames; \bind\ reaches 0.910 / 0.960 Basic flip, saturates by rank 32 (0.915 / 0.965), and survives top-128 semantic erasure (0.915 / 0.935).

\begin{figure}[t]
\centering
\includegraphics[width=0.98\linewidth]{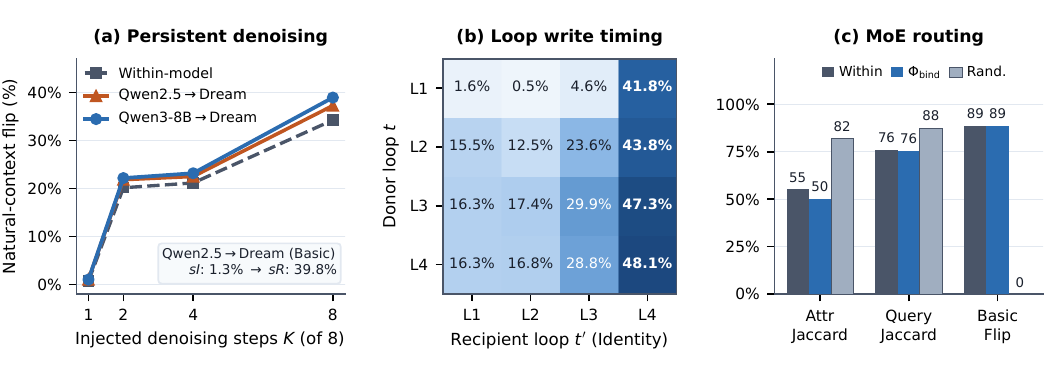}
\caption{\textbf{Transfer succeeds across iterative denoising, looped depth, and sparse MoE when edits align with coordinates and write timing.} \textbf{(a)}~Dream-7B Natural-context flip during 8-step greedy denoising as the edit is applied for \(K\in\{1,2,4,8\}\) steps: single-step writes (\(K=1\)) are overwritten, while persistent writes (\(K=8\)) restore native efficacy; inset compares norm-matched \(sI\) vs.\ rotated \(sR\) on \(\text{Qwen2.5}\to\text{Dream}\) Basic. \textbf{(b)}~Ouro-2.6B unrotated Identity Basic flip from donor Loop \(t\) to recipient Loop \(t'\): contrasts converge (Loop 3\(\leftrightarrow\)4 ID Cos 0.981), and any loop transfers into final Loop 4 while early writes are overwritten. \textbf{(c)}~Qwen3-30B-A3B post-window top-8 router Jaccard and Basic flip: \bind\ mirrors native routing across stability strata.}
\label{fig:ext_mechanisms}
\end{figure}

Recording downstream top-8 router logits after the injection window reveals why sparse gating preserves linear transfer, overturning the intuition that routing shifts signal disruption (Figure~\ref{fig:ext_mechanisms}c and Appendix Table~\ref{tab:ext_moe_router}). Norm-matched Random orthogonal edits leave downstream routing largely unchanged (query-token top-8 Jaccard 0.873--0.878) yet produce 0.000 flips. A causal binding update intentionally redirects expert selection: \bind\ induces the same routing shift as native Within-model edits across all three donors (query Jaccard 0.754--0.756 vs.\ Within 0.761; router flip rate 0.798--0.800 vs.\ Within 0.790). Splitting prompts at the median query-router Jaccard gives nearly equal recovery in high- and low-stability strata (1.01 vs.\ 1.00), showing that once a mapped edit enters the recipient's binding coordinates, discrete top-\(k\) gates respond to it just as they do to a native state update.

\section{Iterative Computation and Adaptation}
\label{sec:iterative}

\begin{table*}[t]
  \centering
  \footnotesize
  \renewcommand{\arraystretch}{1.08}
  \setlength{\tabcolsep}{3.4pt}
  \caption{\textbf{Binding transfer across sparse MoE (Section~\ref{sec:ext-moe}), looped depth (Section~\ref{sec:ext-looped}), and AR-initialized masked diffusion (Section~\ref{sec:ext-diffusion}).} All windows and gains are calibrated on the held-out validation set (Appendix Table~\ref{tab:ext_operating}). Sig.\ counts directions beating Random orthogonal under Holm-adjusted McNemar tests ($p<0.01$); Wilcoxon \dld\ tests pass 88/88 across all four tasks. Complete four-task, rank-32, semantic-erasure, and diagnostic breakdowns appear in Appendix~\ref{app:extended}.}
  \label{tab:ext_architectures}
  \begin{adjustbox}{max width=\linewidth}
    \begin{tabular}{@{}llcccccccc@{}}
      \toprule
      \multirow{2}{*}{Architecture} & \multirow{2}{*}{Model (window)} & \multirow{2}{*}{Pairs} & \multicolumn{3}{c}{Basic} & \multicolumn{3}{c}{Natural-context} & \multirow{2}{*}{Mechanism diagnostic} \\
      \cmidrule(lr){4-6}\cmidrule(lr){7-9}
      &  &  & \bind & Rec. & Sig. & \bind & Rec. & Sig. &  \\
      \midrule
      Sparse MoE & Qwen3-30B-A3B (0.38--0.68) & 6 & \textbf{0.887} & 0.983 & 6/6 & \textbf{0.713} & 0.900 & 6/6 & Qry Jacc.\ 0.755 (Within 0.761) \\
      Looped depth & Ouro-2.6B (0.70--1.00) & 4 & \textbf{0.686} & 0.949 & 4/4 & \textbf{0.639} & 0.989 & 4/4 & Loop 3$\leftrightarrow$4 ID Cos 0.981 \\
      MoE + Looped & Inkling-2-Mini (0.57--0.87) & 6 & \textbf{0.750} & 0.976 & 6/6 & \textbf{0.692} & 0.991 & 6/6 & Pass 2$\leftrightarrow$3 0.771; Qry J 0.843 \\
      AR-init diff. & Dream-7B (0.52--0.82) & 6 & \textbf{0.396} & 0.831 & 5/6 & \textbf{0.357} & 1.193 & 6/6 & Nat.\ $K\!=\!1\!\to\!8$: 0.010$\to$0.389 \\
      \bottomrule
    \end{tabular}
  \end{adjustbox}
\end{table*}

Single-pass models read and write each layer once under a fixed training objective. Two further mechanisms test the boundaries of the shared causal interface: \emph{iterative computation}, where weight-tied loops (Section~\ref{sec:ext-looped}) or masked denoising passes (Section~\ref{sec:ext-diffusion}) repeatedly rewrite the same residual positions, and \emph{continued adaptation}, where comparing bidirectional diffusion adaptation against causal autoregressive post-training (Section~\ref{sec:post-training}) isolates what preserves or rotates the binding coordinates.

\subsection{Looped Depth and MoE Composition}
\label{sec:ext-looped}

Weight-tied looped Transformers recycle the same physical weights across multiple recurrent passes, testing both whether binding coordinates remain stationary across loops and whether later passes overwrite earlier interventions. We evaluate dense looped Ouro-2.6B (48 physical layers \(\times\) 4 loops \(= 192\) logical steps, \(d=2{,}048\); \citealt{zhu2025ouro}) across 4 directed pairs with Qwen3-8B and OLMo-3-7B, indexing each intervention site by \((\text{physical layer}, \text{loop step})\). Calibration places Ouro-2.6B's active window in its final pass (peak at logical step 176, Loop 4, relative depth 0.921), where \bind\ reaches 0.637--0.686 mean flips across all four tasks (16/16 Holm-significant; Table~\ref{tab:ext_architectures} and Appendix Table~\ref{tab:ext_ouro_pairs}).

Cross-loop diagnostics uncover a clear write-timing rule (Figure~\ref{fig:ext_mechanisms}b and Appendix Tables~\ref{tab:ext_ouro_loops}--\ref{tab:ext_ouro_ut}). Binding coordinates converge rapidly across passes (active-layer original-coordinate contrast cosine rises from 0.909 for Loop 2\(\leftrightarrow\)3 to 0.981 for Loop 3\(\leftrightarrow\)4), so under unrotated cross-loop Identity injection, role contrasts from \emph{any} loop flip outputs once injected into final Loop 4 (0.418--0.481 Basic flip), while edits written into early Loop 1 are overwritten by later passes (0.016--0.163). Sweeping recurrent depth \(T\in\{1,2,3,4\}\) confirms this overwrite dynamics: concentrating edits in the final active pass improves transfer monotonically with depth (Within 0.315\(\to\)0.481; \(\text{Qwen3-8B}\to\text{Ouro}\) 0.329\(\to\)0.418), while spreading the same gain across all loops dilutes efficacy at \(T=4\) (0.264--0.272).

Even if sparse MoE (Section~\ref{sec:ext-moe}) and looped depth each preserve linear transfer in isolation, combining them could compound routing divergence across repeated passes. Testing Inkling-2-Mini (24 physical layers with L6--L17 looped \(3\times = 48\) logical steps, \(d=2{,}304\), 8/128 MoE; \citealt{thinkingmachines2026inkling}) across 6 directed pairs with Qwen3-8B, Qwen3-30B-A3B, and Ouro-2.6B rules out such interaction failure (Table~\ref{tab:ext_architectures} and Appendix Tables~\ref{tab:ext_inkling_pairs}--\ref{tab:ext_inkling_diag}). Once calibrated to its final looped pass (pass 3, relative depth 0.723), \bind\ matches recipient-native edits across all four tasks (0.592--0.750 mean flips, 24/24 Holm-significant; 0.980 and 0.733 Basic flips bidirectionally with Qwen3-8B), with stable pass-to-pass coordinates (pass 2\(\leftrightarrow\)3 ID Cos 0.771) and native-matched downstream routing (query Jaccard 0.840--0.849 vs.\ Within 0.843).

\subsection{Iterative Denoising in Masked Diffusion}
\label{sec:ext-diffusion}

From-scratch masked-diffusion LLaDA-1.5 \citep{nie2025llada,zhu2025llada15} shows a sharp asymmetry under single-step injection (Figure~\ref{fig:cross_paradigm} and Appendix Table~\ref{tab:llada_qwen3_diag}): it exports usable mid-layer role contrasts to Qwen3-8B (0.830 single-layer Basic flip at depth 0.457), yet incoming single-step edits rarely flip LLaDA-1.5 itself (14.7--18.8\% Basic flip), and its validation peak sits near the output (depth 0.839).

To separate how bidirectional diffusion adaptation alters the binding basis from why single-step edits fail, we compare autoregressive-initialized (AR-initialized) Dream-7B \citep{ye2025dream} against its parent Qwen2.5-7B-Instruct \citep{yang2024qwen25}, Qwen3-8B, and LLaDA-1.5 across 6 directed pairs (Table~\ref{tab:ext_architectures} and Appendix Tables~\ref{tab:ext_dream_pairs}--\ref{tab:ext_dream_steps}). Diffusion adaptation shifts the validation peak later from Qwen2.5's 0.556 to Dream-7B's 0.667, yet Dream-7B transfers bidirectionally with both autoregressive models and exports to LLaDA-1.5 (21/24 Holm-significant McNemar, 24/24 Wilcoxon; the three non-significant cases are \(\text{LLaDA-1.5}\to\text{Dream-7B}\)).

Comparing unscaled Identity (\(I\)), norm-matched Scaled Identity (\(sI\)), and rotated \bind\ (\(sR\)) between parent Qwen2.5 and Dream-7B decomposes diffusion adaptation into two geometric effects (Appendix Table~\ref{tab:ext_dream_decomp}): a \(2\times\) residual norm shift and an orthogonal coordinate rotation (mean ID Cos 0.299 vs.\ debiased linear CKA 0.802, max 0.962). Once norm-matched on \(\text{Qwen2.5}\to\text{Dream}\) (\(s=0.50\)), unrotated \(sI\) collapses near zero (Basic 0.013, Natural-context 0.060), while Procrustes rotation \(sR\) restores transfer to 0.398 and 0.372 (Figure~\ref{fig:ext_mechanisms}a inset). On the reverse direction \(\text{Dream}\to\text{Qwen2.5}\) (\(s=2.00\)), calibrated native Qwen2.5 edits slightly overshoot on Basic, so unscaled \(I\) appears higher than \(sR\) there only because partial projection onto the rotated target subspace (\(\cos\approx 0.31\)) damps the effective step size; on Shuffled-order, where overshoot does not mask rotation error, \(sR\) outperforms both \(I\) and \(sI\) in flip rate (0.620 vs.\ 0.563 / 0.520) and validity (0.973 vs.\ 0.920 / 0.840).

Sweeping injection persistence \(K\in\{1,2,4,8\}\) during 8-step greedy denoising resolves the single-step failure (Figure~\ref{fig:ext_mechanisms}a and Appendix Table~\ref{tab:ext_dream_steps}). On Natural-context, a single-step edit (\(K=1\)) is nearly erased by later denoising passes (0.007--0.010 across native and transferred donors), while persisting the mapped edit across all 8 steps raises flips monotonically to 0.342--0.389 (Basic rises from 0.070--0.133 to 0.233--0.307). Iterative denoising obeys the same write-timing law as looped depth: transient early edits are overwritten unless the update remains active through convergence.

\subsection{Autoregressive Post-Training Lineages}
\label{sec:post-training}

Unlike bidirectional diffusion adaptation, standard autoregressive post-training preserves binding coordinates in place without rotation. Across 16 directed checkpoint pairs spanning OLMo-3, Ministral-3, Qwen3, and Qwen3.5 lineages (Appendix Tables~\ref{tab:stage4_posttrain} and~\ref{tab:posttraining_d1}--\ref{tab:posttraining_d2}), unrotated Identity achieves 0.807 Basic flip (97.9\% of native) versus 0.820 for fitted \bind\ (99.5\%), accompanied by 0.932 mean original-coordinate contrast cosine. Pairing this finding with Section~\ref{sec:ext-diffusion} isolates what moves the binding basis: instruction and reasoning fine-tuning under a causal objective modify behavior atop stable binding axes \citep{prakash2024finetuning,venhoff2026base}, whereas switching the training objective to bidirectional masked denoising (Qwen2.5\(\to\)Dream-7B) rotates and rescales those axes (ID Cos 0.299, \(2\times\) norm shift) while preserving their internal contrast geometry (CKA 0.802).

\section{Discussion, Limitations, and Conclusion}
\label{sec:discussion}

\paragraph{Interface convergence without circuit identity.}
Our results extend representational convergence \citep{huh2024platonic} from static factual geometry to a \emph{shared causal interface} for dynamic working memory. A shared causal interface does not imply that independent models use matching internal circuits or share a single universal coordinate origin. Upstream retrieval, entity mixing, and rebinding pathways differ across dense attention, Gated DeltaNet, Mamba, RWKV-7, and sparse MoE \citep{gurarieh2026mixing,oh2026rebinding,kim2026bridge}. A low-rank scaled-orthogonal map aligns the update directions in the residual stream, and the recipient model's own downstream computation executes the state revision \citep{elhage2021framework}. Transitive two-hop chaining across eight three-model bridges (retaining 99.5--100.9\% of direct transfer) shows that these pairwise linear maps compose as a compatible family of coordinate transforms.

\paragraph{Two requirements for transfer and implications for latent communication.}
Across every architecture tested, cross-model counterfactual transfer succeeds when two conditions are met: (1)~aligning coordinate direction and scale (\(R, s\)) inside the semantically separable, low-rank binding subspace, and (2)~matching write timing so subsequent computation does not overwrite the edit. Single-pass dense, hybrid, attention-free, and sparse MoE models satisfy both conditions at a validation-calibrated depth window, where sparse routers follow the edited residual without obstructing it. Weight-tied looped Transformers require writing in the final converged pass, and masked-diffusion models require persisting the edit across denoising steps. Together with the two-hop double dissociation (Section~\ref{sec:factorization}) and the contrast between autoregressive post-training (coordinates fixed in place) and diffusion adaptation (coordinates rotated and rescaled), these findings provide concrete design principles for cross-model latent communication systems such as StateBridge, XBridge, and CrossReplay \citep{peng2026statebridge,yang2026xbridge,zhang2026crossreplay}: transferring parametric recall calls for an aligned entity key, while revising dynamic working memory calls for an additive role contrast delivered at the recipient's active write phase.

\paragraph{Limitations.}
Three limitations bound the scope of our study. First, our experiments span 1.7B to 30.5B parameters, leaving frontier models beyond 30B untested; whether rank-32 saturation and MoE routing invariance persist at larger scales remains open. Second, our benchmarks focus on short, controlled contextual programs; longer contexts with repeated updates, delayed queries, and nested scopes are needed to probe sustained selectivity and the associative-recall limits of fixed-size recurrent state in attention-free models \citep{gu2024mamba,peng2025rwkv7,arora2024zoology,merrill2024illusion}. Third, although persistent multi-step injection restores native-level transfer in AR-initialized Dream-7B, we did not evaluate multi-step persistence on from-scratch masked diffusion such as LLaDA-1.5 \citep{nie2025llada}; whether from-scratch diffusion recovers autoregressive-level transfer under persistent editing remains to be tested.

\paragraph{Conclusion.}
A closed-form role contrast mapped from one independently trained language model can substitute for a recipient's native counterfactual edit across 1.7B--30.5B scales, 2.5\(\times\) residual widths, attention-free mixers, sparse MoE layers, weight-tied looped depth, and multi-step masked diffusion. Representational convergence across modern sequence-modeling paradigms extends from static factual knowledge to a compact, semantically separable causal interface for dynamic working memory.

\bibliographystyle{acl_natbib}
\bibliography{references}

@inproceedings{huh2024platonic,
  title = {Position: The Platonic Representation Hypothesis},
  author = {Huh, Minyoung and Cheung, Brian and Wang, Tongzhou and Isola, Phillip},
  year = {2024},
  booktitle = {International Conference on Machine Learning}
}

@inproceedings{feng2024binding,
  title = {How do Language Models Bind Entities in Context?},
  author = {Feng, Jiahai and Steinhardt, Jacob},
  year = {2024},
  booktitle = {International Conference on Learning Representations},
  eprint = {2310.17191},
  archivePrefix = {arXiv}
}

@inproceedings{dai2024ordering,
  title = {Representational Analysis of Binding in Language Models},
  author = {Dai, Qin and Heinzerling, Benjamin and Inui, Kentaro},
  year = {2024},
  booktitle = {Conference on Empirical Methods in Natural Language Processing}
}

@inproceedings{yang2025symbolic,
  title = {Emergent Symbolic Mechanisms Support Abstract Reasoning in Large Language Models},
  author = {Yang, Yukang and Campbell, Declan Iain and Huang, Kaixuan and Wang, Mengdi and Cohen, Jonathan D. and Webb, Taylor Whittington},
  year = {2025},
  booktitle = {International Conference on Machine Learning}
}

@inproceedings{dai2026cell,
  title = {Cell-Based Representation of Relational Binding in Language Models},
  author = {Dai, Qin and Heinzerling, Benjamin and Inui, Kentaro},
  year = {2026},
  booktitle = {Annual Meeting of the Association for Computational Linguistics},
  eprint = {2604.19052},
  archivePrefix = {arXiv}
}

@inproceedings{oh2026rebinding,
  title = {A retrieval conditioned rebinding circuit for dynamic entity tracking in large language models},
  author = {Oh, Soyoung and Demberg, Vera},
  year = {2026},
  booktitle = {Conference on Empirical Methods in Natural Language Processing}
}

@inproceedings{lippl2026algotrace,
  title = {{AlgoTrace}: Algorithmic Primitives and Compositional Geometry of Reasoning in Language Models},
  author = {Lippl, Samuel and Mcgee, Thomas Austin and Lopez, Kimberly and Pan, Ziwen and Zhang, Pierce and Ziadi, Salma and Eberle, Oliver and Momennejad, Ida},
  year = {2026},
  booktitle = {International Conference on Machine Learning}
}

@inproceedings{gurarieh2026mixing,
  title = {Mixing Mechanisms: How Language Models Retrieve Bound Entities In-Context},
  author = {Gur-Arieh, Yoav and Geva, Mor and Geiger, Atticus},
  year = {2026},
  booktitle = {International Conference on Learning Representations},
  eprint = {2510.06182},
  archivePrefix = {arXiv}
}

@misc{cheng2026plato,
  title = {Plato's Key},
  author = {Cheng, Vivien and Liu, Jerry and Yau, Morris and R{\'e}, Chris},
  year = {2026},
  url = {https://hazyresearch.stanford.edu/blog/2026-11-25-platos-key},
  howpublished = {Hazy Research technical blog}
}

@misc{zheng2026ikey,
  title = {Identifiable Key: Aligning Language Models with No Paired Data},
  author = {Zheng, Yujia},
  year = {2026},
  url = {https://yjzheng.com/ikey/},
  howpublished = {Project report and public software}
}

@inproceedings{huang2025concepts,
  title = {Cross-model Transferability among Large Language Models on the Platonic Representations of Concepts},
  author = {Huang, Youcheng and Huang, Chen and Feng, Duanyu and Lei, Wenqiang and Lv, Jiancheng},
  year = {2025},
  booktitle = {Annual Meeting of the Association for Computational Linguistics}
}

@misc{cardenas2026activation,
  title = {Architecture-Dependent Causal Transfer of Activation States Across Large Language Models},
  author = {Cardenas Piepereit, Fernando},
  year = {2026},
  eprint = {2608.16347},
  archivePrefix = {arXiv},
  note = {arXiv:2608.16347}
}

@misc{peng2026statebridge,
  title = {{StateBridge}: Training-free Hidden-state Alignment for Latent Communication in {LLM} Multi-Agent Systems},
  author = {Peng, Yanwen and Zhang, Delvin Ce and Wang, Xi and Aletras, Nikolaos},
  year = {2026},
  eprint = {2608.13317},
  archivePrefix = {arXiv},
  note = {arXiv:2608.13317}
}

@misc{yang2026xbridge,
  title = {{XBridge}: Entity-Grounded Latent Bridge for Heterogeneous {LLM} Communication},
  author = {Yang, Wooseong and Huang, Wei-Chieh and Zhang, Weizhi and Wang, Yu and Yu, Philip S. and Lee, Junhyun},
  year = {2026},
  eprint = {2608.11676},
  archivePrefix = {arXiv},
  note = {arXiv:2608.11676}
}

@misc{zhang2026crossreplay,
  title = {{CrossReplay}: Prefix Caching Across Hybrid Language Models},
  author = {Zhang, Zimo and Liu, Yirui and Qin, Zhan and Shao, Jiawei and Ren, Kui and Li, Xuelong},
  year = {2026},
  eprint = {2612.10955},
  archivePrefix = {arXiv},
  note = {arXiv:2612.10955}
}

@misc{mai2026stitching,
  title = {Revisiting Model Stitching In the Foundation Model Era},
  author = {Mai, Zheda and Zhang, Ke and Wang, Fu-En and Wang, Zixiao Ken and Chen, Albert Y. C. and Xia, Lu and Sun, Min and Chao, Wei-Lun and Kuo, Ching-Hao},
  year = {2026},
  eprint = {2603.12433},
  archivePrefix = {arXiv},
  note = {arXiv:2603.12433}
}

@misc{fung2026stress,
  title = {Stress-Testing Plato's Key Across Training Corpora},
  author = {Fung, Maxwell and Omidvar, Arman},
  year = {2026},
  eprint = {2612.12233},
  archivePrefix = {arXiv},
  note = {arXiv:2612.12233}
}

@article{schonemann1966procrustes,
  title = {A Generalized Solution of the Orthogonal Procrustes Problem},
  author = {Sch{\"o}nemann, Peter H.},
  year = {1966},
  doi = {10.1007/BF02289451},
  journal = {Psychometrika}
}

@inproceedings{kornblith2019cka,
  title = {Similarity of Neural Network Representations Revisited},
  author = {Kornblith, Simon and Norouzi, Mohammad and Lee, Honglak and Hinton, Geoffrey},
  year = {2019},
  booktitle = {International Conference on Machine Learning}
}

@misc{thomas2026stitching,
  title = {Cross-Model Stitching Transfers Answers, Not Computation},
  author = {Thomas, Rohan},
  year = {2026},
  howpublished = {Zenodo preprint},
  doi = {10.5281/zenodo.22072247},
}

@inproceedings{kim2023entity,
  title = {Entity Tracking in Language Models},
  author = {Kim, Najoung and Schuster, Sebastian},
  booktitle = {Proceedings of the 61st Annual Meeting of the Association for Computational Linguistics (Volume 1: Long Papers)},
  pages = {3835--3855},
  year = {2023},
}

@inproceedings{prakash2024finetuning,
  title = {Fine-Tuning Enhances Existing Mechanisms: A Case Study on Entity Tracking},
  author = {Prakash, Nikhil and Shaham, Tamar Rott and Haklay, Tal and Belinkov, Yonatan and Bau, David},
  booktitle = {International Conference on Learning Representations},
  year = {2024},
}

@misc{prakash2025lookbacks,
  title = {Language Models use Lookbacks to Track Beliefs},
  author = {Prakash, Nikhil and Shapira, Natalie and Sharma, Arnab Sen and Riedl, Christoph and Belinkov, Yonatan and Shaham, Tamar Rott and Bau, David and Geiger, Atticus},
  year = {2025},
  eprint = {2505.14685},
  archivePrefix = {arXiv},
  note = {arXiv:2505.14685},
}

@inproceedings{biran2024hopping,
  title = {Hopping Too Late: Exploring the Limitations of Large Language Models on Multi-Hop Queries},
  author = {Biran, Eden and Gottesman, Daniela and Yang, Sohee and Geva, Mor and Globerson, Amir},
  booktitle = {Proceedings of the 2024 Conference on Empirical Methods in Natural Language Processing},
  pages = {14113--14130},
  year = {2024},
}

@inproceedings{todd2024function,
  title = {Function Vectors in Large Language Models},
  author = {Todd, Eric and Li, Millicent L. and Sharma, Arnab Sen and Mueller, Aaron and Wallace, Byron C. and Bau, David},
  booktitle = {International Conference on Learning Representations},
  year = {2024},
}

@inproceedings{hendel2023taskvectors,
  title = {In-Context Learning Creates Task Vectors},
  author = {Hendel, Roee and Geva, Mor and Globerson, Amir},
  booktitle = {Findings of the Association for Computational Linguistics: EMNLP 2023},
  pages = {9318--9333},
  year = {2023},
}

@article{olsson2022induction,
  title = {In-context Learning and Induction Heads},
  author = {Olsson, Catherine and Elhage, Nelson and Nanda, Neel and Joseph, Nicholas and DasSarma, Nova and Henighan, Tom and Mann, Ben and Askell, Amanda and Bai, Yuntao and Chen, Anna and Conerly, Tom and Drain, Dawn and Ganguli, Deep and Hatfield-Dodds, Zac and Hernandez, Danny and Johnston, Scott and Jones, Andy and Kernion, Jackson and Lovitt, Liane and Ndousse, Kamal and Amodei, Dario and Brown, Tom and Clark, Jack and Kaplan, Jared and McCandlish, Sam and Olah, Chris},
  journal = {Transformer Circuits Thread},
  year = {2022},
  eprint = {2209.11895},
  archivePrefix = {arXiv},
}

@inproceedings{merrill2024illusion,
  title = {The Illusion of State in State-Space Models},
  author = {Merrill, William and Petty, Jackson and Sabharwal, Ashish},
  booktitle = {Proceedings of the 41st International Conference on Machine Learning},
  series = {Proceedings of Machine Learning Research},
  volume = {235},
  year = {2024},
  eprint = {2404.08819},
  archivePrefix = {arXiv},
}

@inproceedings{wang2024grokked,
  title = {Grokked Transformers are Implicit Reasoners: A Mechanistic Journey to the Edge of Generalization},
  author = {Wang, Boshi and Yue, Xiang and Su, Yu and Sun, Huan},
  booktitle = {Advances in Neural Information Processing Systems},
  year = {2024},
  eprint = {2405.15071},
  archivePrefix = {arXiv},
}

@inproceedings{kim2026bridge,
  title = {Bridge Routing Heads: Where Multilingual Multi-hop Reasoning Lives in {LLMs}},
  author = {Kim, Seunghan and Choe, Minyeong and Kim, Hyunil and Cho, Haehyun},
  booktitle = {Proceedings of the 2026 Conference on Empirical Methods in Natural Language Processing},
  pages = {59179--59195},
  year = {2026},
}

@inproceedings{lenc2015understanding,
  title = {Understanding Image Representations by Measuring Their Equivariance and Equivalence},
  author = {Lenc, Karel and Vedaldi, Andrea},
  booktitle = {Proceedings of the IEEE Conference on Computer Vision and Pattern Recognition},
  year = {2015},
}

@inproceedings{bansal2021stitching,
  title = {Revisiting Model Stitching to Compare Neural Representations},
  author = {Bansal, Yamini and Nakkiran, Preetum and Barak, Boaz},
  booktitle = {Advances in Neural Information Processing Systems},
  volume = {34},
  year = {2021},
}

@inproceedings{moschella2023relative,
  title = {Relative Representations Enable Zero-Shot Latent Space Communication},
  author = {Moschella, Luca and Maiorca, Valentino and Fumero, Marco and Norelli, Antonio and Locatello, Francesco and Rodol{\`a}, Emanuele},
  booktitle = {International Conference on Learning Representations},
  year = {2023},
}

@inproceedings{maiorca2023latent,
  title = {Latent Space Translation via Semantic Alignment},
  author = {Maiorca, Valentino and Moschella, Luca and Norelli, Antonio and Fumero, Marco and Locatello, Francesco and Rodol{\`a}, Emanuele},
  booktitle = {Advances in Neural Information Processing Systems},
  volume = {36},
  year = {2023},
  eprint = {2311.00664v2},
  archivePrefix = {arXiv},
}

@inproceedings{norelli2023asif,
  title = {{ASIF}: Coupled Data Turns Unimodal Models to Multimodal Without Training},
  author = {Norelli, Antonio and Fumero, Marco and Maiorca, Valentino and Moschella, Luca and Rodol{\`a}, Emanuele and Locatello, Francesco},
  booktitle = {Advances in Neural Information Processing Systems},
  volume = {36},
  year = {2023},
}

@inproceedings{lahner2024direct,
  title = {On the Direct Alignment of Latent Spaces},
  author = {L{\"a}hner, Zorah and Moeller, Michael},
  booktitle = {Proceedings of the First Workshop on Unifying Representations in Neural Models (UniReps)},
  series = {Proceedings of Machine Learning Research},
  volume = {243},
  year = {2024},
}

@inproceedings{raghu2017svcca,
  title = {{SVCCA}: Singular Vector Canonical Correlation Analysis for Deep Learning Dynamics and Interpretability},
  author = {Raghu, Maithra and Gilmer, Justin and Yosinski, Jason and Sohl-Dickstein, Jascha},
  booktitle = {Advances in Neural Information Processing Systems},
  volume = {30},
  year = {2017},
}

@misc{klabunde2025robustness,
  title = {Revisiting the Relation Between Robustness and Universality},
  author = {Klabunde, Max and Caspari, Laura and Lemmerich, Florian},
  year = {2025},
  eprint = {2510.19427},
  archivePrefix = {arXiv},
  note = {arXiv:2510.19427},
}

@article{elhage2021framework,
  title = {A Mathematical Framework for Transformer Circuits},
  author = {Elhage, Nelson and Nanda, Neel and Olsson, Catherine and Henighan, Tom and Joseph, Nicholas and Mann, Ben and Askell, Amanda and Bai, Yuntao and Chen, Anna and Conerly, Tom and DasSarma, Nova and Drain, Dawn and Ganguli, Deep and Hatfield-Dodds, Zac and Hernandez, Danny and Jones, Andy and Kernion, Jackson and Lovitt, Liane and Ndousse, Kamal and Amodei, Dario and Brown, Tom and Clark, Jack and Kaplan, Jared and McCandlish, Sam and Olah, Chris},
  journal = {Transformer Circuits Thread},
  year = {2021},
}

@inproceedings{park2024linear,
  title = {The Linear Representation Hypothesis and the Geometry of Large Language Models},
  author = {Park, Kiho and Choe, Yo Joong and Veitch, Victor},
  booktitle = {Proceedings of the 41st International Conference on Machine Learning},
  series = {Proceedings of Machine Learning Research},
  volume = {235},
  pages = {39643--39666},
  year = {2024},
}

@inproceedings{geiger2024das,
  title = {Finding Alignments Between Interpretable Causal Variables and Distributed Neural Representations},
  author = {Geiger, Atticus and Wu, Zhengxuan and Potts, Christopher and Icard, Thomas and Goodman, Noah D.},
  booktitle = {Proceedings of the Third Conference on Causal Learning and Reasoning},
  series = {Proceedings of Machine Learning Research},
  volume = {236},
  year = {2024},
}

@inproceedings{meng2022locating,
  title = {Locating and Editing Factual Associations in {GPT}},
  author = {Meng, Kevin and Bau, David and Andonian, Alex and Belinkov, Yonatan},
  booktitle = {Advances in Neural Information Processing Systems},
  volume = {35},
  year = {2022},
}

@inproceedings{belrose2023leace,
  title = {{LEACE}: Perfect Linear Concept Erasure in Closed Form},
  author = {Belrose, Nora and Schneider-Joseph, David and Ravfogel, Shauli and Cotterell, Ryan and Raff, Edward and Biderman, Stella},
  booktitle = {Advances in Neural Information Processing Systems},
  volume = {36},
  year = {2023},
}

@misc{turner2023steering,
  title = {Steering Language Models With Activation Engineering},
  author = {Turner, Alexander Matt and Thiergart, Lisa and Leech, Gavin and Udell, David and Vazquez, Juan J. and Mini, Ulisse and MacDiarmid, Monte},
  year = {2023},
  eprint = {2308.10248},
  archivePrefix = {arXiv},
  note = {arXiv:2308.10248},
}

@inproceedings{wu2023boundlessdas,
  title = {Interpretability at Scale: Identifying Causal Mechanisms in {Alpaca}},
  author = {Wu, Zhengxuan and Geiger, Atticus and Icard, Thomas and Potts, Christopher and Goodman, Noah},
  booktitle = {Advances in Neural Information Processing Systems},
  volume = {36},
  year = {2023},
}

@inproceedings{marks2024geometry,
  title = {The Geometry of Truth: Emergent Linear Structure in Large Language Model Representations of True/False Datasets},
  author = {Marks, Samuel and Tegmark, Max},
  booktitle = {First Conference on Language Modeling},
  year = {2024},
}

@inproceedings{ravfogel2020null,
  title = {Null It Out: Guarding Protected Attributes by Iterative Nullspace Projection},
  author = {Ravfogel, Shauli and Elazar, Yanai and Gonen, Hila and Twiton, Michael and Goldberg, Yoav},
  booktitle = {Proceedings of the 58th Annual Meeting of the Association for Computational Linguistics},
  pages = {7237--7256},
  year = {2020},
}

@inproceedings{yang2025gateddeltanet,
  title = {Gated Delta Networks: Improving {Mamba2} with Delta Rule},
  author = {Yang, Songlin and Kautz, Jan and Hatamizadeh, Ali},
  booktitle = {International Conference on Learning Representations},
  year = {2025},
}

@inproceedings{qiu2025gatedattention,
  title = {Gated Attention for Large Language Models: Non-linearity, Sparsity, and Attention-Sink-Free},
  author = {Qiu, Zihan and Wang, Zekun and Zheng, Bo and Huang, Zeyu and Wen, Kaiyue and Yang, Songlin and Men, Rui and Yu, Le and Huang, Fei and Huang, Suozhi and Liu, Dayiheng and Zhou, Jingren and Lin, Junyang},
  booktitle = {Advances in Neural Information Processing Systems},
  year = {2025},
}

@inproceedings{gu2024mamba,
  title = {Mamba: Linear-Time Sequence Modeling with Selective State Spaces},
  author = {Gu, Albert and Dao, Tri},
  booktitle = {First Conference on Language Modeling},
  year = {2024},
}

@inproceedings{arora2024zoology,
  title = {Zoology: Measuring and Improving Recall in Efficient Language Models},
  author = {Arora, Simran and Eyuboglu, Sabri and Timalsina, Aman and Johnson, Isys and Poli, Michael and Zou, James and Rudra, Atri and R{\'e}, Christopher},
  booktitle = {International Conference on Learning Representations},
  year = {2024},
}

@misc{olmo2025olmo3,
  title = {{Olmo} 3},
  author = {{Team Olmo} and Ettinger, Allyson and others},
  year = {2025},
  eprint = {2512.13961},
  archivePrefix = {arXiv},
  note = {arXiv:2512.13961},
}

@misc{liu2026ministral3,
  title = {{Ministral} 3},
  author = {Liu, Alexander H. and Khandelwal, Kartik and Subramanian, Sandeep and Jouault, Victor and others},
  year = {2026},
  eprint = {2601.08584},
  archivePrefix = {arXiv},
  note = {arXiv:2601.08584},
}

@misc{yang2025qwen3,
  title = {{Qwen3} Technical Report},
  author = {Yang, An and Li, Anfeng and Yang, Baosong and Zhang, Beichen and others},
  year = {2025},
  eprint = {2505.09388},
  archivePrefix = {arXiv},
  note = {arXiv:2505.09388},
}

@misc{qwen2026qwen35,
  title = {{Qwen3.5}: Towards Native Multimodal Agents},
  author = {{Qwen Team}},
  howpublished = {Official Technical Blog},
  month = {February},
  year = {2026},
  url = {https://qwen.ai/blog?id=qwen3.5}
}

@misc{gemma2026gemma4,
  title = {{Gemma} 4 Technical Report},
  author = {{Gemma Team, Google DeepMind}},
  year = {2026},
  eprint = {2607.02770},
  archivePrefix = {arXiv},
  note = {arXiv:2607.02770},
}

@inproceedings{venhoff2026base,
  title = {Base Models Know How to Reason, Thinking Models Learn When},
  author = {Venhoff, Constantin and Arcuschin, Iv{\'a}n and Torr, Philip and Conmy, Arthur and Nanda, Neel},
  booktitle = {International Conference on Machine Learning},
  year = {2026},
  eprint = {2510.07364},
  archivePrefix = {arXiv},
}

@misc{zuo2024falconmamba,
  title = {Falcon Mamba: The First Competitive Attention-free 7B Language Model},
  author = {Zuo, Jingwei and Velikanov, Maksim and Chahed, Ilyas and Belkada, Younes and Kunsch, Georges and Hacid, Hakim and Almazrouei, Ebtesam},
  year = {2024},
  eprint = {2410.05355},
  archivePrefix = {arXiv},
  note = {arXiv:2410.05355}
}

@misc{peng2025rwkv7,
  title = {{RWKV-7} ``Goose'' with Expressive Dynamic State Evolution},
  author = {Peng, Bo and Zhang, Ruichong and Goldstein, Daniel and Alcaide, Eric and Du, Haowen and Hou, Alon and Lin, Jiaju and Liu, Jiaxing and Lu, Janna and Merrill, William and Song, Guangyu and Tan, Kaifeng and Utpala, Saiteja and Wilce, Nathan and Wind, Johan S. and Wu, Tianyi and Wuttke, Daniel and Zhou-Zheng, Christian},
  year = {2025},
  eprint = {2503.14456},
  archivePrefix = {arXiv},
  note = {arXiv:2503.14456}
}

@misc{nie2025llada,
  title = {Large Language Diffusion Models},
  author = {Nie, Shen and Zhu, Fengqi and You, Zebin and Zhang, Xiaolu and Ou, Jingyang and Hu, Jun and Zhou, Jun and Lin, Yankai and Wen, Ji-Rong and Li, Chongxuan},
  year = {2025},
  eprint = {2502.09992},
  archivePrefix = {arXiv},
  note = {arXiv:2502.09992}
}

@misc{zhu2025llada15,
  title = {{LLaDA 1.5}: Variance-Reduced Preference Optimization for Large Language Diffusion Models},
  author = {Zhu, Fengqi and Wang, Rongzhen and Nie, Shen and Zhang, Xiaolu and Wu, Chunwei and Hu, Jun and Zhou, Jun and Chen, Jianfei and Lin, Yankai and Wen, Ji-Rong and Li, Chongxuan},
  year = {2025},
  eprint = {2505.19223},
  archivePrefix = {arXiv},
  note = {arXiv:2505.19223}
}

@article{zhu2025ouro,
  title   = {Scaling Latent Reasoning via Looped Language Models},
  author  = {Zhu, Rui-Jie and Wang, Zixuan and Hua, Kai and Zhang, Tianyu and Li, Ziniu and Que, Haoran and Wei, Boyi and Wen, Zixin and Yin, Fan and Xing, He and others},
  journal = {arXiv preprint arXiv:2510.25741},
  year    = {2025}
}

@misc{ye2025dream,
  title         = {Dream 7B: Diffusion Large Language Models},
  author        = {Ye, Jiacheng and Xie, Zhihui and Zheng, Lin and Gao, Jiahui and Wu, Zirui and Jiang, Xin and Li, Zhenguo and Kong, Lingpeng},
  year          = {2025},
  eprint        = {2508.15487},
  archivePrefix = {arXiv},
  primaryClass  = {cs.CL},
  url           = {https://arxiv.org/abs/2508.15487}
}

@misc{yang2024qwen25,
  title         = {Qwen2.5 Technical Report},
  author        = {Yang, An and Yang, Baosong and Zhang, Beichen and Hui, Binyuan and Zheng, Bo and Yu, Bowen and Li, Chengyuan and Liu, Dayiheng and Huang, Fei and Wei, Haoran and others},
  year          = {2024},
  eprint        = {2412.15115},
  archivePrefix = {arXiv},
  primaryClass  = {cs.CL},
  url           = {https://arxiv.org/abs/2412.15115}
}

@misc{thinkingmachines2026inkling,
  title         = {Inkling 2 Mini},
  author        = {{Thinking Machines Lab}},
  year          = {2026},
  howpublished  = {\url{https://thinkingmachines.ai/news/inkling-2-mini/}},
  note          = {Model weights at \url{https://huggingface.co/thinkingmachines/Inkling-2-Mini}}
}

\clearpage
\appendix
\counterwithin{table}{section}
\counterwithin{figure}{section}
\section{Protocol and Prompts}
\label{app:setup}

\begin{table}[!htbp]
\centering
\footnotesize
\renewcommand{\arraystretch}{1.08}
\setlength{\tabcolsep}{6.0pt}
\caption{\textbf{Core recipient architectures and frozen intervention operating points.} Layer indices are zero-based. Windowed transfer injects across the shared relative depth interval \([0.2,0.5]\) using frozen gain \(\alpha^*\) selected on held-out within-model edits; matched single-layer iKey comparisons (Table~\ref{tab:single_layer_ikey}) evaluate every recipient at its listed validation-selected peak layer.}
\label{tab:operating}
\begin{tabular}{llccc}
\toprule
Recipient & Sequence mixer & Residual width & Frozen \(\alpha^*\) & Peak layer \\
\midrule
OLMo-3-7B & Dense attention & 4,096 & 4.0 & 12 \\
Ministral-3-8B & Dense attention & 4,096 & 6.0 & 11 \\
Qwen3-8B & Dense attention & 4,096 & 6.0 & 15 \\
Qwen3.5-9B & Hybrid DeltaNet / Attn & 4,096 & 6.0 & 10 \\
Gemma-4-12B & Dense attention & 3,840 & 8.0 & 24 \\
\bottomrule
\end{tabular}
\end{table}

\begin{table}[!htbp]
\centering
\footnotesize
\renewcommand{\arraystretch}{1.08}
\setlength{\tabcolsep}{5.0pt}
\caption{\textbf{Experimental protocol, anchor construction, and statistical evaluation settings.} Settings are grouped into anchor fitting, intervention schedules, and downstream evaluation / inference.}
\label{tab:hyperparameters}
\begin{tabular}{@{}>{\raggedright\arraybackslash}p{.28\linewidth}>{\raggedright\arraybackslash}p{.68\linewidth}@{}}
\toprule
Setting & Specification \\
\midrule
\textbf{Entity anchors} & 2,000 unique paired entity prompts split into 1,500 pairs for fitting the centered affine static map \sem\ and 500 disjoint unseen entities for static retrieval. \\
\textbf{Role-contrast anchors} & Three-slot matched contrasts (600 groups \(\times\) 3 rotations) fit \bind; four-slot anchors supply means for extra-slot moves, while the four-slot transfer and extrapolation controls fit \bind\ only on three-slot contrasts. \\
\textbf{Single-layer \ik} & Independently sampled unpaired 100,000-entity lists (\(<0.01\%\) cross-model overlap, zero test-vocabulary overlap) with co-activation matching; trust gate at score 0.25 (cross-scale iKey uses independently shuffled samples from an 8,000-entity pool). \\
\grouprule
\textbf{Gain calibration} & Select \(\alpha^*\) on held-out within-model edits screened by untouched-role accuracy and valid rate; freeze \(\alpha^*\) for all cross-model transfers. \\
\textbf{Core window} & Relative depth \([0.2,0.5]\) with \(\alpha^*/|\mathcal{W}_B|\) distributed across recipient layers at annotated attribute sites. \\
\textbf{Gemma-4 recalibration} & Shifted relative window \([0.3,0.5]\) keeping \(\alpha^*=8.0\) fixed. \\
\textbf{Two-hop bridge edit} & Hard replacement or norm-matched soft blending (weight 0.75) applied across three bridge layers. \\
\grouprule
\textbf{Subspace diagnostics} & Rank sweeps at \(128, 256, 512,\) and maximal common fitted rank; rank-32 principal angles; top-128 recipient semantic erasure. \\
\textbf{Static retrieval} & Top-1, Top-5, and cosine similarity on the 500 disjoint unseen entity pairs per directed pair. \\
\textbf{Statistical inference} & 95\% percentile bootstrap confidence intervals (2,000 resamples); paired McNemar and Wilcoxon signed-rank tests with Holm--Bonferroni cutoff \(\alpha_{\mathrm{stat}}=0.01\). \\
\bottomrule
\end{tabular}
\end{table}

\paragraph{Prompt examples.}
Braces below denote template variables. The intervention leaves the prompt fixed and changes the residual at the selected attribute site. For a cyclic edit, the designated answer follows the value occupying the queried role after permutation. A nontarget query instead uses the original value of a role outside the local swap.

\begin{description}
\item[Basic binding.] \emph{\{Name A\} lives in \{City A\}. \{Name B\} lives in \{City B\}. \{Name C\} lives in \{City C\}. Question: Where does \{Name A\} live? Answer: \{Name A\} lives in}
\item[Shuffled-order binding.] \emph{\{Name A\} currently resides in \{City A\}. \{Filler sentence\}. \{Name B\} currently resides in \{City B\}. \{Longer filler sentence\}. \{Name C\} currently resides in \{City C\}. Question: Where does \{Name B\} reside? Answer: \{Name B\} resides in}
\item[Multi-token binding.] \emph{\{Full name A\} resides in \{City A\}. \{Full name B\} resides in \{City B\}. \{Full name C\} resides in \{City C\}. Question: Where does \{Full name A\} reside? Answer: \{Full name A\} resides in}
\item[Natural-context binding.] \emph{Initially, the \{container A\} holds the \{item A\}. Initially, the \{container B\} holds the \{item B\}. Initially, the \{container C\} holds the \{item C\}. Next, a clerk checked the label on the \{container A\} and dusted the \{container B\} without moving anything inside. Question: What is inside the \{container A\}? Answer: Inside the \{container A\} is the}
\item[Two-hop reasoning.] Factual two-hop queries a parametric destination reached via an intermediate entity. In contextual two-hop, the prompt supplies both associations, for example \emph{\{Person A\} carries the \{item X\}. The \{item X\} is inside the \{box Y\}. Question: Which container holds the item carried by \{Person A\}? Answer: The container holding the item carried by \{Person A\} is the \ldots}
\end{description}

\paragraph{Shuffled-order indexing.}
All core, cross-scale, and cross-paradigm Shuffled-order evaluations index edited spans by surface sentence order on the same 400-prompt benchmark. The post-training evaluation (Table~\ref{tab:stage4_posttrain} and Table~\ref{tab:posttraining_d2}) indexes spans by pre-shuffle logical role ID; within-model and transferred edits are paired on identical prompts within each evaluation, so relative recovery remains directly comparable.

\FloatBarrier
\section{Additional Transfer Results}
\label{app:pairs}

\begin{figure}[!htbp]
\centering
\includegraphics[width=0.95\linewidth]{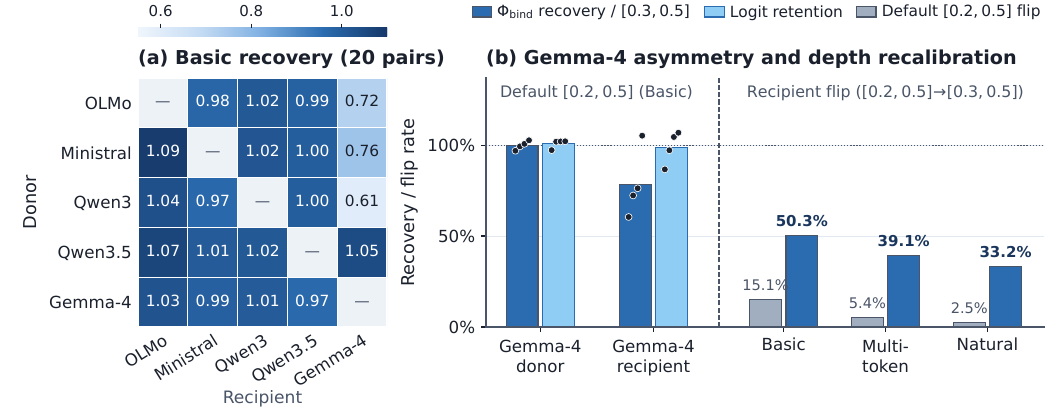}
\caption{\textbf{Directed Basic binding transfer is nearly symmetric across equal-width architectures, while Gemma-4 recipient asymmetry resolves under depth recalibration.} \textbf{(a)}~Pairwise Basic recovery of \bind\ relative to each recipient's within-model reference (diagonal dashes). \textbf{(b)}~Left: in the default \([0.2,0.5]\) window, Gemma-4 transfers well as a donor (0.97--1.03 Flip rec.; 0.97--1.02 Logit ret.) and retains strong logit margin as a recipient (0.87--1.07) despite reduced discrete flips (0.61--1.05; dots show individual pairs). Right: shifting the Gemma-4 recipient window to \([0.3,0.5]\) lifts \bind\ flip rates across Basic (\(15.1\%\to 50.3\%\)), Multi-token (\(5.4\%\to 39.1\%\) first-token; \(5.5\%\to 42.3\%\) greedy), and Natural-context (\(2.5\%\to 33.2\%\)).}
\label{fig:transfer}
\end{figure}

Figure~\ref{fig:transfer} and Table~\ref{tab:all_pair_details} disaggregate core \bind\ transfer across all 20 off-diagonal directions, showing uniform transfer across equal-width pairs and pinpointing the Gemma-4 recipient column addressed by depth recalibration (Section~\ref{sec:core-transfer}). Table~\ref{tab:single_layer_ikey} reports the peak-layer comparison against unpaired \ik, and Table~\ref{tab:causal_chaining} verifies transitive two-hop causal chaining (\(\Phi_{\mathrm{bind}}^{B\to C}\circ\Phi_{\mathrm{bind}}^{A\to B}\) vs.\ direct \(\Phi_{\mathrm{bind}}^{A\to C}\)) across eight three-model chains. Subsequent subsections report mechanism controls and unseen-role extrapolation (Tables~\ref{tab:boxswap_controls}--\ref{tab:unseen_slot4}), Gemma-4 recalibration (Table~\ref{tab:gemma4_recal}), static retrieval, semantic erasure, two-hop, and post-training lineage results (Tables~\ref{tab:h2_readout_erasure}--\ref{tab:posttraining_d2}), hybrid-mixer and cross-paradigm details (Appendix~\ref{app:paradigms}), cross-scale and cross-width details (Appendix~\ref{app:scaling}), and sparse MoE, looped-depth, and AR-initialized diffusion details (Appendix~\ref{app:extended}).

\begin{table}[!htbp]
\centering
\footnotesize
\renewcommand{\arraystretch}{1.08}
\setlength{\tabcolsep}{4.6pt}
\caption{\textbf{Pairwise \bind\ transfer across all 20 directed model pairs in the default \([0.2,0.5]\) window.} Scoring follows Table~\ref{tab:stage2_main} (first-token flip rate on Basic and Shuffled-order; greedy generation flip rate on Multi-token and Natural-context). Every equal-width pair and every outgoing Gemma-4 donor pair achieves near-unity recovery across all four tasks, isolating reduced discrete flips to incoming Gemma-4 directions prior to depth recalibration.}
\label{tab:all_pair_details}
\begin{adjustbox}{max width=\linewidth}
\begin{tabular}{llcccccccc}
\toprule
\multirow{2}{*}{Donor (source)} & \multirow{2}{*}{Recipient (target)} & \multicolumn{2}{c}{Basic} & \multicolumn{2}{c}{Shuffled-order} & \multicolumn{2}{c}{Multi-token} & \multicolumn{2}{c}{Natural-context} \\
\cmidrule(lr){3-4}\cmidrule(lr){5-6}\cmidrule(lr){7-8}\cmidrule(lr){9-10}
 & & Flip & Rec. & Flip & Rec. & Flip & Rec. & Flip & Rec. \\
\midrule
\multirow{4}{*}{OLMo-3-7B} & Ministral-3-8B & 0.767 & 0.978 & 0.695 & 0.977 & 0.659 & 0.994 & 0.534 & 0.902 \\
 & Qwen3-8B & 0.980 & 1.016 & 0.823 & 0.984 & 0.600 & 1.014 & 0.733 & 1.033 \\
 & Qwen3.5-9B & 0.983 & 0.992 & 0.750 & 0.896 & 0.604 & 1.000 & 0.983 & 1.000 \\
 & Gemma-4-12B & 0.139 & 0.724 & 0.193 & 0.826 & 0.047 & 0.786 & 0.022 & 0.833 \\
\grouprule
\multirow{4}{*}{Ministral-3-8B} & OLMo-3-7B & 0.900 & 1.094 & 0.796 & 1.044 & 0.738 & 1.006 & 0.677 & 1.049 \\
 & Qwen3-8B & 0.988 & 1.023 & 0.860 & 1.028 & 0.600 & 1.014 & 0.790 & 1.113 \\
 & Qwen3.5-9B & 0.990 & 1.000 & 0.807 & 0.964 & 0.604 & 1.000 & 0.980 & 0.997 \\
 & Gemma-4-12B & 0.146 & 0.763 & 0.193 & 0.826 & 0.055 & 0.929 & 0.022 & 0.833 \\
\grouprule
\multirow{4}{*}{Qwen3-8B} & OLMo-3-7B & 0.855 & 1.040 & 0.753 & 0.987 & 0.742 & 1.012 & 0.646 & 1.000 \\
 & Ministral-3-8B & 0.762 & 0.971 & 0.699 & 0.981 & 0.651 & 0.981 & 0.510 & 0.862 \\
 & Qwen3.5-9B & 0.990 & 1.000 & 0.783 & 0.936 & 0.604 & 1.000 & 0.980 & 0.997 \\
 & Gemma-4-12B & 0.116 & 0.605 & 0.162 & 0.696 & 0.042 & 0.714 & 0.022 & 0.833 \\
\grouprule
\multirow{4}{*}{Qwen3.5-9B} & OLMo-3-7B & 0.877 & 1.067 & 0.779 & 1.022 & 0.738 & 1.006 & 0.684 & 1.060 \\
 & Ministral-3-8B & 0.792 & 1.010 & 0.692 & 0.972 & 0.672 & 1.013 & 0.601 & 1.016 \\
 & Qwen3-8B & 0.980 & 1.016 & 0.860 & 1.028 & 0.600 & 1.014 & 0.833 & 1.174 \\
 & Gemma-4-12B & 0.202 & 1.053 & 0.247 & 1.058 & 0.076 & 1.286 & 0.035 & 1.333 \\
\grouprule
\multirow{4}{*}{Gemma-4-12B} & OLMo-3-7B & 0.845 & 1.027 & 0.769 & 1.009 & 0.725 & 0.988 & 0.639 & 0.989 \\
 & Ministral-3-8B & 0.780 & 0.994 & 0.695 & 0.977 & 0.672 & 1.013 & 0.538 & 0.911 \\
 & Qwen3-8B & 0.973 & 1.008 & 0.839 & 1.004 & 0.600 & 1.014 & 0.787 & 1.108 \\
 & Qwen3.5-9B & 0.960 & 0.970 & 0.747 & 0.892 & 0.604 & 1.000 & 0.973 & 0.990 \\
\bottomrule
\end{tabular}
\end{adjustbox}
\end{table}
\FloatBarrier

\subsection{Controls, Single-Layer iKey, and Causal Chaining}

Tables~\ref{tab:boxswap_controls} and~\ref{tab:layout_controls} supply the exact numbers behind Figure~\ref{fig:controls}, separating container-swap logical-versus-order dissociation from context-length and slot-count invariance. For swapped container tracking, mention-order flips are scored on the matched subset where mention order differs from the clean answer, alongside both overall and matched logical-role flip rates. Table~\ref{tab:unseen_slot4} reports full metrics for extrapolation to an unseen fourth role (Figure~\ref{fig:controls}d).

Table~\ref{tab:gemma4_recal} quantifies the Gemma-4-12B depth-window recalibration from Section~\ref{sec:core-transfer}, showing that moving from \([0.2,0.5]\) to \([0.3,0.5]\) lifts both within-model edits and \bind\ in lockstep while keeping all control baselines near the floor. Table~\ref{tab:single_layer_ikey} details the matched single-layer comparison against unpaired \ik, and Table~\ref{tab:causal_chaining} reports all eight three-model causal chains.

\begin{table}[!htbp]
  \centering
  \footnotesize
  \renewcommand{\arraystretch}{1.08}
  \setlength{\tabcolsep}{5.0pt}
  \caption{\textbf{Container-swap role dissociation across all 20 directed pairs.} Under \emph{No swap}, logical-role and mention-order targets coincide. Under \emph{Swapped}, moving containers decouples the two targets: on the matched subset where mention order differs from the clean answer, \bind\ follows the logical role (0.475; 0.574 overall) rather than mention order (0.185), matching within-model edits (0.507 vs.\ 0.174). Bold marks the best fitted cross-model alignment per condition.}
  \label{tab:boxswap_controls}
  \begin{adjustbox}{max width=\linewidth}
    \begin{tabular}{llcccccc}
      \toprule
      Condition & Method & Logical (all) & Logical (matched) & Order (matched) & Rec. & \dld & Valid \\
      \midrule
      \multirow{5}{*}{No swap} & Within-model & 0.428 & 0.428 & 0.428 & 1.000 & 4.31 & 0.986 \\
      \refrule{2-8}
      & Shuffled roles & 0.101 & 0.101 & 0.101 & 0.438 & 0.74 & 0.989 \\
      & Random orth. & 0.013 & 0.013 & 0.013 & 0.035 & 0.12 & 0.796 \\
      & \plato & 0.015 & 0.015 & 0.015 & 0.040 & 0.25 & 0.795 \\
      & \ours & \textbf{0.426} & \textbf{0.426} & 0.426 & \textbf{0.982} & \textbf{4.31} & 0.985 \\
      \grouprule
      \multirow{5}{*}{Swapped} & Within-model & 0.587 & 0.507 & 0.174 & 1.000 & 4.96 & 0.936 \\
      \refrule{2-8}
      & Shuffled roles & 0.107 & 0.010 & 0.231 & 0.171 & 0.79 & 0.991 \\
      & Random orth. & 0.012 & 0.008 & 0.041 & 0.017 & 0.52 & 0.798 \\
      & \plato & 0.034 & 0.042 & 0.039 & 0.056 & 0.88 & 0.773 \\
      & \ours & \textbf{0.574} & \textbf{0.475} & 0.185 & \textbf{0.955} & \textbf{4.99} & 0.926 \\
      \bottomrule
    \end{tabular}
  \end{adjustbox}
\end{table}

\begin{table}[!htbp]
  \centering
  \footnotesize
  \renewcommand{\arraystretch}{1.08}
  \setlength{\tabcolsep}{5.2pt}
  \caption{\textbf{Context-length and slot-count invariance controls across all 20 directed pairs.} Adding 0, 2, or 5 distractor sentences or introducing a fourth role at test time (\emph{4-slot (seen roles)}) preserves high recovery and 1.000 untouched-role accuracy for \bind. Bold marks the best fitted cross-model alignment per condition.}
  \label{tab:layout_controls}
  \begin{adjustbox}{max width=\linewidth}
    \begin{tabular}{llccccc}
      \toprule
      Control & Method & Flip & Untouched & Rec. & \dld & Valid \\
      \midrule
      \multirow{5}{*}{0 distractors} & Within-model & 0.809 & 1.000 & 1.000 & 10.03 & 1.000 \\
      \refrule{2-7}
      & Shuffled roles & 0.095 & 1.000 & 0.101 & 0.23 & 1.000 \\
      & Random orth. & 0.000 & 0.998 & 0.000 & 0.53 & 0.800 \\
      & \plato & 0.001 & 1.000 & 0.001 & 0.93 & 0.800 \\
      & \ours & \textbf{0.804} & 1.000 & \textbf{0.930} & \textbf{10.03} & 1.000 \\
      \grouprule
      \multirow{5}{*}{2 distractors} & Within-model & 0.657 & 1.000 & 1.000 & 8.74 & 0.966 \\
      \refrule{2-7}
      & Shuffled roles & 0.056 & 1.000 & 0.072 & 0.97 & 1.000 \\
      & Random orth. & 0.000 & 1.000 & 0.000 & 0.80 & 0.800 \\
      & \plato & 0.000 & 1.000 & 0.000 & 1.23 & 0.800 \\
      & \ours & \textbf{0.659} & 1.000 & \textbf{0.938} & \textbf{8.82} & 0.968 \\
      \grouprule
      \multirow{5}{*}{5 distractors} & Within-model & 0.555 & 1.000 & 1.000 & 7.66 & 0.987 \\
      \refrule{2-7}
      & Shuffled roles & 0.042 & 1.000 & 0.065 & 0.85 & 1.000 \\
      & Random orth. & 0.000 & 1.000 & 0.000 & 0.87 & 0.800 \\
      & \plato & 0.000 & 1.000 & 0.000 & 1.28 & 0.800 \\
      & \ours & \textbf{0.564} & 1.000 & \textbf{0.913} & \textbf{7.72} & 0.984 \\
      \grouprule
      \multirow{5}{*}{4-slot (seen roles)} & Within-model & 0.666 & 1.000 & 1.000 & 9.08 & 0.999 \\
      \refrule{2-7}
      & Shuffled roles & 0.003 & 1.000 & 0.005 & $-0.10$ & 1.000 \\
      & Random orth. & 0.000 & 0.980 & 0.010 & 0.76 & 0.804 \\
      & \plato & 0.000 & 0.991 & 0.000 & 1.05 & 0.817 \\
      & \ours & \textbf{0.649} & 1.000 & \textbf{0.856} & \textbf{8.98} & 0.998 \\
      \bottomrule
    \end{tabular}
  \end{adjustbox}
\end{table}

\begin{table}[!htbp]
  \centering
  \footnotesize
  \renewcommand{\arraystretch}{1.08}
  \setlength{\tabcolsep}{5.2pt}
  \caption{\textbf{Four-slot extrapolation to an unseen fourth role across all 20 directed pairs.} \bind\ is fitted only on three-slot contrasts (\(\{1,2,3\}\)), yet extrapolates to swapping role 1 into the unseen fourth role (\emph{4th-role flip} 0.516 vs.\ 0.536 within-model, 96.2\% retention) while preserving the two untouched roles jointly (1.000).}
  \label{tab:unseen_slot4}
  \begin{tabular}{lccccc}
    \toprule
    Method & Overall flip & 4th-role flip & \dld & Untouched (2,3) & Valid \\
    \midrule
    Within-model & 0.281 & 0.536 & 8.71 & 1.000 & 0.933 \\
    \refrule{1-6}
    Shuffled roles & 0.000 & 0.000 & $-0.25$ & 1.000 & 0.997 \\
    Random orth. & 0.000 & 0.000 & 0.83 & 0.990 & 0.809 \\
    \plato & 0.003 & 0.001 & 1.64 & 0.988 & 0.781 \\
    \ik\ (peak layer) & 0.100 & 0.200 & 6.09 & 1.000 & 0.911 \\
    \ours\ (3-slot only) & \textbf{0.265} & \textbf{0.516} & \textbf{8.37} & 1.000 & 0.929 \\
    \bottomrule
  \end{tabular}
\end{table}

\begin{table}[!htbp]
  \centering
  \footnotesize
  \renewcommand{\arraystretch}{1.08}
  \setlength{\tabcolsep}{4.6pt}
  \caption{\textbf{Gemma-4-12B depth-window recalibration across all four incoming cross-width directions (frozen \(\alpha^*=8.0\)).} Shifting the recipient window from \([0.2,0.5]\) to \([0.3,0.5]\) aligns injection with the mid-network phase where Gemma-4's binding--semantic angle approaches \(80^\circ\), raising \bind\ flip rates by 2.6--13.3\(\times\) across all four tasks while keeping \bind\ recovery at 96.8--100.9\% and baselines near the floor.}
  \label{tab:gemma4_recal}
  \begin{adjustbox}{max width=\linewidth}
    \begin{tabular}{lcccccccc}
      \toprule
      \multirow{2}{*}{Task (metric)} & \multicolumn{3}{c}{Default window \([0.2,0.5]\)} & \multicolumn{4}{c}{Recalibrated window \([0.3,0.5]\)} & \multirow{2}{*}{Gain} \\
      \cmidrule(lr){2-4}\cmidrule(lr){5-8}
      & Within & \bind\ Flip & \bind\ Rec. & Within & \bind\ Flip & \bind\ Rec. & Best base.\ Flip & \\
      \midrule
      Basic binding (1st-tok) & 0.191 & 0.151 & 0.786 & 0.499 & \textbf{0.503} & \textbf{1.009} & 0.065 & 3.3\(\times\) \\
      Shuffled-order (1st-tok) & 0.233 & 0.199 & 0.851 & 0.520 & \textbf{0.519} & \textbf{0.997} & 0.022 & 2.6\(\times\) \\
      Multi-token (1st-tok) & 0.058 & 0.054 & 0.933 & 0.401 & \textbf{0.391} & \textbf{0.976} & 0.048 & 7.2\(\times\) \\
      Multi-token (greedy) & 0.059 & 0.055 & 0.929 & 0.436 & \textbf{0.423} & \textbf{0.968} & 0.035 & 7.7\(\times\) \\
      Natural-context (1st-tok / gen) & 0.026 & 0.025 & 0.958 & 0.342 & \textbf{0.332} & \textbf{0.972} & 0.106 & 13.3\(\times\) \\
      \bottomrule
    \end{tabular}
  \end{adjustbox}
  \par\smallskip
  \begin{minipage}{\linewidth}
    \footnotesize
    \emph{Best base.\ Flip} reports the highest mean flip rate in the recalibrated window among Shuffled roles, Random orthogonal, \plato, and \ik.
  \end{minipage}
\end{table}

\begin{table}[!htbp]
  \centering
  \footnotesize
  \renewcommand{\arraystretch}{1.08}
  \setlength{\tabcolsep}{4.5pt}
  \caption{\textbf{Role-contrast Procrustes (\bind) outperforms entity (\sem) and unpaired global (\ikey) alignments at matched peak layers, especially across residual widths.} Left: macro-averages across all 20 directed pairs at validation-selected peak layers (Table~\ref{tab:operating}; first-token flip rate on Basic binding; greedy-completion flip rate on Natural-context binding). Right: flip rate stratified by width match, separating the 12 equal-width pairs (4,096D, 12/12 passing the \ikey\ 0.25 trust gate) from the 8 cross-width pairs involving Gemma-4 (3,840D, only 2/8 passing). Bold marks the best fitted cross-model alignment per column.}
  \label{tab:single_layer_ikey}
  \begin{adjustbox}{max width=\linewidth}
    \begin{tabular}{llccccccc}
      \toprule
      \multirow{2}{*}{Task} & \multirow{2}{*}{Method} & \multicolumn{5}{c}{All 20 directed pairs} & \multicolumn{2}{c}{Width regime (Flip)} \\
      \cmidrule(lr){3-7}\cmidrule(lr){8-9}
      & & Flip & Rec. & \dld & Untouched & Valid & Eq.-W (12) & Cross-W (8) \\
      \midrule
      \multirow{6}{*}{Basic} & Within-model & 0.856 & 1.000 & 10.97 & 1.000 & 0.986 & 0.903 & 0.786 \\
      \refrule{2-9}
      & Shuffled roles & 0.118 & 0.134 & 2.37 & 0.999 & 0.904 & 0.139 & 0.086 \\
      & Random orth. & 0.058 & 0.067 & 3.22 & 0.999 & 0.718 & 0.063 & 0.051 \\
      & \plato & 0.262 & 0.293 & 5.79 & 0.999 & 0.699 & 0.362 & 0.112 \\
      & \ik & 0.451 & 0.500 & 7.36 & 0.999 & 0.726 & 0.618 & 0.199 \\
      & \ours & \textbf{0.876} & \textbf{1.028} & \textbf{10.93} & 0.999 & 0.985 & \textbf{0.910} & \textbf{0.827} \\
      \grouprule
      \multirow{6}{*}{Natural-context} & Within-model & 0.740 & 1.000 & 8.94 & 0.996 & 0.915 & 0.772 & 0.692 \\
      \refrule{2-9}
      & Shuffled roles & 0.153 & 0.210 & 2.18 & 0.999 & 0.797 & 0.149 & 0.160 \\
      & Random orth. & 0.114 & 0.155 & 3.09 & 0.999 & 0.620 & 0.145 & 0.067 \\
      & \plato & 0.221 & 0.307 & 5.09 & 0.999 & 0.573 & 0.311 & 0.085 \\
      & \ik & 0.380 & 0.514 & 6.19 & 1.000 & 0.623 & 0.546 & 0.131 \\
      & \ours & \textbf{0.733} & \textbf{0.988} & \textbf{8.93} & 0.994 & 0.917 & \textbf{0.755} & \textbf{0.700} \\
      \bottomrule
    \end{tabular}
  \end{adjustbox}
\end{table}

\begin{table}[!htbp]
\centering
\footnotesize
\renewcommand{\arraystretch}{1.08}
\setlength{\tabcolsep}{4.0pt}
\caption{\textbf{Transitive causal chaining ($\Phi_{\mathrm{bind}}^{B\to C}\circ\Phi_{\mathrm{bind}}^{A\to B}$ vs.\ direct $\Phi_{\mathrm{bind}}^{A\to C}$) across eight three-model chains.} Composing two independently fitted maps across intermediate bridges (including cross-width Gemma-4 and hybrid Qwen3.5) preserves 99.5--100.9\% of direct transfer on Basic binding and 98.7--101.7\% on Natural-context binding, while maintaining high untouched-role accuracy and validity.}
\label{tab:causal_chaining}
\begin{adjustbox}{max width=\linewidth}
\begin{tabular}{lcccccccc}
\toprule
\multirow{2}{*}{Chain ($A \to B \to C$)} & \multicolumn{4}{c}{Basic binding} & \multicolumn{4}{c}{Natural-context} \\
\cmidrule(lr){2-5}\cmidrule(lr){6-9}
 & Chain & Direct & Ret. & Unt./Val. & Chain & Direct & Ret. & Unt./Val. \\
\midrule
OLMo-3 $\to$ Qwen3.5 $\to$ Ministral-3 & 0.767 & 0.767 & 1.000 & 0.997/0.998 & 0.543 & 0.534 & 1.017 & 0.948/0.990 \\
OLMo-3 $\to$ Gemma-4 $\to$ Ministral-3 & 0.767 & 0.767 & 1.000 & 0.997/0.998 & 0.533 & 0.534 & 0.999 & 0.944/0.990 \\
Qwen3 $\to$ OLMo-3 $\to$ Ministral-3 & 0.762 & 0.762 & 1.000 & 0.997/0.998 & 0.514 & 0.510 & 1.009 & 0.944/0.990 \\
Ministral-3 $\to$ Qwen3.5 $\to$ Qwen3 & 0.983 & 0.988 & 0.995 & 1.000/1.000 & 0.780 & 0.790 & 0.987 & 1.000/0.970 \\
Qwen3.5 $\to$ OLMo-3 $\to$ Qwen3 & 0.983 & 0.980 & 1.003 & 1.000/1.000 & 0.833 & 0.833 & 1.000 & 1.000/0.970 \\
Gemma-4 $\to$ Qwen3.5 $\to$ OLMo-3 & 0.853 & 0.845 & 1.009 & 1.000/0.995 & 0.646 & 0.639 & 1.011 & 0.996/1.000 \\
OLMo-3 $\to$ Ministral-3 $\to$ Qwen3.5 & 0.985 & 0.983 & 1.003 & 1.000/1.000 & 0.983 & 0.983 & 1.000 & 1.000/1.000 \\
Gemma-4 $\to$ Ministral-3 $\to$ Qwen3.5 & 0.960 & 0.960 & 1.000 & 1.000/1.000 & 0.967 & 0.973 & 0.993 & 1.000/1.000 \\
\midrule
Mean (8 chains) & 0.883 & 0.882 & \textbf{1.001} & 0.999/0.998 & 0.725 & 0.724 & \textbf{1.002} & 0.979/0.989 \\
\bottomrule
\end{tabular}
\end{adjustbox}
\end{table}

\FloatBarrier

\subsection{Erasure, Two-Hop, and Checkpoint Results}

Table~\ref{tab:h2_readout_erasure} reports the exact held-out static entity retrieval and top-128 semantic erasure numbers behind Figure~\ref{fig:factorization}b. Tables~\ref{tab:multihop_d5}--\ref{tab:multihop_d6} detail the two-hop interventions underlying Table~\ref{tab:h2_multihop} and Figure~\ref{fig:factorization}c, separating factual two-hop counterfactual transfer (hard replacement and soft blending), factual error repair, and contextual two-hop role edits. The Gain/Drop decomposition in Table~\ref{tab:multihop_d5} shows that \ik\ achieves positive target-logit gains (+1.05 to +1.53) on factual bridges, whereas Random orthogonal and \plato\ produce negative target gains (\(-1.70\) to \(-0.37\)), meaning their apparent \dld\ shifts stem primarily from suppressing the original answer rather than activating the counterfactual entity.

\paragraph{Factual-key intervention.}
\label{app:factual}
As an explicit-key control, we apply the binding fit to an absolute state by replacing the residual activation at the end of the first-hop clause in each recipient prompt with the paired counterfactual's first-hop key, scoring the full two-hop answer. Across the six measured directions, flip rate is 0.105 for \plato, 0.082 for \ours, and 0.034 for Random orthogonal (mean \dld\ 3.280, 2.830, and 2.510, respectively), with negative mean target-logit changes indicating suppression of the original answer rather than counterfactual activation.

\begin{table}[!htbp]
  \centering
  \footnotesize
  \renewcommand{\arraystretch}{1.08}
  \caption{\textbf{Static entity readout and dynamic causal mediation occupy complementary subspaces.} (a) Held-out static entity retrieval across all 20 directions (500 unseen entities per direction, zero overlap with the 1,500 fitting entities): \plato\ aligns static entity states, whereas \bind\ does not. (b) Orthogonal semantic-subspace erasure across six directed pairs: projecting each mapped \bind\ edit onto \((I-P_sP_s^\top)\) removes the top-128 recipient semantic directions while preserving 100.3\% of Basic binding and 95.4\% of Natural-context causal transfer.}
  \label{tab:h2_readout_erasure}
  \setlength{\tabcolsep}{4.5pt}
  \textbf{(a) Held-out static retrieval (20 dirs.)}\par\smallskip
  \begin{tabular}{lccc}
    \toprule
    Method & Top-1 & Top-5 & Cos \\
    \midrule
    Random orth. & 0.002 & 0.012 & 0.549 \\
    \plato & \textbf{0.846} & \textbf{0.936} & \textbf{0.749} \\
    \ours & 0.058 & 0.136 & 0.061 \\
    \bottomrule
  \end{tabular}
  \par\medskip
  \textbf{(b) Top-128 semantic erasure (6 dirs.)}\par\smallskip
  \begin{tabular}{lccc}
    \toprule
    Task & Orig. & Erased & Ret. \\
    \midrule
    Basic binding & 0.846 & 0.849 & 100.3\% \\
    Natural-context & 0.659 & 0.628 & 95.4\% \\
    \bottomrule
  \end{tabular}
\end{table}

\begin{table}[!htbp]
  \centering
  \footnotesize
  \renewcommand{\arraystretch}{1.08}
  \setlength{\tabcolsep}{4.6pt}
  \caption{\textbf{Complete factual two-hop counterfactual transfer across all 20 directed pairs (clean-correct subset).} Both explicit-key and implicit-bridge queries are evaluated under hard replacement and norm-matched soft blending (weight 0.75 over three layers). \emph{Gain} and \emph{Drop} decompose \dld\ into target-logit increase and original-logit suppression; negative Gain indicates suppression-driven margin shifts. Bold marks the best fitted cross-model alignment per block.}
  \label{tab:multihop_d5}
  \begin{adjustbox}{max width=\linewidth}
    \begin{tabular}{lllcccccc}
      \toprule
      Condition & Edit mode & Method & Flip & Rec. & \dld & Gain & Drop & Valid \\
      \midrule
      \multirow{4}{*}{Factual explicit} & \multirow{4}{*}{Hard replace} & Within-model & 0.374 & 1.000 & 7.97 & 2.20 & 5.77 & 0.409 \\
      \refrule{3-9}
      &  & Random orth. & 0.036 & 0.098 & 2.38 & $-1.43$ & 3.81 & 0.352 \\
      &  & \plato & 0.086 & 0.234 & 3.53 & $-0.40$ & 3.93 & 0.397 \\
      &  & \ik & \textbf{0.265} & \textbf{0.707} & \textbf{5.81} & \textbf{1.53} & 4.28 & 0.425 \\
      \grouprule
      \multirow{4}{*}{Factual explicit} & \multirow{4}{*}{Soft blend} & Within-model & 0.372 & 1.000 & 7.73 & 2.26 & 5.47 & 0.400 \\
      \refrule{3-9}
      &  & Random orth. & 0.034 & 0.092 & 2.18 & $-1.39$ & 3.57 & 0.347 \\
      &  & \plato & 0.077 & 0.209 & 3.07 & $-0.37$ & 3.44 & 0.358 \\
      &  & \ik & \textbf{0.244} & \textbf{0.654} & \textbf{5.31} & \textbf{1.42} & 3.89 & 0.411 \\
      \grouprule
      \multirow{4}{*}{Factual implicit} & \multirow{4}{*}{Hard replace} & Within-model & 0.182 & 1.000 & 2.24 & 1.47 & 0.77 & 0.786 \\
      \refrule{3-9}
      &  & Random orth. & 0.031 & 0.171 & 2.43 & $-1.70$ & 4.13 & 0.357 \\
      &  & \plato & 0.050 & 0.276 & 2.41 & $-1.15$ & 3.57 & 0.361 \\
      &  & \ik & \textbf{0.130} & \textbf{0.706} & 2.30 & \textbf{1.05} & 1.25 & 0.579 \\
      \grouprule
      \multirow{4}{*}{Factual implicit} & \multirow{4}{*}{Soft blend} & Within-model & 0.186 & 1.000 & 2.42 & 1.64 & 0.78 & 0.784 \\
      \refrule{3-9}
      &  & Random orth. & 0.031 & 0.168 & 2.17 & $-1.58$ & 3.76 & 0.349 \\
      &  & \plato & 0.044 & 0.236 & 2.28 & $-0.95$ & 3.23 & 0.354 \\
      &  & \ik & \textbf{0.120} & \textbf{0.633} & \textbf{2.30} & \textbf{1.19} & 1.12 & 0.609 \\
      \bottomrule
    \end{tabular}
  \end{adjustbox}
\end{table}

\begin{table}[!ht]
  \centering
  \footnotesize
  \renewcommand{\arraystretch}{1.08}
  \setlength{\tabcolsep}{6.5pt}
  \caption{\textbf{Factual two-hop bridge repair rates across all 20 directed pairs.} Each entry reports the fraction of recipient-failed two-hop factual queries repaired by injecting a donor's resolved first-hop state. Bold marks the best alignment per column.}
  \label{tab:multihop_rescue}
  \begin{tabular}{lcccc}
    \toprule
    \multirow{2}{*}{Method} & \multicolumn{2}{c}{Factual repair, explicit} & \multicolumn{2}{c}{Factual repair, implicit} \\
    \cmidrule(lr){2-3}\cmidrule(lr){4-5}
    & Hard replace & Soft blend & Hard replace & Soft blend \\
    \midrule
    Random orth. & 0.148 & 0.147 & 0.160 & 0.154 \\
    \plato & 0.208 & 0.211 & 0.166 & 0.178 \\
    \ik & \textbf{0.392} & \textbf{0.378} & \textbf{0.234} & \textbf{0.234} \\
    \bottomrule
  \end{tabular}
\end{table}

\begin{table}[!ht]
  \centering
  \footnotesize
  \renewcommand{\arraystretch}{1.08}
  \setlength{\tabcolsep}{4.6pt}
  \caption{\textbf{Layer-matched contextual two-hop role edits across 20 directed pairs (multi-layer \([0.2, 0.5]\) window for all methods).} Under this multi-layer window, \bind\ achieves 0.287 (93.3\% pooled recovery of the 0.307 within-model reference) with 99.4\% candidate validity, outperforming layer-matched \ikey\ (0.107, 34.7\% pooled recovery) by \(2.7\times\) and \plato\ (0.077, 25.2\%) by \(3.7\times\) (18/20 McNemar and 20/20 Wilcoxon Holm-significant against \ikey, \sem, and Random orth.). Under matched single peak-layer injection, all methods collapse to the noise floor (0.022--0.059). Bold marks the best fitted cross-model alignment.}
  \label{tab:multihop_d6}
  \begin{adjustbox}{max width=\linewidth}
    \begin{tabular}{lllcccc}
      \toprule
      Condition & Edit window & Method & Flip & Pooled Rec. & \dld & Valid \\
      \midrule
      \multirow{6}{*}{Role edit} & \multirow{6}{*}{\([0.2, 0.5]\) multi-layer} & Within-model & 0.307 & 1.000 & 4.35 & 0.992 \\
      \refrule{3-7}
      &  & Shuffled roles & 0.003 & 0.011 & 0.35 & 0.995 \\
      &  & Random orth. & 0.069 & 0.224 & 0.51 & 0.998 \\
      &  & \plato & 0.077 & 0.252 & 0.82 & 0.993 \\
      &  & \ik & 0.107 & 0.347 & 1.21 & 0.998 \\
      &  & \ours & \textbf{0.287} & \textbf{0.933} & \textbf{4.22} & 0.994 \\
      \bottomrule
    \end{tabular}
  \end{adjustbox}
\end{table}

\FloatBarrier

Tables~\ref{tab:stage4_posttrain}, \ref{tab:posttraining_d1}, and~\ref{tab:posttraining_d2} report the full post-training lineage comparison across all methods for Basic and Shuffled-order binding. OLMo and Ministral each contribute all six off-diagonal directions among their three checkpoints, while Qwen3 and Qwen3.5 each contribute the two bidirectional pairs between base and post-trained checkpoints. Because comparisons span complete trajectories, the coordinate preservation in Table~\ref{tab:stage4_posttrain} reflects net post-training invariance rather than any isolated training stage.

\begin{table}[!htbp]
  \centering
  \footnotesize
  \renewcommand{\arraystretch}{1.08}
  \setlength{\tabcolsep}{2.8pt}
  \caption{\textbf{Post-training lineages preserve binding coordinates in place without rotation across four model families (16 directed checkpoint pairs).} Unrotated \emph{Identity} transfer matches Procrustes-aligned \bind\ within 1.6\% recovery on average across both Basic and Shuffled-order binding, accompanied by high original-coordinate contrast cosine (ID Cos). \emph{All 16} weights every directed pair equally across chains (6 OLMo, 6 Ministral, 2 Qwen3, 2 Qwen3.5). Bold compares Identity against \bind\ per chain.}
  \label{tab:stage4_posttrain}
  \begin{adjustbox}{max width=\linewidth}
    \begin{tabular}{llccccc}
      \toprule
      \multirow{2}{*}{Chain (pairs)} & \multirow{2}{*}{Method} & \multicolumn{2}{c}{Basic binding} & \multicolumn{2}{c}{Shuffled-order} & \multirow{2}{*}{ID Cos} \\
      \cmidrule(lr){3-4}\cmidrule(lr){5-6}
      &  & Flip & Rec. & Flip & Rec. &  \\
      \midrule
      \multirow{2}{*}{OLMo (6)} & Identity & 0.777 & 0.949 & \textbf{0.228} & \textbf{0.928} & \multirow{2}{*}{0.907} \\
      & \ours & \textbf{0.798} & \textbf{0.975} & \textbf{0.228} & 0.927 &  \\
      \grouprule
      \multirow{2}{*}{Ministral (6)} & Identity & 0.748 & 0.986 & 0.175 & 0.969 & \multirow{2}{*}{0.939} \\
      & \ours & \textbf{0.762} & \textbf{1.003} & \textbf{0.182} & \textbf{1.000} &  \\
      \grouprule
      \multirow{2}{*}{Qwen3 (2)} & Identity & \textbf{0.919} & \textbf{1.026} & \textbf{0.207} & \textbf{1.001} & \multirow{2}{*}{0.938} \\
      & \ours & 0.915 & 1.022 & 0.204 & 0.985 &  \\
      \grouprule
      \multirow{2}{*}{Qwen3.5 (2)} & Identity & \textbf{0.964} & \textbf{1.000} & 0.253 & 0.987 & \multirow{2}{*}{0.983} \\
      & \ours & \textbf{0.964} & \textbf{1.000} & \textbf{0.260} & \textbf{1.012} &  \\
      \midrule
      \multirow{2}{*}{All 16 (pooled)} & Identity & 0.807 & 0.979 & 0.208 & 0.960 & \multirow{2}{*}{0.932} \\
      & \ours & \textbf{0.820} & \textbf{0.995} & \textbf{0.212} & \textbf{0.972} &  \\
      \bottomrule
    \end{tabular}
  \end{adjustbox}
\end{table}

\begin{table}[!ht]
  \centering
  \footnotesize
  \renewcommand{\arraystretch}{1.08}
  \setlength{\tabcolsep}{4.6pt}
  \caption{\textbf{Complete post-training checkpoint transfer on Basic binding across all four chains and pooled 16 directions.} \emph{ID Cos} is the original-coordinate contrast cosine shared across methods within each chain. Bold compares unrotated Identity against fitted alignments per chain.}
  \label{tab:posttraining_d1}
  \begin{adjustbox}{max width=\linewidth}
    \begin{tabular}{llcccccc}
      \toprule
      Chain (pairs) & Method & Flip & Rec. & \dld & Untouched & Valid & ID Cos \\
      \midrule
      \multirow{6}{*}{OLMo (6)} & Within-model & 0.817 & 1.000 & 15.81 & 1.000 & 0.978 & \multirow{6}{*}{0.907} \\
      \refrule{2-7}
      & Identity & 0.777 & 0.949 & 15.64 & 1.000 & 0.957 &  \\
      & Shuffled roles & 0.006 & 0.007 & 2.15 & 1.000 & 0.981 &  \\
      & Random orth. & 0.000 & 0.000 & 0.63 & 1.000 & 0.998 &  \\
      & \plato & 0.000 & 0.000 & 0.62 & 0.999 & 0.996 &  \\
      & \ours & \textbf{0.798} & \textbf{0.975} & \textbf{15.67} & 1.000 & 0.961 &  \\
      \grouprule
      \multirow{6}{*}{Ministral (6)} & Within-model & 0.759 & 1.000 & 9.44 & 0.999 & 0.998 & \multirow{6}{*}{0.939} \\
      \refrule{2-7}
      & Identity & 0.748 & 0.986 & 9.29 & 0.999 & 0.997 &  \\
      & Shuffled roles & 0.002 & 0.003 & 0.82 & 0.998 & 0.999 &  \\
      & Random orth. & 0.000 & 0.000 & 0.22 & 1.000 & 0.998 &  \\
      & \plato & 0.001 & 0.002 & 0.42 & 1.000 & 0.997 &  \\
      & \ours & \textbf{0.762} & \textbf{1.003} & \textbf{9.43} & 0.999 & 0.999 &  \\
      \grouprule
      \multirow{6}{*}{Qwen3 (2)} & Within-model & 0.899 & 1.000 & 18.86 & 1.000 & 1.000 & \multirow{6}{*}{0.938} \\
      \refrule{2-7}
      & Identity & \textbf{0.919} & \textbf{1.026} & \textbf{19.52} & 1.000 & 1.000 &  \\
      & Shuffled roles & 0.000 & 0.000 & $-0.17$ & 1.000 & 1.000 &  \\
      & Random orth. & 0.000 & 0.000 & 0.32 & 1.000 & 1.000 &  \\
      & \plato & 0.000 & 0.000 & 0.70 & 1.000 & 1.000 &  \\
      & \ours & 0.915 & 1.022 & 19.21 & 1.000 & 1.000 &  \\
      \grouprule
      \multirow{6}{*}{Qwen3.5 (2)} & Within-model & 0.964 & 1.000 & 11.62 & 1.000 & 0.995 & \multirow{6}{*}{0.983} \\
      \refrule{2-7}
      & Identity & \textbf{0.964} & \textbf{1.000} & \textbf{11.63} & 1.000 & 0.994 &  \\
      & Shuffled roles & 0.305 & 0.316 & 2.75 & 1.000 & 0.992 &  \\
      & Random orth. & 0.000 & 0.000 & $-0.16$ & 0.999 & 1.000 &  \\
      & \plato & 0.021 & 0.022 & 1.53 & 1.000 & 0.991 &  \\
      & \ours & \textbf{0.964} & \textbf{1.000} & 11.61 & 1.000 & 0.995 &  \\
      \midrule
      \multirow{6}{*}{All 16 (pooled)} & Within-model & 0.824 & 1.000 & 13.28 & 1.000 & 0.990 & \multirow{6}{*}{0.932} \\
      \refrule{2-7}
      & Identity & 0.807 & 0.979 & 13.24 & 1.000 & 0.982 &  \\
      & Shuffled roles & 0.041 & 0.043 & 1.44 & 0.999 & 0.992 &  \\
      & Random orth. & 0.000 & 0.000 & 0.34 & 1.000 & 0.999 &  \\
      & \plato & 0.003 & 0.003 & 0.67 & 1.000 & 0.996 &  \\
      & \ours & \textbf{0.820} & \textbf{0.995} & \textbf{13.27} & 1.000 & 0.984 &  \\
      \bottomrule
    \end{tabular}
  \end{adjustbox}
\end{table}

\begin{table}[!ht]
  \centering
  \footnotesize
  \renewcommand{\arraystretch}{1.08}
  \setlength{\tabcolsep}{4.6pt}
  \caption{\textbf{Complete post-training checkpoint transfer on Shuffled-order binding across all four chains and pooled 16 directions.} Companion to Table~\ref{tab:posttraining_d1}, confirming that unrotated Identity transfer preserves 92.8--100.1\% of native within-model recovery across all four checkpoint lineages. Bold compares Identity against fitted alignments per chain.}
  \label{tab:posttraining_d2}
  \begin{adjustbox}{max width=\linewidth}
    \begin{tabular}{llcccccc}
      \toprule
      Chain (pairs) & Method & Flip & Rec. & \dld & Untouched & Valid & ID Cos \\
      \midrule
      \multirow{6}{*}{OLMo (6)} & Within-model & 0.247 & 1.000 & 7.70 & 0.965 & 0.876 & \multirow{6}{*}{0.907} \\
      \refrule{2-7}
      & Identity & \textbf{0.228} & \textbf{0.928} & \textbf{7.78} & 0.975 & 0.842 &  \\
      & Shuffled roles & 0.111 & 0.448 & 4.75 & 0.960 & 0.953 &  \\
      & Random orth. & 0.000 & 0.000 & 0.81 & 0.999 & 0.997 &  \\
      & \plato & 0.004 & 0.016 & 1.01 & 1.000 & 0.985 &  \\
      & \ours & \textbf{0.228} & 0.927 & \textbf{7.78} & 0.965 & 0.844 &  \\
      \grouprule
      \multirow{6}{*}{Ministral (6)} & Within-model & 0.182 & 1.000 & 3.17 & 0.882 & 0.946 & \multirow{6}{*}{0.939} \\
      \refrule{2-7}
      & Identity & 0.175 & 0.969 & 3.06 & 0.886 & 0.949 &  \\
      & Shuffled roles & 0.050 & 0.277 & 1.72 & 0.888 & 0.924 &  \\
      & Random orth. & 0.004 & 0.022 & 0.28 & 0.988 & 0.981 &  \\
      & \plato & 0.005 & 0.028 & 0.47 & 0.985 & 0.968 &  \\
      & \ours & \textbf{0.182} & \textbf{1.000} & \textbf{3.15} & 0.881 & 0.944 &  \\
      \grouprule
      \multirow{6}{*}{Qwen3 (2)} & Within-model & 0.207 & 1.000 & 4.81 & 0.993 & 0.987 & \multirow{6}{*}{0.938} \\
      \refrule{2-7}
      & Identity & \textbf{0.207} & \textbf{1.001} & 4.71 & 0.992 & 0.980 &  \\
      & Shuffled roles & 0.046 & 0.223 & 2.20 & 0.990 & 0.984 &  \\
      & Random orth. & 0.000 & 0.000 & $-0.16$ & 0.998 & 0.997 &  \\
      & \plato & 0.000 & 0.000 & 0.59 & 0.998 & 0.989 &  \\
      & \ours & 0.204 & 0.985 & \textbf{4.77} & 0.993 & 0.982 &  \\
      \grouprule
      \multirow{6}{*}{Qwen3.5 (2)} & Within-model & 0.256 & 1.000 & 6.36 & 0.975 & 0.947 & \multirow{6}{*}{0.983} \\
      \refrule{2-7}
      & Identity & 0.253 & 0.987 & 6.31 & 0.975 & 0.945 &  \\
      & Shuffled roles & 0.141 & 0.552 & 1.80 & 0.949 & 0.995 &  \\
      & Random orth. & 0.002 & 0.006 & $-0.04$ & 0.998 & 0.998 &  \\
      & \plato & 0.035 & 0.136 & 2.81 & 0.993 & 0.993 &  \\
      & \ours & \textbf{0.260} & \textbf{1.012} & \textbf{6.36} & 0.975 & 0.953 &  \\
      \midrule
      \multirow{6}{*}{All 16 (pooled)} & Within-model & 0.219 & 1.000 & 5.47 & 0.939 & 0.925 & \multirow{6}{*}{0.932} \\
      \refrule{2-7}
      & Identity & 0.208 & 0.960 & 5.44 & 0.944 & 0.912 &  \\
      & Shuffled roles & 0.084 & 0.369 & 2.93 & 0.935 & 0.951 &  \\
      & Random orth. & 0.002 & 0.009 & 0.38 & 0.995 & 0.991 &  \\
      & \plato & 0.008 & 0.033 & 0.98 & 0.993 & 0.980 &  \\
      & \ours & \textbf{0.212} & \textbf{0.972} & \textbf{5.49} & 0.938 & 0.912 &  \\
      \bottomrule
    \end{tabular}
  \end{adjustbox}
\end{table}

\FloatBarrier
\subsection{Hybrid Mixers and Cross-Paradigm Details}
\label{app:paradigms}

\begin{figure}[!htbp]
\centering
\includegraphics[width=0.95\linewidth]{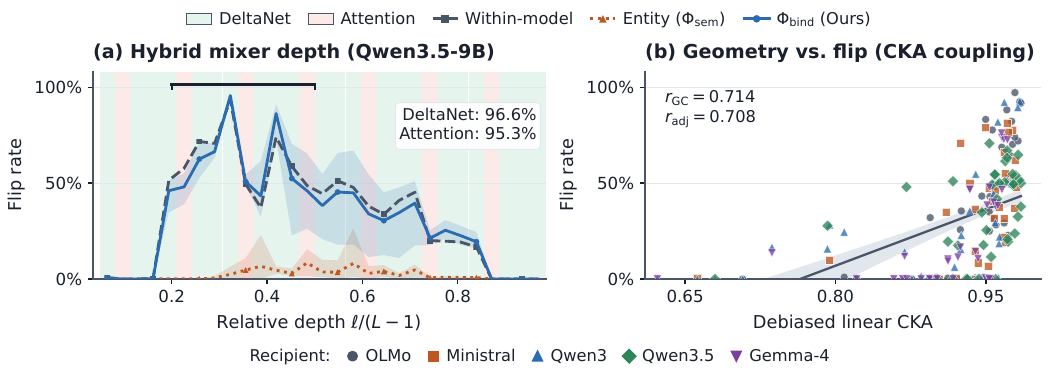}
\caption{\textbf{Cross-architecture transfer holds across hybrid sequence mixers and correlates with binding geometry.} \textbf{(a)}~Layerwise Basic binding flip rates for four dense-attention donors transferring into hybrid Qwen3.5-9B across interleaved Gated DeltaNet (green) and Gated Attention (rose) blocks; shaded ribbons show donor min--max range and the top bracket marks the default \([0.2,0.5]\) window. \bind\ tracks within-model edits across both mixer types (96.6\% and 95.3\% recovery). \textbf{(b)}~Debiased linear CKA of binding contrasts versus counterfactual flip rate across 184 matched pair--layer observations (five recipients in bottom legend), showing the correlation between similarity and flip rate (\(r_{\mathrm{GC}}=0.714\); depth-adjusted \(r_{\mathrm{adj}}=0.708\)) with a 95\% pair-clustered bootstrap band.}
\label{fig:hybrid}
\end{figure}

Figure~\ref{fig:hybrid} shows layerwise transfer across interleaved Gated DeltaNet and Gated Attention blocks in Qwen3.5-9B alongside the CKA--flip coupling across 184 pair--layer observations. Tables~\ref{tab:cross_paradigm} and~\ref{tab:paradigms_operating}--\ref{tab:llada_qwen3_diag} report the complete cross-paradigm summary, operating points, all 24 directed pairs across the four binding tasks, Holm--Bonferroni significance counts, and the layerwise CKA and flip-rate diagnostic for \(\text{LLaDA-1.5}\to\text{Qwen3-8B}\) (Sections~\ref{sec:mixers} and~\ref{sec:ext-diffusion}).

\begin{table}[!htbp]
  \centering
  \footnotesize
  \renewcommand{\arraystretch}{1.08}
  \setlength{\tabcolsep}{3.0pt}
  \caption{\textbf{Cross-paradigm binding transfer across 24 directed pairs spanning attention-free SSMs, linear RNNs, and bidirectional masked diffusion.} All active windows and gains are calibrated on the held-out vocabulary-disjoint validation set (Appendix Table~\ref{tab:paradigms_operating}). Sig.\ counts directions beating Random orthogonal under Holm-adjusted McNemar tests (\(p<0.01\)); Wilcoxon \dld\ tests pass 24/24 on all four tasks. Attention-free \bind\ achieves 81.4--94.3\% Basic flip across Dense--Mamba/RWKV-7 pairs, whereas Entity (\sem) remains at 0.000--0.004.}
  \label{tab:cross_paradigm}
  \begin{adjustbox}{max width=\linewidth}
    \begin{tabular}{lccccccccc}
      \toprule
      \multirow{2}{*}{Paradigm stratum (pairs)} & \multicolumn{5}{c}{Basic binding} & \multicolumn{4}{c}{Natural-context} \\
      \cmidrule(lr){2-6}\cmidrule(lr){7-10}
      & \bind\ Flip & Rec. & \dld & \sem\ Flip & Sig. & \bind\ Flip & Rec. & \sem\ Flip & Sig. \\
      \midrule
      Dense $\leftrightarrow$ RWKV-7 (4) & \textbf{0.943} & 1.003 & 11.64 & 0.000 & 4/4 & \textbf{0.829} & 0.985 & 0.002 & 4/4 \\
      Dense $\leftrightarrow$ Mamba (4) & \textbf{0.814} & 0.949 & 12.62 & 0.001 & 4/4 & \textbf{0.728} & 0.940 & 0.004 & 4/4 \\
      Hybrid $\leftrightarrow$ Non-Transformer (6) & \textbf{0.712} & 0.948 & 10.34 & 0.002 & 6/6 & \textbf{0.685} & 1.014 & 0.004 & 5/6 \\
      Non-Transformer $\leftrightarrow$ Non-Transformer (6) & \textbf{0.524} & 0.951 & 10.04 & 0.000 & 6/6 & \textbf{0.637} & 1.273 & 0.001 & 4/6 \\
      Dense $\leftrightarrow$ LLaDA-1.5 (4) & \textbf{0.194} & 0.839 & 7.34 & 0.000 & 4/4 & \textbf{0.171} & 1.105 & 0.001 & 2/4 \\
      \midrule
      All 24 cross-paradigm pairs & \textbf{0.634} & 0.940 & 10.36 & 0.001 & 24/24 & \textbf{0.619} & 1.077 & 0.002 & 19/24 \\
      \bottomrule
    \end{tabular}
  \end{adjustbox}
\end{table}

\begin{table}[!htbp]
  \centering
  \footnotesize
  \renewcommand{\arraystretch}{1.08}
  \setlength{\tabcolsep}{3.0pt}
  \caption{\textbf{Cross-paradigm model architectures, matched-depth operating points, and clean accuracies (all \(d=4{,}096\), rank-32 Haar null \(85.716^\circ\)).} Active windows, gains (\(\alpha^*\)), and single-layer peaks are calibrated on the held-out vocabulary-disjoint validation set and locked for all 24 directed transfer and control evaluations.}
  \label{tab:paradigms_operating}
  \begin{adjustbox}{max width=\linewidth}
    \begin{tabular}{llcccccccccc}
      \toprule
      Model & Paradigm & \(L\) & Def.\ \(\alpha\) & Phase window & Phase \(\alpha^*\) & Peak (rel.) & Basic & Natural & No-swap & Swapped \\
      \midrule
      Falcon3-Mamba-7B & Pure SSM (Mamba) & 64 & 8.0 & [0.37, 0.67] & 6.0 & 33 (0.524) & 0.892 & 0.917 & 0.825 & 0.530 \\
      RWKV-7 7.2B & Pure Linear RNN & 32 & 8.0 & [0.53, 0.83] & 4.0 & 21 (0.677) & 1.000 & 0.990 & 0.620 & 0.460 \\
      LLaDA-1.5 & Masked diffusion & 32 & 8.0 & [0.69, 0.99] & 4.0 & 26 (0.839) & 1.000 & 1.000 & 0.830 & 0.685 \\
      Qwen3-8B & Dense Transformer & 36 & 6.0 & [0.20, 0.50] & 6.0 & 15 (0.429) & 1.000 & 1.000 & 0.880 & 0.875 \\
      OLMo-3-7B & Dense Transformer & 32 & 4.0 & [0.20, 0.50] & 4.0 & 12 (0.387) & 1.000 & 0.950 & 0.440 & 0.615 \\
      Qwen3.5-9B & Hybrid DeltaNet/Attn & 32 & 6.0 & [0.20, 0.50] & 6.0 & 10 (0.323) & 1.000 & 1.000 & 0.880 & 0.895 \\
      \bottomrule
    \end{tabular}
  \end{adjustbox}
\end{table}

\begin{table}[!htbp]
  \centering
  \footnotesize
  \renewcommand{\arraystretch}{1.08}
  \setlength{\tabcolsep}{3.0pt}
  \caption{\textbf{Complete pairwise \bind\ transfer across all 24 cross-paradigm directed pairs (matched-depth windows).} All metrics follow Table~\ref{tab:stage2_main} (3 decimal places).}
  \label{tab:paradigms_24pairs}
  \begin{adjustbox}{max width=\linewidth}
    \begin{tabular}{llcccccccc}
      \toprule
      \multirow{2}{*}{Donor (source)} & \multirow{2}{*}{Recipient (target)} & \multicolumn{2}{c}{Basic} & \multicolumn{2}{c}{Shuffled-order} & \multicolumn{2}{c}{Multi-token} & \multicolumn{2}{c}{Natural-context} \\
      \cmidrule(lr){3-4}\cmidrule(lr){5-6}\cmidrule(lr){7-8}\cmidrule(lr){9-10}
      & & Flip & Rec. & Flip & Rec. & Flip & Rec. & Flip & Rec. \\
      \midrule
      Qwen3-8B & Falcon3-Mamba-7B & 0.758 & 0.931 & 0.681 & 0.911 & 0.641 & 0.963 & 0.823 & 0.974 \\
      Falcon3-Mamba-7B & Qwen3-8B & 0.970 & 0.982 & 0.806 & 0.949 & 0.580 & 0.967 & 0.663 & 0.826 \\
      OLMo-3-7B & Falcon3-Mamba-7B & 0.732 & 0.900 & 0.677 & 0.905 & 0.649 & 0.975 & 0.841 & 0.996 \\
      Falcon3-Mamba-7B & OLMo-3-7B & 0.795 & 0.981 & 0.742 & 0.974 & 0.704 & 0.970 & 0.586 & 0.965 \\
      \grouprule
      Qwen3.5-9B & Falcon3-Mamba-7B & 0.744 & 0.913 & 0.622 & 0.832 & 0.604 & 0.908 & 0.791 & 0.936 \\
      Falcon3-Mamba-7B & Qwen3.5-9B & 0.988 & 0.997 & 0.713 & 0.881 & 0.604 & 1.007 & 0.927 & 0.942 \\
      \grouprule
      Qwen3-8B & RWKV-7 7.2B & 0.975 & 0.987 & 0.876 & 0.955 & 0.832 & 1.025 & 0.993 & 0.993 \\
      RWKV-7 7.2B & Qwen3-8B & 0.960 & 0.992 & 0.839 & 0.988 & 0.592 & 1.000 & 0.710 & 1.000 \\
      OLMo-3-7B & RWKV-7 7.2B & 0.988 & 1.000 & 0.905 & 0.986 & 0.832 & 1.025 & 1.000 & 1.000 \\
      RWKV-7 7.2B & OLMo-3-7B & 0.850 & 1.033 & 0.753 & 0.987 & 0.725 & 0.983 & 0.614 & 0.946 \\
      \grouprule
      Qwen3.5-9B & RWKV-7 7.2B & 0.990 & 1.003 & 0.930 & 1.014 & 0.816 & 1.005 & 1.000 & 1.000 \\
      RWKV-7 7.2B & Qwen3.5-9B & 0.983 & 0.995 & 0.760 & 0.938 & 0.604 & 1.000 & 0.973 & 0.993 \\
      \grouprule
      Qwen3-8B & LLaDA-1.5 & 0.188 & 1.500 & 0.087 & 0.509 & 0.132 & -- & 0.253 & 2.171 \\
      LLaDA-1.5 & Qwen3-8B & 0.092 & 0.094 & 0.054 & 0.063 & 0.000 & 0.000 & 0.017 & 0.021 \\
      OLMo-3-7B & LLaDA-1.5 & 0.170 & 1.360 & 0.087 & 0.509 & 0.116 & -- & 0.223 & 1.914 \\
      LLaDA-1.5 & OLMo-3-7B & 0.328 & 0.404 & 0.184 & 0.241 & 0.365 & 0.503 & 0.189 & 0.312 \\
      \grouprule
      Qwen3.5-9B & LLaDA-1.5 & 0.172 & 1.380 & 0.058 & 0.340 & 0.120 & -- & 0.237 & 2.029 \\
      LLaDA-1.5 & Qwen3.5-9B & 0.398 & 0.402 & 0.267 & 0.329 & 0.320 & 0.533 & 0.183 & 0.186 \\
      \grouprule
      Falcon3-Mamba-7B & RWKV-7 7.2B & 0.978 & 0.990 & 0.921 & 1.003 & 0.824 & 1.020 & 0.993 & 0.997 \\
      Falcon3-Mamba-7B & LLaDA-1.5 & 0.147 & 1.180 & 0.103 & 0.604 & 0.084 & -- & 0.200 & 1.714 \\
      RWKV-7 7.2B & Falcon3-Mamba-7B & 0.772 & 0.948 & 0.654 & 0.874 & 0.633 & 0.951 & 0.816 & 0.966 \\
      RWKV-7 7.2B & LLaDA-1.5 & 0.172 & 1.380 & 0.077 & 0.453 & 0.120 & -- & 0.267 & 2.286 \\
      LLaDA-1.5 & Falcon3-Mamba-7B & 0.544 & 0.668 & 0.713 & 0.953 & 0.580 & 0.871 & 0.697 & 0.825 \\
      LLaDA-1.5 & RWKV-7 7.2B & 0.532 & 0.539 & 0.505 & 0.550 & 0.584 & 0.723 & 0.848 & 0.851 \\
      \bottomrule
    \end{tabular}
  \end{adjustbox}
\end{table}

\begin{table}[!htbp]
  \centering
  \footnotesize
  \renewcommand{\arraystretch}{1.08}
  \setlength{\tabcolsep}{6.0pt}
  \caption{\textbf{Holm--Bonferroni significance across all 24 cross-paradigm pairs (\(\alpha_{\mathrm{stat}}=0.01\), \bind\ vs.\ Random orthogonal).} Every causal autoregressive pair passes both McNemar and Wilcoxon tests; all non-significant McNemar cases occur when bidirectional LLaDA-1.5 is the recipient on harder tasks.}
  \label{tab:paradigms_holm}
  \begin{tabular}{lcccccc}
    \toprule
    Task & \bind\ Flip & Rand.\ Flip & \bind\ \dld & Rand.\ \dld & McNemar Sig. & Wilcoxon Sig. \\
    \midrule
    Basic & 0.634 & 0.000 & 10.360 & 0.287 & 24/24 & 24/24 \\
    Shuffled-order & 0.542 & 0.001 & 10.126 & 0.238 & 22/24 & 24/24 \\
    Multi-token & 0.503 & 0.001 & 7.931 & 0.213 & 18/24 & 24/24 \\
    Natural-context & 0.619 & 0.007 & 9.569 & 0.269 & 19/24 & 24/24 \\
    \bottomrule
  \end{tabular}
\end{table}

\begin{table}[!htbp]
  \centering
  \footnotesize
  \renewcommand{\arraystretch}{1.08}
  \setlength{\tabcolsep}{6.5pt}
  \caption{\textbf{Layerwise geometric--causal decoupling in \(\text{LLaDA-1.5}\to\text{Qwen3-8B}\).} Mid-network layers (L12--L17) exhibit high binding CKA (0.698--0.889) and strong single-layer Basic transfer (up to 0.830 at L14\(\to\)L16), whereas LLaDA-1.5's late validation-calibrated write window \([0.69,0.99]\) (L22--L31) collapses in CKA (0.051--0.160), yielding only +4.071 \dld\ (26.1\%) against Qwen3-8B's +15.609 large native logit margin.}
  \label{tab:llada_qwen3_diag}
  \begin{tabular}{ccccc}
    \toprule
    Rel.\ depth & Matched layers & Debiased CKA & 1-layer Basic Flip & LLaDA cross-angle (\(^\circ\)) \\
    \midrule
    0.000 & L0 $\to$ L0 & 0.068 & 0.000 & 80.755 \\
    0.086 & L3 $\to$ L3 & 0.658 & 0.000 & 81.544 \\
    0.171 & L5 $\to$ L6 & 0.699 & 0.000 & 81.666 \\
    0.286 & L9 $\to$ L10 & 0.803 & 0.005 & 82.481 \\
    0.371 & L12 $\to$ L13 & 0.859 & 0.517 & 82.984 \\
    0.457 & L14 $\to$ L16 & 0.889 & 0.830 & 82.818 \\
    0.543 & L17 $\to$ L19 & 0.698 & 0.823 & 82.919 \\
    0.629 & L19 $\to$ L22 & 0.374 & 0.748 & 82.750 \\
    0.714 & L22 $\to$ L25 & 0.160 & 0.693 & 82.391 \\
    0.829 & L26 $\to$ L29 & 0.126 & 0.400 & 81.738 \\
    0.914 & L28 $\to$ L32 & 0.092 & 0.028 & 82.322 \\
    1.000 & L31 $\to$ L35 & 0.051 & 0.000 & 82.666 \\
    \bottomrule
  \end{tabular}
\end{table}

\FloatBarrier
\subsection{Cross-Scale Details}
\label{app:scaling}

Tables~\ref{tab:scaling_operating}--\ref{tab:scaling_stage4} report complete supporting breakdowns for the 24-pair cross-scale and cross-width study (1.7B--14B, 2,048D--5,120D; Section~\ref{sec:scale}, Table~\ref{tab:cross_scale}, and Figure~\ref{fig:cross_scale}), including seven-model operating points and width-matched \(d\)-dimensional Haar nulls, all 24 within-family and cross-family directed pairs, within-family mechanism controls and peak-layer \ik\ comparisons, and cross-width rank-sweep, top-128 semantic-erasure, and Holm--Bonferroni significance summaries.

\begin{table}[!htbp]
  \centering
  \footnotesize
  \renewcommand{\arraystretch}{1.08}
  \setlength{\tabcolsep}{3.0pt}
  \caption{\textbf{Cross-scale and cross-family operating points, clean accuracies, and width-matched \(d\)-dimensional rank-32 Haar nulls (100 Monte Carlo samples per width).} Recipient gains \(\alpha^*\) and single-layer peaks are calibrated on the held-out vocabulary-disjoint validation set in the default \([0.2,0.5]\) window and frozen for all incoming transfers.}
  \label{tab:scaling_operating}
  \begin{adjustbox}{max width=\linewidth}
    \begin{tabular}{lcccccccccc}
      \toprule
      Model & \(d\) & \(L\) & \(\alpha^*\) & Peak (Flip) & \([0.2,0.5]\) Within & Haar (\(^\circ\)) & Basic & Shuffled & Multi-token & Natural \\
      \midrule
      Qwen3-1.7B & 2,048 & 28 & 6.0 & L10 (0.932) & 0.955 & 83.920 & 1.000 & 0.752 & 0.833 & 1.000 \\
      Qwen3-4B & 2,560 & 36 & 8.0 & L12 (0.750) & 0.917 & 84.567 & 1.000 & 0.750 & 0.833 & 0.980 \\
      Qwen3-8B & 4,096 & 36 & 6.0 & L15 (0.922) & 0.963 & 85.704 & 1.000 & 0.750 & 0.833 & 1.000 \\
      Qwen3-14B & 5,120 & 40 & 8.0 & L15 (0.935) & 0.850 & 86.161 & 1.000 & 0.750 & 0.833 & 1.000 \\
      OLMo-3-7B & 4,096 & 32 & 4.0 & L12 (0.892) & 0.823 & 85.704 & 1.000 & 0.745 & 0.777 & 0.950 \\
      Ministral-3-8B & 4,096 & 34 & 6.0 & L11 (0.858) & 0.785 & 85.704 & 1.000 & 0.770 & 0.773 & 0.693 \\
      Qwen3.5-9B & 4,096 & 32 & 6.0 & L10 (0.935) & 0.990 & 85.704 & 1.000 & 0.750 & 0.833 & 1.000 \\
      \bottomrule
    \end{tabular}
  \end{adjustbox}
\end{table}

\begin{table}[!htbp]
  \centering
  \footnotesize
  \renewcommand{\arraystretch}{1.08}
  \setlength{\tabcolsep}{3.0pt}
  \caption{\textbf{Complete pairwise \bind\ transfer across all 24 cross-scale and cross-width directions.} Top block: within-family pairs (12 Qwen3 pairs spanning 1.7B--14B). Bottom block: cross-family pairs (12 pairs across 4,096D \(\leftrightarrow\) \{2,048D, 5,120D\}). All metrics are reported to 3 decimal places.}
  \label{tab:scaling_24pairs}
  \begin{adjustbox}{max width=\linewidth}
    \begin{tabular}{llcccccccc}
      \toprule
      \multirow{2}{*}{Donor (\(d_A\))} & \multirow{2}{*}{Recipient (\(d_B\))} & \multicolumn{2}{c}{Basic} & \multicolumn{2}{c}{Shuffled-order} & \multicolumn{2}{c}{Multi-token} & \multicolumn{2}{c}{Natural-context} \\
      \cmidrule(lr){3-4}\cmidrule(lr){5-6}\cmidrule(lr){7-8}\cmidrule(lr){9-10}
      & & Flip & Rec. & Flip & Rec. & Flip & Rec. & Flip & Rec. \\
      \midrule
      Qwen3-1.7B (2048) & Qwen3-14B (5120) & 0.895 & 1.053 & 0.823 & 0.996 & 0.596 & 1.007 & 0.790 & 1.082 \\
      Qwen3-1.7B (2048) & Qwen3-4B (2560) & 0.922 & 1.005 & 0.823 & 0.984 & 0.596 & 1.007 & 0.779 & 1.018 \\
      Qwen3-1.7B (2048) & Qwen3-8B (4096) & 0.973 & 1.010 & 0.839 & 0.984 & 0.592 & 1.000 & 0.700 & 0.995 \\
      Qwen3-14B (5120) & Qwen3-1.7B (2048) & 0.968 & 1.013 & 0.881 & 0.996 & 0.644 & 1.000 & 0.807 & 0.976 \\
      Qwen3-14B (5120) & Qwen3-4B (2560) & 0.915 & 0.997 & 0.843 & 1.008 & 0.588 & 0.993 & 0.745 & 0.973 \\
      Qwen3-14B (5120) & Qwen3-8B (4096) & 0.963 & 1.000 & 0.860 & 1.008 & 0.592 & 1.000 & 0.693 & 0.986 \\
      Qwen3-4B (2560) & Qwen3-1.7B (2048) & 0.970 & 1.016 & 0.881 & 0.996 & 0.644 & 1.000 & 0.807 & 0.976 \\
      Qwen3-4B (2560) & Qwen3-14B (5120) & 0.877 & 1.032 & 0.823 & 0.996 & 0.592 & 1.000 & 0.773 & 1.059 \\
      Qwen3-4B (2560) & Qwen3-8B (4096) & 0.965 & 1.003 & 0.856 & 1.004 & 0.592 & 1.000 & 0.710 & 1.009 \\
      Qwen3-8B (4096) & Qwen3-1.7B (2048) & 0.970 & 1.016 & 0.881 & 0.996 & 0.640 & 0.994 & 0.810 & 0.980 \\
      Qwen3-8B (4096) & Qwen3-14B (5120) & 0.870 & 1.024 & 0.823 & 0.996 & 0.592 & 1.000 & 0.770 & 1.055 \\
      Qwen3-8B (4096) & Qwen3-4B (2560) & 0.920 & 1.003 & 0.847 & 1.012 & 0.596 & 1.007 & 0.776 & 1.013 \\
      \midrule
      Ministral-3-8B (4096) & Qwen3-1.7B (2048) & 0.980 & 1.026 & 0.911 & 1.030 & 0.640 & 1.000 & 0.793 & 0.960 \\
      Ministral-3-8B (4096) & Qwen3-14B (5120) & 0.915 & 1.076 & 0.837 & 1.012 & 0.600 & 1.014 & 0.813 & 1.114 \\
      OLMo-3-7B (4096) & Qwen3-1.7B (2048) & 0.970 & 1.016 & 0.884 & 1.000 & 0.636 & 0.994 & 0.817 & 0.988 \\
      OLMo-3-7B (4096) & Qwen3-14B (5120) & 0.930 & 1.094 & 0.823 & 0.996 & 0.592 & 1.000 & 0.803 & 1.100 \\
      Qwen3-1.7B (2048) & Ministral-3-8B (4096) & 0.765 & 0.975 & 0.695 & 0.981 & 0.659 & 0.994 & 0.510 & 0.862 \\
      Qwen3-1.7B (2048) & OLMo-3-7B (4096) & 0.838 & 1.018 & 0.746 & 0.978 & 0.730 & 0.994 & 0.649 & 1.005 \\
      Qwen3-1.7B (2048) & Qwen3.5-9B (4096) & 0.990 & 1.000 & 0.723 & 0.893 & 0.608 & 1.007 & 0.973 & 0.993 \\
      Qwen3-14B (5120) & Ministral-3-8B (4096) & 0.762 & 0.971 & 0.695 & 0.981 & 0.651 & 0.981 & 0.500 & 0.846 \\
      Qwen3-14B (5120) & OLMo-3-7B (4096) & 0.838 & 1.018 & 0.756 & 0.991 & 0.730 & 0.994 & 0.635 & 0.984 \\
      Qwen3-14B (5120) & Qwen3.5-9B (4096) & 0.983 & 0.992 & 0.783 & 0.967 & 0.604 & 1.000 & 0.977 & 0.997 \\
      Qwen3.5-9B (4096) & Qwen3-1.7B (2048) & 0.975 & 1.021 & 0.914 & 1.034 & 0.640 & 1.000 & 0.790 & 0.956 \\
      Qwen3.5-9B (4096) & Qwen3-14B (5120) & 0.948 & 1.115 & 0.840 & 1.016 & 0.600 & 1.014 & 0.847 & 1.160 \\
      \bottomrule
    \end{tabular}
  \end{adjustbox}
\end{table}

\begin{table}[!htbp]
  \centering
  \footnotesize
  \renewcommand{\arraystretch}{1.08}
  \setlength{\tabcolsep}{5.0pt}
  \caption{\textbf{Within-family (12 cross-width pairs) mechanism controls and peak-layer unpaired \ik\ comparison.} Top: unseen fourth-role zero-shot extrapolation (3-slot-only fit; 3-slot energy coverage 0.942, predicted fourth-role cosine 0.974). Middle: container-swap logical-vs.-order dissociation. Bottom: matched peak-layer comparison (unpaired \ik\ clears its 0.25 trust gate on only 4/12 cross-width pairs, mean score 0.163).}
  \label{tab:scaling_controls}
  \begin{tabular}{lccccc}
    \toprule
    \multicolumn{6}{l}{\emph{(a) Unseen fourth-role extrapolation (200 prompts)}} \\
    Method & Overall Flip & 4th-Role Flip & \dld & Untouched (2,3) & Valid \\
    \midrule
    Within-model & 0.275 & 0.547 & 12.162 & 1.000 & 0.895 \\
    Shuffled roles & 0.000 & 0.000 & 0.938 & 1.000 & 0.997 \\
    Random orth. & 0.000 & 0.000 & 0.614 & 0.999 & 1.000 \\
    \plato & 0.000 & 0.000 & 1.041 & 1.000 & 1.000 \\
    \ours & 0.314 & 0.625 & 11.983 & 1.000 & 0.897 \\
    \bottomrule
  \end{tabular}
  \par\medskip
  \begin{tabular}{llccccc}
    \toprule
    \multicolumn{7}{l}{\emph{(b) Container-swap dissociation (200 prompts per condition)}} \\
    Condition & Method & Logical (all) & Logical (matched) & Order (matched) & \dld & Valid \\
    \midrule
    \multirow{5}{*}{No swap} & Within-model & 0.632 & 0.632 & 0.632 & 8.819 & 0.990 \\
    & Shuffled roles & 0.042 & 0.042 & 0.042 & 0.828 & 0.988 \\
    & Random orth. & 0.001 & 0.001 & 0.001 & 0.330 & 1.000 \\
    & \plato & 0.000 & 0.000 & 0.000 & 0.385 & 1.000 \\
    & \ours & 0.635 & 0.635 & 0.635 & 8.872 & 0.988 \\
    \grouprule
    \multirow{5}{*}{Swapped} & Within-model & 0.695 & 0.625 & 0.230 & 2.660 & 0.858 \\
    & Shuffled roles & 0.176 & 0.405 & 0.027 & \(-0.816\) & 0.953 \\
    & Random orth. & 0.046 & 0.086 & 0.015 & 0.213 & 0.998 \\
    & \plato & 0.036 & 0.049 & 0.011 & 0.471 & 0.992 \\
    & \ours & 0.702 & 0.620 & 0.228 & 2.693 & 0.861 \\
    \bottomrule
  \end{tabular}
  \par\medskip
  \begin{tabular}{lcccc}
    \toprule
    \multicolumn{5}{l}{\emph{(c) Matched peak-layer comparison across 12 cross-width pairs}} \\
    Task & Within-model & \ours\ Flip (Rec.) & \ik\ Flip (Rec.) & \plato\ Flip (Rec.) \\
    \midrule
    Basic & 0.885 & \textbf{0.886} (1.003) & 0.019 (0.024) & 0.046 (0.057) \\
    Natural-context & 0.672 & \textbf{0.682} (1.018) & 0.043 (0.068) & 0.083 (0.126) \\
    \bottomrule
  \end{tabular}
\end{table}

\begin{table}[!htbp]
  \centering
  \footnotesize
  \renewcommand{\arraystretch}{1.08}
  \setlength{\tabcolsep}{5.2pt}
  \caption{\textbf{Cross-width rank sweep, top-128 semantic erasure, and Holm--Bonferroni significance (\(\alpha_{\mathrm{stat}}=0.01\)).} Across 108 within-family matched pair-layer observations (12 clusters), debiased linear CKA predicts Basic flip rate at Spearman \(r_{\mathrm{GC}}=0.629\) (95\% CI \([0.573,0.715]\)) and depth-adjusted \(r_{\mathrm{adj}}=0.734\) (95\% CI \([0.689,0.811]\), \(p=1.55\times 10^{-19}\)).}
  \label{tab:scaling_stage4}
  \begin{tabular}{lccc}
    \toprule
    \multicolumn{4}{l}{\emph{(a) Cross-width rank sweep (8 pairs mean, Basic Flip)}} \\
    Rank \(r\) & \bind\ Window \([0.2,0.5]\) & \bind\ Central layer & \sem\ Window \\
    \midrule
    32 & 0.953 & 0.771 & 0.000 \\
    64 & 0.953 & 0.767 & 0.001 \\
    128 & 0.954 & 0.768 & 0.000 \\
    256 & 0.952 & 0.767 & 0.000 \\
    512 & 0.953 & 0.770 & 0.001 \\
    full & 0.955 & 0.769 & 0.003 \\
    \bottomrule
  \end{tabular}
  \par\medskip
  \begin{tabular}{lllccc}
    \toprule
    \multicolumn{6}{l}{\emph{(b) Top-128 recipient semantic erasure (\(I - P_s P_s^\top\))}} \\
    Donor & Recipient & Task & Orig.\ Flip & Erased Flip & Retention \\
    \midrule
    Qwen3-1.7B & Qwen3-14B & Basic & 0.895 & 0.890 & 99.4\% \\
    Qwen3-1.7B & Qwen3-14B & Natural-context & 0.790 & 0.797 & 100.8\% \\
    Qwen3-14B & Qwen3-1.7B & Basic & 0.968 & 0.968 & 100.0\% \\
    Qwen3-14B & Qwen3-1.7B & Natural-context & 0.807 & 0.757 & 93.8\% \\
    Qwen3-14B & Qwen3.5-9B & Basic & 0.983 & 0.985 & 100.3\% \\
    Qwen3-14B & Qwen3.5-9B & Natural-context & 0.977 & 0.890 & 91.1\% \\
    Qwen3.5-9B & Qwen3-14B & Basic & 0.948 & 0.960 & 101.3\% \\
    Qwen3.5-9B & Qwen3-14B & Natural-context & 0.847 & 0.880 & 103.9\% \\
    \bottomrule
  \end{tabular}
  \par\medskip
  \begin{tabular}{llcccc}
    \toprule
    \multicolumn{6}{l}{\emph{(c) Holm--Bonferroni significance passes (\bind\ vs.\ Random orth., \(p<0.01\))}} \\
    Regime & Test & Basic & Shuffled-order & Multi-token & Natural-context \\
    \midrule
    Within-family (12) & McNemar & 12/12 & 12/12 & 12/12 & 12/12 \\
    Within-family (12) & Wilcoxon & 12/12 & 12/12 & 12/12 & 12/12 \\
    Cross-family (12) & McNemar & 12/12 & 12/12 & 12/12 & 12/12 \\
    Cross-family (12) & Wilcoxon & 12/12 & 12/12 & 12/12 & 12/12 \\
    \bottomrule
  \end{tabular}
\end{table}

\FloatBarrier
\subsection{Sparse MoE, Looped Depth, and AR-Initialized Diffusion}
\label{app:extended}

Tables~\ref{tab:ext_operating}--\ref{tab:ext_inkling_diag} report the complete calibration operating points, width-matched \(d\)-dimensional Haar nulls, all 22 directed pairs (88 pair--task evaluations; with rank-32 truncation, top-128 semantic erasure, and Holm--Bonferroni significance), and architecture-specific mechanism diagnostics for Sections~\ref{sec:ext-moe}--\ref{sec:ext-diffusion}: Dream-7B \(I / sI / sR\) geometric decomposition and \(K\in\{1,2,4,8\}\) persistent denoising; Ouro-2.6B \(4\times 4\) cross-loop coordinate stationarity and \(T\in\{1,2,3,4\}\) depth sweep; Qwen3-30B-A3B top-8 MoE routing trajectories and stability stratification; and Inkling-2-Mini combined looped-pass and MoE routing diagnostics.

\begin{table}[!htbp]
  \centering
  \footnotesize
  \renewcommand{\arraystretch}{1.08}
  \setlength{\tabcolsep}{3.0pt}
  \caption{\textbf{Operating points, validation accuracies, and width-matched $d$-dimensional rank-32 Haar nulls (100 Monte Carlo samples) for sparse MoE, looped-depth, and AR-initialized diffusion models.} All peaks, windows, and frozen gains ($\alpha^*$) are calibrated on the held-out vocabulary-disjoint validation set (200 prompts) and locked for all incoming transfers.}
  \label{tab:ext_operating}
  \begin{adjustbox}{max width=\linewidth}
    \begin{tabular}{llcccccccc}
      \toprule
      Model & Architecture & $L_{\mathrm{log}}$ & $d$ & Peak (rel.) & Window & $\alpha^*$ & Val.\ acc. & $\angle(\ubind,\usem)$ & Haar ($^\circ$) \\
      \midrule
      Qwen2.5-7B-Instruct & Dense AR (parent) & 28 & 3,584 & L15 (0.556) & [0.41, 0.71] & 4.0 & 1.000 & 81.45$^\circ$ & 85.41$^\circ$ \\
      Dream-7B & AR-init diffusion & 28 & 3,584 & L18 (0.667) & [0.52, 0.82] & 4.0 & 0.950 & 78.90$^\circ$ & 85.41$^\circ$ \\
      Ouro-2.6B & Dense looped ($48\times 4$) & 192 & 2,048 & L176 (0.921) & [0.70, 1.00] & 8.0 & 0.980 & 78.32$^\circ$ & 83.92$^\circ$ \\
      Qwen3-30B-A3B & Sparse MoE (8/128) & 48 & 2,048 & L25 (0.532) & [0.38, 0.68] & 4.0 & 1.000 & 80.92$^\circ$ & 83.92$^\circ$ \\
      Inkling-2-Mini & MoE + Looped ($6\!+\!12\!\times\!3\!+\!6$) & 48 & 2,304 & L34 (0.723) & [0.57, 0.87] & 8.0 & 1.000 & 76.52$^\circ$ & 84.28$^\circ$ \\
      \bottomrule
    \end{tabular}
  \end{adjustbox}
\end{table}

\begin{table}[!htbp]
  \centering
  \footnotesize
  \renewcommand{\arraystretch}{1.08}
  \setlength{\tabcolsep}{3.0pt}
  \caption{\textbf{Complete four-task transfer for AR-initialized Dream-7B across all 6 directed pairs.} $^*$ marks Holm-adjusted McNemar significance against Random orthogonal ($p<0.01$); Wilcoxon \dld\ tests pass 24/24. Unseen 500-entity static retrieval averages 81.1\% Top-1 / 90.6\% Top-5 for \sem\ versus 0.5\% / 2.8\% for \bind.}
  \label{tab:ext_dream_pairs}
  \begin{adjustbox}{max width=\linewidth}
    \begin{tabular}{lcccccccccc}
      \toprule
      Directed pair & Task & Within & \bind & Rec. & \dld & $r\!=\!32$ & Er.$_{128}$ & \sem & Rand & Unt./Val. \\
      \midrule
      \multirow{4}{*}{Dream-7B $\to$ LLaDA-1.5} & Basic & 0.133 & \textbf{0.193}$^*$ & 1.453 & +9.77 & 0.205 & 0.152 & 0.000 & 0.000 & 1.000/0.755 \\
      & Shuffled-order & 0.171 & \textbf{0.132}$^*$ & 0.774 & +11.48 & 0.135 & 0.103 & 0.000 & 0.000 & 1.000/0.752 \\
      & Multi-token & 0.000 & \textbf{0.164}$^*$ & -- & +7.93 & 0.180 & 0.104 & 0.000 & 0.000 & 1.000/0.836 \\
      & Natural-context & 0.117 & \textbf{0.300}$^*$ & 2.571 & +9.21 & 0.317 & 0.227 & 0.000 & 0.000 & 1.000/0.947 \\
      \grouprule
      \multirow{4}{*}{Dream-7B $\to$ Qwen2.5-7B} & Basic & 0.650 & \textbf{0.585}$^*$ & 0.900 & +29.01 & 0.598 & 0.598 & 0.003 & 0.000 & 1.000/0.920 \\
      & Shuffled-order & 0.630 & \textbf{0.620}$^*$ & 0.984 & +26.51 & 0.627 & 0.640 & 0.063 & 0.003 & 1.000/0.973 \\
      & Multi-token & 0.468 & \textbf{0.420}$^*$ & 0.897 & +25.04 & 0.440 & 0.420 & 0.000 & 0.000 & 1.000/0.924 \\
      & Natural-context & 0.363 & \textbf{0.367}$^*$ & 1.009 & +18.15 & 0.387 & 0.403 & 0.000 & 0.000 & 1.000/0.827 \\
      \grouprule
      \multirow{4}{*}{Dream-7B $\to$ Qwen3-8B} & Basic & 0.785 & \textbf{0.838}$^*$ & 1.067 & +15.34 & 0.782 & 0.782 & 0.000 & 0.000 & 1.000/1.000 \\
      & Shuffled-order & 0.843 & \textbf{0.757}$^*$ & 0.897 & +11.86 & 0.747 & 0.723 & 0.007 & 0.000 & 1.000/0.997 \\
      & Multi-token & 0.588 & \textbf{0.604}$^*$ & 1.027 & +10.07 & 0.580 & 0.592 & 0.000 & 0.000 & 1.000/0.968 \\
      & Natural-context & 0.560 & \textbf{0.647}$^*$ & 1.155 & +9.89 & 0.527 & 0.520 & 0.003 & 0.000 & 1.000/0.957 \\
      \grouprule
      \multirow{4}{*}{LLaDA-1.5 $\to$ Dream-7B} & Basic & 0.487 & \textbf{0.005} & 0.010 & +2.79 & 0.005 & 0.000 & 0.000 & 0.000 & 1.000/0.995 \\
      & Shuffled-order & 0.108 & \textbf{0.000} & 0.000 & +2.60 & 0.000 & 0.000 & 0.000 & 0.000 & 1.000/0.939 \\
      & Multi-token & 0.040 & \textbf{0.000} & 0.000 & +1.92 & 0.000 & 0.000 & 0.000 & 0.000 & 1.000/0.996 \\
      & Natural-context & 0.342 & \textbf{0.067}$^*$ & 0.196 & +2.58 & 0.057 & 0.050 & 0.000 & 0.003 & 0.993/0.993 \\
      \grouprule
      \multirow{4}{*}{Qwen2.5-7B $\to$ Dream-7B} & Basic & 0.487 & \textbf{0.398}$^*$ & 0.815 & +7.56 & 0.422 & 0.347 & 0.000 & 0.000 & 1.000/0.838 \\
      & Shuffled-order & 0.108 & \textbf{0.102}$^*$ & 0.949 & +6.79 & 0.097 & 0.100 & 0.000 & 0.000 & 1.000/0.343 \\
      & Multi-token & 0.040 & \textbf{0.056}$^*$ & 1.400 & +5.24 & 0.104 & 0.032 & 0.000 & 0.000 & 1.000/0.996 \\
      & Natural-context & 0.342 & \textbf{0.372}$^*$ & 1.088 & +6.23 & 0.453 & 0.319 & 0.013 & 0.000 & 1.000/0.987 \\
      \grouprule
      \multirow{4}{*}{Qwen3-8B $\to$ Dream-7B} & Basic & 0.487 & \textbf{0.360}$^*$ & 0.738 & +7.70 & 0.405 & 0.330 & 0.000 & 0.000 & 1.000/0.815 \\
      & Shuffled-order & 0.108 & \textbf{0.094}$^*$ & 0.872 & +6.89 & 0.078 & 0.091 & 0.000 & 0.000 & 0.997/0.307 \\
      & Multi-token & 0.040 & \textbf{0.080}$^*$ & 2.000 & +5.39 & 0.124 & 0.052 & 0.000 & 0.000 & 1.000/0.992 \\
      & Natural-context & 0.342 & \textbf{0.389}$^*$ & 1.137 & +6.42 & 0.440 & 0.342 & 0.034 & 0.007 & 1.000/0.983 \\
      \bottomrule
    \end{tabular}
  \end{adjustbox}
\end{table}

\begin{table}[!htbp]
  \centering
  \footnotesize
  \renewcommand{\arraystretch}{1.08}
  \setlength{\tabcolsep}{4.0pt}
  \caption{\textbf{Geometric decomposition of diffusion adaptation between Qwen2.5-7B-Instruct and Dream-7B: unscaled Identity ($I$), Frobenius norm-matched Scaled Identity ($sI$), and rotated \bind\ ($sR$).} Isolating the $2\times$ residual norm shift ($I$ vs.\ $sI$) from coordinate rotation ($sI$ vs.\ $sR$) shows that norm-matched unrotated $sI$ collapses on $\text{Qwen2.5}\to\text{Dream}$ (0.000--0.060), whereas rotation $sR$ restores transfer across all four tasks.}
  \label{tab:ext_dream_decomp}
  \begin{adjustbox}{max width=\linewidth}
    \begin{tabular}{llcccccccc}
      \toprule
      Directed pair & Task & $s$ & Within & $I$ Flip & $I$ Val. & $sI$ Flip & $sI$ Val. & $sR$ (\bind) Flip & $sR$ Val. \\
      \midrule
      Dream-7B $\to$ Qwen2.5-7B & Basic & 2.00 & 0.650 & 0.740 & 0.975 & 0.703 & 0.873 & \textbf{0.585} & 0.920 \\
      Dream-7B $\to$ Qwen2.5-7B & Shuffled-order & 2.00 & 0.630 & 0.563 & 0.920 & 0.520 & 0.840 & \textbf{0.620} & 0.973 \\
      Dream-7B $\to$ Qwen2.5-7B & Multi-token & 2.00 & 0.468 & 0.552 & 0.988 & 0.544 & 0.924 & \textbf{0.420} & 0.924 \\
      Dream-7B $\to$ Qwen2.5-7B & Natural-context & 2.00 & 0.363 & 0.500 & 0.863 & 0.760 & 0.877 & \textbf{0.367} & 0.827 \\
      \grouprule
      Qwen2.5-7B $\to$ Dream-7B & Basic & 0.50 & 0.487 & 0.233 & 0.440 & 0.013 & 0.963 & \textbf{0.398} & 0.838 \\
      Qwen2.5-7B $\to$ Dream-7B & Shuffled-order & 0.50 & 0.108 & 0.022 & 0.097 & 0.003 & 0.796 & \textbf{0.102} & 0.343 \\
      Qwen2.5-7B $\to$ Dream-7B & Multi-token & 0.50 & 0.040 & 0.211 & 0.948 & 0.000 & 1.000 & \textbf{0.056} & 0.996 \\
      Qwen2.5-7B $\to$ Dream-7B & Natural-context & 0.50 & 0.342 & 0.443 & 0.909 & 0.060 & 0.990 & \textbf{0.372} & 0.987 \\
      \bottomrule
    \end{tabular}
  \end{adjustbox}
\end{table}

\begin{table}[!htbp]
  \centering
  \footnotesize
  \renewcommand{\arraystretch}{1.08}
  \setlength{\tabcolsep}{5.0pt}
  \caption{\textbf{Single-step ($K=1$) versus persistent multi-step ($K=2,4,8$) injection into Dream-7B during 8-step greedy denoising ($8$ [MASK] tokens).} On Natural-context, a single-step edit is overwritten by subsequent denoising passes (0.007--0.010), while persisting the same mapped edit across all 8 steps monotonically restores native-level recovery (0.342--0.389).}
  \label{tab:ext_dream_steps}
  \begin{tabular}{llcccc}
    \toprule
    Task & Intervention & $K=1$ & $K=2$ & $K=4$ & $K=8$ \\
    \midrule
    Basic & Within-model & 0.133 & 0.200 & 0.207 & \textbf{0.307} \\
    Basic & \bind (Qwen2.5 $\to$ Dream) & 0.077 & 0.142 & 0.152 & \textbf{0.233} \\
    Basic & \bind (Qwen3-8B $\to$ Dream) & 0.070 & 0.147 & 0.163 & \textbf{0.275} \\
    \grouprule
    Natural-context & Within-model & 0.007 & 0.201 & 0.211 & \textbf{0.342} \\
    Natural-context & \bind (Qwen2.5 $\to$ Dream) & 0.010 & 0.218 & 0.225 & \textbf{0.372} \\
    Natural-context & \bind (Qwen3-8B $\to$ Dream) & 0.010 & 0.221 & 0.232 & \textbf{0.389} \\
    \bottomrule
  \end{tabular}
\end{table}

\begin{table}[!htbp]
  \centering
  \footnotesize
  \renewcommand{\arraystretch}{1.08}
  \setlength{\tabcolsep}{3.0pt}
  \caption{\textbf{Complete four-task transfer for dense looped Ouro-2.6B (48 physical layers $\times$ 4 loops = 192 logical steps) across all 4 directed pairs.} All 16/16 McNemar and 16/16 Wilcoxon tests pass Holm-adjusted $p<0.01$. Unseen 500-entity static retrieval averages 77.4\% Top-1 / 90.7\% Top-5 for \sem\ versus 1.1\% / 4.2\% for \bind.}
  \label{tab:ext_ouro_pairs}
  \begin{adjustbox}{max width=\linewidth}
    \begin{tabular}{lcccccccccc}
      \toprule
      Directed pair & Task & Within & \bind & Rec. & \dld & $r\!=\!32$ & Er.$_{128}$ & \sem & Rand & Unt./Val. \\
      \midrule
      \multirow{4}{*}{OLMo-3-7B $\to$ Ouro-2.6B} & Basic & 0.522 & \textbf{0.462}$^*$ & 0.885 & +6.51 & 0.470 & 0.454 & 0.198 & 0.005 & 1.000/0.921 \\
      & Shuffled-order & 0.570 & \textbf{0.527}$^*$ & 0.925 & +5.17 & 0.523 & 0.574 & 0.368 & 0.008 & 0.992/0.899 \\
      & Multi-token & 0.634 & \textbf{0.602}$^*$ & 0.949 & +7.25 & 0.618 & 0.659 & 0.252 & 0.000 & 1.000/0.805 \\
      & Natural-context & 0.587 & \textbf{0.570}$^*$ & 0.970 & +9.37 & 0.558 & 0.523 & 0.419 & 0.017 & 1.000/0.756 \\
      \grouprule
      \multirow{4}{*}{Ouro-2.6B $\to$ OLMo-3-7B} & Basic & 0.820 & \textbf{0.858}$^*$ & 1.046 & +9.49 & 0.845 & 0.838 & 0.003 & 0.000 & 1.000/0.998 \\
      & Shuffled-order & 0.769 & \textbf{0.763}$^*$ & 0.991 & +9.45 & 0.756 & 0.753 & 0.017 & 0.000 & 1.000/0.983 \\
      & Multi-token & 0.735 & \textbf{0.726}$^*$ & 0.988 & +7.67 & 0.722 & 0.688 & 0.013 & 0.004 & 0.979/0.991 \\
      & Natural-context & 0.651 & \textbf{0.641}$^*$ & 0.984 & +6.43 & 0.616 & 0.606 & 0.032 & 0.000 & 0.996/1.000 \\
      \grouprule
      \multirow{4}{*}{Ouro-2.6B $\to$ Qwen3-8B} & Basic & 0.980 & \textbf{0.970}$^*$ & 0.990 & +16.32 & 0.970 & 0.965 & 0.003 & 0.000 & 1.000/1.000 \\
      & Shuffled-order & 0.846 & \textbf{0.813}$^*$ & 0.960 & +13.62 & 0.803 & 0.793 & 0.003 & 0.000 & 1.000/0.993 \\
      & Multi-token & 0.592 & \textbf{0.592}$^*$ & 1.000 & +9.83 & 0.592 & 0.584 & 0.000 & 0.000 & 1.000/0.936 \\
      & Natural-context & 0.757 & \textbf{0.757}$^*$ & 1.000 & +9.74 & 0.730 & 0.610 & 0.003 & 0.000 & 1.000/0.987 \\
      \grouprule
      \multirow{4}{*}{Qwen3-8B $\to$ Ouro-2.6B} & Basic & 0.522 & \textbf{0.457}$^*$ & 0.875 & +6.65 & 0.467 & 0.481 & 0.258 & 0.003 & 1.000/0.921 \\
      & Shuffled-order & 0.570 & \textbf{0.523}$^*$ & 0.918 & +5.30 & 0.531 & 0.589 & 0.372 & 0.004 & 0.992/0.895 \\
      & Multi-token & 0.634 & \textbf{0.626}$^*$ & 0.987 & +7.28 & 0.602 & 0.667 & 0.252 & 0.024 & 1.000/0.805 \\
      & Natural-context & 0.587 & \textbf{0.587}$^*$ & 1.000 & +9.39 & 0.570 & 0.529 & 0.430 & 0.006 & 1.000/0.773 \\
      \bottomrule
    \end{tabular}
  \end{adjustbox}
\end{table}

\begin{table}[!htbp]
  \centering
  \footnotesize
  \renewcommand{\arraystretch}{1.08}
  \setlength{\tabcolsep}{4.5pt}
  \caption{\textbf{Cross-loop coordinate stationarity and unrotated Identity injection in Ouro-2.6B ($T=4$ loops).} Left: mean native contrast cosine (ID Cos) across active physical layers between loops $t$ and $t'$, converging to 0.981 between Loop 3 and Loop 4. Right: Basic flip rate when extracting $\Delta b$ at donor Loop $t$ and injecting without rotation into recipient Loop $t'$; any loop's contrast transfers reliably into final Loop 4 (0.418--0.481), whereas early-loop writes are overwritten by subsequent passes.}
  \label{tab:ext_ouro_loops}
  \begin{tabular}{lcccc@{\hspace{14pt}}cccc}
    \toprule
    & \multicolumn{4}{c@{\hspace{14pt}}}{Cross-loop ID Cos} & \multicolumn{4}{c}{Unrotated Identity Basic flip ($t\to t'$)} \\
    \cmidrule(lr){2-5}\cmidrule(lr){6-9}
    Donor loop $t$ & Loop 1 & Loop 2 & Loop 3 & Loop 4 & $\to$Loop 1 & $\to$Loop 2 & $\to$Loop 3 & $\to$Loop 4 \\
    \midrule
    Loop 1 & 1.000 & 0.615 & 0.524 & 0.496 & 0.016 & 0.005 & 0.046 & \textbf{0.418} \\
    Loop 2 & 0.615 & 1.000 & 0.909 & 0.857 & 0.155 & 0.125 & 0.236 & \textbf{0.438} \\
    Loop 3 & 0.524 & 0.909 & 1.000 & 0.981 & 0.163 & 0.174 & 0.299 & \textbf{0.473} \\
    Loop 4 & 0.496 & 0.857 & 0.981 & 1.000 & 0.163 & 0.168 & 0.288 & \textbf{0.481} \\
    \bottomrule
  \end{tabular}
\end{table}

\begin{table}[!htbp]
  \centering
  \footnotesize
  \renewcommand{\arraystretch}{1.08}
  \setlength{\tabcolsep}{4.5pt}
  \caption{\textbf{Iterative depth sweep in Ouro-2.6B across $T\in\{1,2,3,4\}$ recurrent passes on Basic binding.} Concentrating the intervention in the final loop step improves monotonically with recurrent depth, whereas distributing the same gain budget across all loops attenuates efficacy as depth increases.}
  \label{tab:ext_ouro_ut}
  \begin{adjustbox}{max width=\linewidth}
  \begin{tabular}{cccccccc}
    \toprule
    \multirow{2}{*}{Loops $T$} & \multirow{2}{*}{Clean acc.} & \multicolumn{3}{c}{Final loop only} & \multicolumn{3}{c}{All loops synchronized} \\
    \cmidrule(lr){3-5}\cmidrule(lr){6-8}
    &  & Within & Qwen3-8B$\to$Ouro & OLMo-3$\to$Ouro & Within & Qwen3-8B$\to$Ouro & OLMo-3$\to$Ouro \\
    \midrule
    1 & 0.738 & \textbf{0.315} & \textbf{0.329} & \textbf{0.322} & 0.315 & 0.329 & 0.322 \\
    2 & 0.873 & \textbf{0.367} & \textbf{0.324} & \textbf{0.335} & 0.341 & 0.344 & 0.330 \\
    3 & 0.917 & \textbf{0.409} & \textbf{0.335} & \textbf{0.365} & 0.313 & 0.324 & 0.316 \\
    4 & 0.920 & \textbf{0.481} & \textbf{0.418} & \textbf{0.424} & 0.272 & 0.264 & 0.272 \\
    \bottomrule
  \end{tabular}
  \end{adjustbox}
\end{table}

\begin{table}[!htbp]
  \centering
  \footnotesize
  \renewcommand{\arraystretch}{1.08}
  \setlength{\tabcolsep}{3.0pt}
  \caption{\textbf{Complete four-task transfer for sparse MoE Qwen3-30B-A3B ($L=48, d=2{,}048$, 128-choose-8 routing) across all 6 directed pairs.} All 24/24 McNemar and 24/24 Wilcoxon tests pass Holm-adjusted $p<0.01$. On the equal-width 2,048D Qwen3 control ($\text{Qwen3-1.7B}\leftrightarrow\text{Qwen3-30B-A3B}$), unrotated Identity yields 0.005 / 0.000 Basic flip versus 0.910 / 0.960 for \bind. Unseen 500-entity static retrieval averages 91.5\% Top-1 / 97.0\% Top-5 for \sem\ versus 1.4\% / 4.5\% for \bind.}
  \label{tab:ext_moe_pairs}
  \begin{adjustbox}{max width=\linewidth}
    \begin{tabular}{lcccccccccc}
      \toprule
      Directed pair & Task & Within & \bind & Rec. & \dld & $r\!=\!32$ & Er.$_{128}$ & \sem & Rand & Unt./Val. \\
      \midrule
      \multirow{4}{*}{OLMo-3-7B $\to$ Qwen3-30B-A3B} & Basic & 0.887 & \textbf{0.868}$^*$ & 0.977 & +21.94 & 0.917 & 0.927 & 0.102 & 0.000 & 1.000/0.965 \\
      & Shuffled-order & 0.742 & \textbf{0.771}$^*$ & 1.040 & +20.15 & 0.771 & 0.742 & 0.009 & 0.000 & 0.997/0.874 \\
      & Multi-token & 0.616 & \textbf{0.596}$^*$ & 0.968 & +14.76 & 0.616 & 0.640 & 0.028 & 0.000 & 1.000/0.988 \\
      & Natural-context & 0.837 & \textbf{0.750}$^*$ & 0.896 & +23.25 & 0.807 & 0.863 & 0.027 & 0.000 & 1.000/0.777 \\
      \grouprule
      \multirow{4}{*}{Qwen3-1.7B $\to$ Qwen3-30B-A3B} & Basic & 0.887 & \textbf{0.910}$^*$ & 1.025 & +21.86 & 0.915 & 0.915 & 0.090 & 0.000 & 1.000/0.975 \\
      & Shuffled-order & 0.742 & \textbf{0.774}$^*$ & 1.043 & +20.19 & 0.748 & 0.742 & 0.018 & 0.000 & 0.997/0.894 \\
      & Multi-token & 0.616 & \textbf{0.620}$^*$ & 1.006 & +15.00 & 0.636 & 0.632 & 0.008 & 0.000 & 1.000/1.000 \\
      & Natural-context & 0.837 & \textbf{0.837}$^*$ & 1.000 & +23.05 & 0.870 & 0.827 & 0.037 & 0.000 & 1.000/0.850 \\
      \grouprule
      \multirow{4}{*}{Qwen3-30B-A3B $\to$ OLMo-3-7B} & Basic & 0.820 & \textbf{0.818}$^*$ & 0.997 & +8.82 & 0.835 & 0.757 & 0.022 & 0.000 & 1.000/1.000 \\
      & Shuffled-order & 0.769 & \textbf{0.746}$^*$ & 0.970 & +8.92 & 0.763 & 0.732 & 0.027 & 0.000 & 1.000/0.980 \\
      & Multi-token & 0.735 & \textbf{0.692}$^*$ & 0.942 & +7.11 & 0.701 & 0.598 & 0.013 & 0.004 & 0.979/0.991 \\
      & Natural-context & 0.651 & \textbf{0.599}$^*$ & 0.919 & +5.62 & 0.599 & 0.574 & 0.035 & 0.011 & 0.996/1.000 \\
      \grouprule
      \multirow{4}{*}{Qwen3-30B-A3B $\to$ Qwen3-1.7B} & Basic & 0.958 & \textbf{0.960}$^*$ & 1.003 & +13.12 & 0.965 & 0.935 & 0.043 & 0.000 & 1.000/0.993 \\
      & Shuffled-order & 0.881 & \textbf{0.832}$^*$ & 0.944 & +12.49 & 0.865 & 0.785 & 0.099 & 0.000 & 0.993/0.964 \\
      & Multi-token & 0.640 & \textbf{0.636}$^*$ & 0.994 & +9.84 & 0.640 & 0.628 & 0.024 & 0.004 & 1.000/0.992 \\
      & Natural-context & 0.823 & \textbf{0.753}$^*$ & 0.915 & +10.70 & 0.750 & 0.670 & 0.063 & 0.000 & 1.000/0.953 \\
      \grouprule
      \multirow{4}{*}{Qwen3-30B-A3B $\to$ Qwen3-8B} & Basic & 0.980 & \textbf{0.887}$^*$ & 0.906 & +14.23 & 0.932 & 0.830 & 0.005 & 0.000 & 1.000/1.000 \\
      & Shuffled-order & 0.846 & \textbf{0.773}$^*$ & 0.913 & +12.15 & 0.793 & 0.726 & 0.003 & 0.000 & 1.000/0.997 \\
      & Multi-token & 0.592 & \textbf{0.480}$^*$ & 0.811 & +8.37 & 0.552 & 0.460 & 0.000 & 0.000 & 1.000/0.984 \\
      & Natural-context & 0.757 & \textbf{0.570}$^*$ & 0.753 & +8.24 & 0.653 & 0.517 & 0.027 & 0.000 & 1.000/0.997 \\
      \grouprule
      \multirow{4}{*}{Qwen3-8B $\to$ Qwen3-30B-A3B} & Basic & 0.887 & \textbf{0.880}$^*$ & 0.992 & +21.70 & 0.900 & 0.907 & 0.048 & 0.000 & 1.000/0.958 \\
      & Shuffled-order & 0.742 & \textbf{0.765}$^*$ & 1.032 & +20.15 & 0.751 & 0.760 & 0.009 & 0.000 & 1.000/0.871 \\
      & Multi-token & 0.616 & \textbf{0.604}$^*$ & 0.981 & +14.57 & 0.620 & 0.636 & 0.000 & 0.000 & 1.000/0.996 \\
      & Natural-context & 0.837 & \textbf{0.767}$^*$ & 0.916 & +22.83 & 0.827 & 0.817 & 0.003 & 0.000 & 1.000/0.787 \\
      \bottomrule
    \end{tabular}
  \end{adjustbox}
\end{table}

\begin{table}[!htbp]
  \centering
  \footnotesize
  \renewcommand{\arraystretch}{1.08}
  \setlength{\tabcolsep}{4.0pt}
  \caption{\textbf{MoE top-8 expert routing stability and conditional stratification in Qwen3-30B-A3B on Basic binding.} Post-window Jaccard overlap and router flip rate ($\ge 1$ top-8 expert changed) are averaged over layers downstream of the intervention window. \bind\ closely mirrors the native Within-model routing trajectory, and Recovery is invariant across high- and low-stability query strata split at the median Jaccard.}
  \label{tab:ext_moe_router}
  \begin{adjustbox}{max width=\linewidth}
    \begin{tabular}{lcccccc}
      \toprule
      Intervention (into Qwen3-30B-A3B) & Attr Jacc. & Attr flip & Query Jacc. & Query flip & High-J Rec. & Low-J Rec. \\
      \midrule
      Within-model & 0.553 & 0.928 & 0.761 & 0.790 & 1.000 & 1.000 \\
      Qwen3-1.7B: \bind & 0.504 & 0.945 & 0.754 & 0.800 & 1.034 & 1.023 \\
      Qwen3-1.7B: Random orth. & 0.811 & 0.663 & 0.873 & 0.507 & 0.000 & 0.000 \\
      Qwen3-8B: \bind & 0.504 & 0.941 & 0.756 & 0.798 & 1.017 & 1.011 \\
      Qwen3-8B: Random orth. & 0.821 & 0.639 & 0.876 & 0.493 & 0.000 & 0.000 \\
      OLMo-3-7B: \bind & 0.496 & 0.945 & 0.756 & 0.799 & 0.983 & 0.960 \\
      OLMo-3-7B: Random orth. & 0.830 & 0.624 & 0.878 & 0.487 & 0.000 & 0.000 \\
      \bottomrule
    \end{tabular}
  \end{adjustbox}
\end{table}

\begin{table}[!htbp]
  \centering
  \footnotesize
  \renewcommand{\arraystretch}{1.08}
  \setlength{\tabcolsep}{3.0pt}
  \caption{\textbf{Complete four-task transfer for combined MoE + Looped Inkling-2-Mini (24 physical layers, L6--L17 looped $3\times$ = 48 logical steps, $d=2{,}304$, 8/128 MoE) across all 6 directed pairs.} All 24/24 McNemar and 24/24 Wilcoxon tests pass Holm-adjusted $p<0.01$. Unseen 500-entity static retrieval averages 56.9\% Top-1 / 77.2\% Top-5 for \sem\ versus 0.9\% / 3.3\% for \bind. Note that on the narrow cross-width pair $\text{Inkling-2-Mini}\to\text{Ouro-2.6B}$ ($2{,}304\text{D}\to 2{,}048\text{D}$), the 1,500-entity static \sem\ fit approaches full residual rank and produces moderate cross-subspace transfer (0.239--0.378), whereas \sem\ remains at 0.000--0.066 across the other five directed pairs.}
  \label{tab:ext_inkling_pairs}
  \begin{adjustbox}{max width=\linewidth}
    \begin{tabular}{lcccccccccc}
      \toprule
      Directed pair & Task & Within & \bind & Rec. & \dld & $r\!=\!32$ & Er.$_{128}$ & \sem & Rand & Unt./Val. \\
      \midrule
      \multirow{4}{*}{Inkling-2-Mini $\to$ Ouro-2.6B} & Basic & 0.522 & \textbf{0.473}$^*$ & 0.906 & +6.77 & 0.481 & 0.457 & 0.239 & 0.000 & 1.000/0.918 \\
      & Shuffled-order & 0.570 & \textbf{0.496}$^*$ & 0.871 & +5.24 & 0.535 & 0.554 & 0.244 & 0.004 & 0.992/0.903 \\
      & Multi-token & 0.634 & \textbf{0.642}$^*$ & 1.013 & +7.36 & 0.642 & 0.683 & 0.293 & 0.000 & 1.000/0.805 \\
      & Natural-context & 0.587 & \textbf{0.605}$^*$ & 1.030 & +9.55 & 0.605 & 0.552 & 0.378 & 0.023 & 1.000/0.779 \\
      \grouprule
      \multirow{4}{*}{Inkling-2-Mini $\to$ Qwen3-30B-A3B} & Basic & 0.887 & \textbf{0.873}$^*$ & 0.983 & +22.05 & 0.905 & 0.897 & 0.018 & 0.000 & 1.000/0.950 \\
      & Shuffled-order & 0.742 & \textbf{0.765}$^*$ & 1.032 & +20.63 & 0.762 & 0.739 & 0.000 & 0.000 & 0.995/0.880 \\
      & Multi-token & 0.616 & \textbf{0.600}$^*$ & 0.974 & +14.81 & 0.616 & 0.624 & 0.000 & 0.000 & 1.000/0.984 \\
      & Natural-context & 0.837 & \textbf{0.743}$^*$ & 0.888 & +23.17 & 0.840 & 0.827 & 0.000 & 0.000 & 1.000/0.770 \\
      \grouprule
      \multirow{4}{*}{Inkling-2-Mini $\to$ Qwen3-8B} & Basic & 0.980 & \textbf{0.980}$^*$ & 1.000 & +16.43 & 0.970 & 0.968 & 0.000 & 0.000 & 1.000/1.000 \\
      & Shuffled-order & 0.846 & \textbf{0.813}$^*$ & 0.960 & +13.62 & 0.799 & 0.789 & 0.000 & 0.000 & 1.000/0.990 \\
      & Multi-token & 0.592 & \textbf{0.592}$^*$ & 1.000 & +9.83 & 0.592 & 0.588 & 0.000 & 0.000 & 1.000/0.924 \\
      & Natural-context & 0.757 & \textbf{0.787}$^*$ & 1.040 & +9.89 & 0.727 & 0.637 & 0.003 & 0.000 & 1.000/0.980 \\
      \grouprule
      \multirow{4}{*}{Ouro-2.6B $\to$ Inkling-2-Mini} & Basic & 0.733 & \textbf{0.746}$^*$ & 1.018 & +7.16 & 0.748 & 0.656 & 0.051 & 0.051 & 1.000/0.877 \\
      & Shuffled-order & 0.713 & \textbf{0.725}$^*$ & 1.017 & +6.24 & 0.719 & 0.677 & 0.066 & 0.063 & 0.972/0.895 \\
      & Multi-token & 0.574 & \textbf{0.602}$^*$ & 1.049 & +6.47 & 0.586 & 0.562 & 0.004 & 0.000 & 1.000/1.000 \\
      & Natural-context & 0.676 & \textbf{0.718}$^*$ & 1.063 & +4.45 & 0.703 & 0.560 & 0.008 & 0.000 & 1.000/0.977 \\
      \grouprule
      \multirow{4}{*}{Qwen3-30B-A3B $\to$ Inkling-2-Mini} & Basic & 0.733 & \textbf{0.697}$^*$ & 0.951 & +6.32 & 0.748 & 0.568 & 0.051 & 0.051 & 1.000/0.866 \\
      & Shuffled-order & 0.713 & \textbf{0.689}$^*$ & 0.966 & +5.71 & 0.710 & 0.614 & 0.066 & 0.063 & 0.977/0.901 \\
      & Multi-token & 0.574 & \textbf{0.538}$^*$ & 0.937 & +5.83 & 0.562 & 0.482 & 0.000 & 0.000 & 1.000/1.000 \\
      & Natural-context & 0.676 & \textbf{0.618}$^*$ & 0.914 & +3.89 & 0.672 & 0.486 & 0.035 & 0.015 & 1.000/0.988 \\
      \grouprule
      \multirow{4}{*}{Qwen3-8B $\to$ Inkling-2-Mini} & Basic & 0.733 & \textbf{0.733}$^*$ & 1.000 & +6.97 & 0.722 & 0.617 & 0.051 & 0.051 & 1.000/0.874 \\
      & Shuffled-order & 0.713 & \textbf{0.725}$^*$ & 1.017 & +6.15 & 0.719 & 0.662 & 0.066 & 0.063 & 0.977/0.904 \\
      & Multi-token & 0.574 & \textbf{0.578}$^*$ & 1.007 & +6.36 & 0.574 & 0.526 & 0.000 & 0.000 & 1.000/1.000 \\
      & Natural-context & 0.676 & \textbf{0.683}$^*$ & 1.011 & +4.32 & 0.683 & 0.541 & 0.019 & 0.027 & 1.000/0.969 \\
      \bottomrule
    \end{tabular}
  \end{adjustbox}
\end{table}

\begin{table}[!htbp]
  \centering
  \footnotesize
  \renewcommand{\arraystretch}{1.08}
  \setlength{\tabcolsep}{4.0pt}
  \caption{\textbf{Combined looped-pass coordinate stationarity (L6--L17) and MoE top-8 routing diagnostics in Inkling-2-Mini on Basic binding.} Pass 1$\leftrightarrow$2, 2$\leftrightarrow$3, and 1$\leftrightarrow$3 native contrast cosines average 0.740, 0.771, and 0.560 across the 12 looped layers. Downstream top-8 routing trajectories under \bind\ closely match Within-model across all three donor architectures, with stable Recovery in both high- and low-Jaccard strata.}
  \label{tab:ext_inkling_diag}
  \begin{adjustbox}{max width=\linewidth}
    \begin{tabular}{lcccccc}
      \toprule
      Intervention (into Inkling-2-Mini) & Attr Jacc. & Attr flip & Query Jacc. & Query flip & High-J Rec. & Low-J Rec. \\
      \midrule
      Within-model & 0.613 & 0.892 & 0.843 & 0.610 & 1.000 & 1.000 \\
      Qwen3-8B: \bind & 0.614 & 0.881 & 0.841 & 0.618 & 1.015 & 1.013 \\
      Qwen3-8B: Random orth. & 0.861 & 0.535 & 0.948 & 0.228 & 0.066 & 0.078 \\
      Qwen3-30B-A3B: \bind & 0.657 & 0.849 & 0.849 & 0.593 & 0.954 & 0.984 \\
      Qwen3-30B-A3B: Random orth. & 0.872 & 0.504 & 0.957 & 0.190 & 0.062 & 0.091 \\
      Ouro-2.6B: \bind & 0.612 & 0.887 & 0.840 & 0.617 & 1.031 & 1.020 \\
      Ouro-2.6B: Random orth. & 0.864 & 0.527 & 0.949 & 0.229 & 0.081 & 0.058 \\
      \bottomrule
    \end{tabular}
  \end{adjustbox}
\end{table}

\FloatBarrier
\section{Statistical Tests and Intervals}
\label{app:stats}

Table~\ref{tab:corrected_counts} summarizes Holm-adjusted significance counts against Random orthogonal across all 20 directions on the four binding tasks. While Wilcoxon signed-rank tests detect small continuous logit-margin shifts even for static \plato\ (10--16/20 directions) and Shuffled roles (10--19/20), discrete McNemar flip tests show a clear separation: \plato\ reaches significance in 0/80 task--direction tests whereas \bind\ clears the corrected \(p<0.01\) threshold in 20/20 directions on Basic and Shuffled-order binding and 16/20 on Multi-token and Natural-context binding (with the remaining four directions corresponding to default-window Gemma-4 recipients). For Figure~\ref{fig:hybrid}b, the depth-adjusted Spearman correlation between debiased linear CKA and Basic flip rate is 0.708 (pair-clustered 95\% CI \([0.620,0.784]\), nominal \(p=2.78\times 10^{-29}\)), with pair-level clustering accounting for repeated layer observations within each directed model pair.

\begin{table}[!htbp]
\centering
\footnotesize
\renewcommand{\arraystretch}{1.08}
\setlength{\tabcolsep}{7.5pt}
\caption{\textbf{Holm-adjusted significance counts against Random orthogonal across all 20 directed pairs (\(\alpha_{\mathrm{stat}}=0.01\)).} Paired McNemar tests evaluate discrete counterfactual flips; paired Wilcoxon signed-rank tests evaluate per-example \dld\ margin shifts. Bold marks the highest significance count per test family and task.}
\label{tab:corrected_counts}
\begin{tabular}{llcccc}
\toprule
Test & Method & Basic & Shuffled-order & Multi-token & Natural-context \\
\midrule
\multirow{3}{*}{McNemar (flips)} & Shuffled roles & 4 & 4 & 5 & 10 \\
 & \plato & 0 & 0 & 0 & 0 \\
 & \ours & \textbf{20} & \textbf{20} & \textbf{16} & \textbf{16} \\
\grouprule
\multirow{3}{*}{Wilcoxon (\dld)} & Shuffled roles & 19 & 14 & 10 & 18 \\
 & \plato & 14 & 16 & 10 & 11 \\
 & \ours & \textbf{20} & \textbf{20} & \textbf{19} & \textbf{20} \\
\bottomrule
\end{tabular}
\end{table}

\end{document}